\documentclass[11pt]{article}

\usepackage[final]{acl}
\usepackage{array} 
\usepackage{times}
\usepackage{latexsym}
\usepackage{booktabs}
\usepackage[T1]{fontenc}
\usepackage[utf8]{inputenc}

\usepackage{microtype}

\usepackage{inconsolata}

\usepackage{booktabs}
\usepackage{tabularx}
\usepackage{array}

\usepackage{graphicx} % DO NOT CHANGE THIS
\usepackage{natbib}  % DO NOT CHANGE THIS AND DO NOT ADD ANY OPTIONS TO IT
\usepackage{caption} % DO NOT CHANGE THIS AND DO NOT ADD ANY OPTIONS TO IT
\usepackage{algorithm}
\usepackage{algorithmic}
\usepackage{tikz}
\usepackage{amsfonts}
\usepackage{amsmath}
\usepackage[utf8]{inputenc}
\usepackage{tikz}
\usepackage[inkscapelatex=false]{svg}
\usetikzlibrary{positioning, arrows.meta, shadows.blur, calc, shapes.geometric, backgrounds}
\usepackage{fontawesome5}
\usepackage{xcolor}

\definecolor{bgA}{RGB}{253, 243, 233} % Light Orange/Brown
\definecolor{bgB}{RGB}{234, 247, 242} % Light Green
\definecolor{bgC}{RGB}{255, 248, 220} % Light Yellow
\definecolor{bgD}{RGB}{235, 245, 250} % Light Blue
\definecolor{bgCorp}{RGB}{240, 248, 255} % Alice Blue
\definecolor{borderCorp}{RGB}{70, 130, 180} % Steel Blue
\definecolor{bgMetric}{RGB}{248, 249, 250} % Light Gray
\definecolor{bgIssue}{RGB}{255, 235, 235} % Light Red
\definecolor{borderIssue}{RGB}{220, 53, 69} % Crimson
\definecolor{bgNorm}{RGB}{230, 250, 240} % Mint

\title{BHASHAVEDA: Benchmarking Cultural Knowledge and Contextual Understanding Across Languages}

\author{
 \textbf{Arpan Phukan\textsuperscript{1}},
 \textbf{Gopendra Vikram Singh\textsuperscript{2}},
 \textbf{Avinash Kumar\textsuperscript{3}},
 \textbf{Suruchi\textsuperscript{3}}\\
 \textbf{Shibam Pharikal\textsuperscript{3,*}},
 \textbf{Samarjit Santra\textsuperscript{3,*}},
 \textbf{Asif Ekbal\textsuperscript{3}}\\[2pt]
 \textsuperscript{1}SRM University AP, Andhra Pradesh, India\\
 \textsuperscript{2}National Institute of Technology Jalandhar, Punjab, India\\
 \textsuperscript{3}Indian Institute of Technology Patna, India\\[2pt]
 \texttt{arpan.p@srmap.edu.in}, \texttt{gopendra@nitj.ac.in}, \texttt{avinash\_2522cs10@iitp.ac.in}, \\
 \texttt{suruchi237@gmail.com},\texttt{sp2707@cse.jgec.ac.in}, \texttt{ss2717@cse.jgec.ac.in}, \texttt{asif@iitp.ac.in}
}

\begin{document}
\maketitle

% Print the internship note at the bottom of the first page, with a star.
% This does not increment the numbered footnote counter.
\begingroup
\renewcommand{\thefootnote}{\fnsymbol{footnote}}
\footnotetext[1]{Work carried out during internship at IIT Patna.}
\endgroup
\begin{abstract}
Large language models and vision-language models are increasingly deployed across culturally diverse settings, yet their ability to interpret fine-grained regional practices remains limited and uneven. We introduce \textbf{BHASHAVEDA}, a platform for assessment of reasoning across multilingual perspectives and cultural heritage, for evaluating whether models can move beyond cultural recall to produce evidence-supported, community-sensitive reasoning. BHASHAVEDA contains \textbf{1,782} human-curated scenarios and \textbf{21,384 language-specific instances} of question-answer pairs drawn from videos, transcripts, regional websites, reference pages, and cultural articles spanning English, Hindi, Bengali, Assamese, mixed Hindi-English, and Urdu-influenced Hindi. Each scenario is paired with three complementary questions that converge on the same cultural interpretation while probing context recognition and the significance of specific cultural elements. A fourth manually supervised question targets cultural knowledge that a reference model omits, flattens, hallucinates, or answers only after substantial human correction. These questions are organized into four intervention levels, from directly answerable cases to questions, answers, and rationales authored entirely by human annotators using verified local knowledge. The benchmark covers eight cultural dimensions, including festivals, ritual food, clothing, folklore, performance, kinship, ecology, and misconception correction, while explicitly representing regional and intra-community variation.
% Building on this dataset, we propose an evaluation framework that measures answer correctness, evidence grounding, explanation faithfulness, cultural specificity, terminology preservation, and community-perspective disambiguation. 
Across evaluated models, scenario grounding substantially improves answer similarity, but the gains do not eliminate unsupported claims, low cultural-entity recovery, or inconsistencies across complementary questions\footnote{Data and code will be made publicly available soon}.
% calibration, and cross-script consistency. 
% PARAMPARA therefore distinguishes superficial cultural familiarity from culturally faithful, evidentially grounded, and socially responsible reasoning.

\end{abstract}
\section{Introduction}

Cultural competence in Artificial Intelligence is often reduced to the ability to associate an artifact with a geopolitical entity. Queries such as ``Which state is Bihu\footnote{A popular festival in the North-east part of India } associated with?'' test useful factual recall but fail to establish whether a model understands the intricate interdependencies between seasonal cycles, traditional diets, attire, kinship gestures, and community-specific identity.

Consider the following scenario: During a spring celebration, members of a family prepare \textit{pitha} \footnote{Food item}, wear regionally distinctive attire, and present a \textit{gamusa} \footnote{Sacred traditional white and red cotton cloth} to an elder. The cloth is not treated as an ordinary towel, but as a marker of honor and collective identity.

% A culturally grounded system must do more than identify Assam. It must contextualize the scene within the \textit{Bohag} or \textit{Rongali Bihu} cycle, articulate the relationship between ritual foods and familial roles, and identify the \textit{gamusa} as a potent symbol of social and religious etiquette as underscored by official cultural documentation (Assam State Portal). The challenge intensifies when a singular cultural object carries divergent meanings across neighboring communities. Traditional diets, forms of worship, and kinship structures cannot be constrained to monolithic, state-level interpretations. A culturally responsible model must therefore scope its responses to the specific community represented by the evidence while remaining sensitive to intra-regional variation.
A model should not merely identify Assam, a north eastern state in India; it should connect the spring setting to Bohag Bihu, recognize the ritual and familial significance of pitha, and interpret the gamusa as a locally meaningful marker of respect. It should also avoid generalizing these interpretations beyond the community and context supported by the evidence.
There have been a few attempts \cite{maji2025sanskriti,zheng2025mma,maji2025drishtikon} towards this direction up to a certain extent. %Existing benchmarks have laid the foundation for this pursuit. 
While SANSKRITI~\cite{maji2025sanskriti} attempts to provide %provides broad 
coverage across Indian states, but relies on factual multiple-choice questions, lacking the capacity for the fine-grained, causal reasoning required for genuine cultural understanding; DRISHTIKON~\cite{maji2025drishtikon} provides multilingual and visual coverage, but at the coarse-grained level.  Similarly, while MMA-ASIA~\cite{zheng2025mma} advances cultural evaluation through multilingual, tri-modal alignment and multi-step tasks, its Indian component is largely restricted to Hindi and English, failing to capture the depth of India's diverse language families and scripts. %While DRISHTIKON~\cite{maji2025drishtikon} provides more expansive multilingual and visual coverage, 
In contrast to these, %DRISHTIKON~\cite{maji2025drishtikon} 
our work pivots from visual question-answering (VQA) to the rigorous evaluation of \textbf{generative, evidence-grounded, community-sensitive reasoning that remains robust across paraphrases, languages, and orthographies.}
To address these limitations, we formulate the following research questions: \textbf{RQ1:} How much does supplied cultural evidence improve answer correctness and reduce unsupported cultural claims?
\textbf{RQ2:} Are model interpretations consistent across complementary questions and aligned language versions?
\textbf{RQ3:} How do models perform on cultural facts requiring increasing levels of human intervention and community-specific scoping?
% \textbf{RQ1.} Can models perform culturally situated reasoning while strictly grounding factual claims in provided source evidence?, \textbf{RQ2.} Are model outputs consistent when questions probe the same cultural conclusion from disparate interpretive angles?, \textbf{RQ3.} Do models preserve semantic and cultural fidelity when queries are rendered across different Indian languages and scripts?, \textbf{RQ4.} Can models disentangle community-specific nuances of a shared practice, thereby avoiding harmful state-level or pan-Indian overgeneralizations?, \textbf{RQ5.} How does model performance vary across cultural facts of differing complexity, ranging from straightforward retrieval to those requiring sophisticated human-led intervention?
Our primary contributions are as follows:

% \begin{enumerate}
%     \item \textbf{IndicCultureReason:} A source-grounded benchmark consisting of 1,782 human-curated scenarios and ~21K question-answer pairs.
%     \item \textbf{Triangulation Design:} A multi-layered evaluation framework where Q1-Q3 target a shared conclusion through distinct lenses: identification, element significance, and holistic scenario interpretation.
%     \item \textbf{Human-Led Q4 Track:} A diagnostic protocol that categorizes model performance into successes, corrections, or failures in generating culturally specific knowledge.
%     \item \textbf{Generative Evaluation:} A shift away from MCQ accuracy toward assessing rationales, evidence faithfulness, regional scope, and the calibration of uncertainty.
%     \item \textbf{Cross-Lingual/Script Robustness:} Stress tests designed specifically for India's linguistic diversity, including cross-script consistency.
%     \item \textbf{Community-Perspective Contrast Sets:} Targeted sets that represent sub-state, inter-religious, and intra-cultural variations to combat ``cultural flattening.''
% \end{enumerate}

\begin{enumerate}
    \item \textbf{A New Source-Grounded and Culturally Diverse Benchmark:}
    We introduce \textbf{BHASHAVEDA}, a benchmark containing 1,782 human-curated scenarios and approximately 21K multilingual question-answer pairs. Unlike existing culture benchmarks that test broad national knowledge through multiple-choice questions, our dataset represents diverse regional, sub-regional, linguistic, religious, and community-specific practices across multiple cultural dimensions.

    \item \textbf{Generative and Diagnostic Cultural Reasoning:}
    BHASHAVEDA moves beyond factual recall and MCQ accuracy through a Q1-Q3 triangulation design, in which complementary questions examine context identification, the significance of cultural elements, and interpretation. Its human-supervised Q4 track further identifies cultural knowledge that models omit, hallucinate, oversimplify, or recover only after substantial human correction, enabling the evaluation of rationales, evidence faithfulness, cultural specificity, and uncertainty.

    \item \textbf{Multilingual 
    % Cross-Script,
    and Community-Sensitive Evaluation:}
     Our framework evaluates consistency across languages, scripts, transliterations, and interpretive formulation. This design penalizes cultural flattening and ensures that diversity is represented as variation within cultures, rather than merely as coverage across geographic labels.
\end{enumerate}

\section{Related Work}

\noindent\textbf{Cultural knowledge evaluation:}
Cultural benchmarks have demonstrated that language models exhibit uneven
knowledge across countries, languages, and communities. Datasets such as
BLEnD~\cite{myung2024blend}, CulturalBench~\cite{chiu2025culturalbench}, CLIcK~\cite{kim2024click}, SANSKRITI~\cite{maji2025sanskriti}, and related multilingual evaluations
cover everyday practices, values, and traditions. %, and region-specific knowledge.
However, many of these resources rely on multiple-choice or short-answer
questions. Such formats are useful for large-scale comparison but cannot
reliably determine whether a correct prediction follows from culturally valid
reasoning~\cite{feng2025culfit} or from memorization~\cite{kassem-etal-2023-preserving}, distractor elimination, and lexical
association.

\noindent\textbf{Multilingual and multimodal cultural understanding:}
Visual cultural benchmarks such as CVQA~\cite{romero2024cvqa}, CulturalVQA~\cite{nayak-etal-2024-benchmarking}, and ALM-Bench~\cite{vayani2025all} extend
evaluation to culturally diverse images. MMA-ASIA~\cite{zheng2025mma} further aligns equivalent
questions across text, vision, and speech and evaluates cross-lingual and
cross-modal consistency. Its analysis shows that accuracy alone can overestimate cultural awareness when model explanations omit or contradict
the knowledge required for the correct answer. BHASHAVEDA complements these
efforts by focusing on open-ended rationale generation, localized source
grounding, community-level variation, and consistency across multiple questions. 

\noindent\textbf{Rationale faithfulness and grounded generation:}
Explanation quality is commonly assessed through lexical metrics, semantic
similarity, entailment~\cite{kendre2025smile}, human judgment~\cite{phukan2024ecis,phukan2026learning}, or comparison with annotated
knowledge points~\cite{bavaresco2025llms}. Nevertheless, a rationale can be semantically similar to a
reference while containing an unsupported entity, ritual step, or causal
relation ~\cite{chang2025global, yee2024dissociation,lyu2023faithful}. BHASHAVEDA therefore separates answer similarity, rationale
similarity, cultural-entity grounding, claim-level support, and community
scope. This decomposition enables the benchmark to distinguish a fluent
explanation from a culturally faithful one.

% \begin{table*}[t]
% \centering
% \scriptsize
% \begin{tabular}{lccccccc}
% \toprule
% \textbf{Benchmark} &
% \textbf{Multilingual} &
% \textbf{Multimodal} &
% \textbf{Generative} &
% \textbf{Rationales} &
% \textbf{Source Grounding} &
% \textbf{Cross-Script} &
% \textbf{Community Variation} \\
% \midrule
% BLEnD             & \checkmark & --          & --          & --          & --          & --          & Limited \\
% SANSKRITI         & --    & --          & --          & --          & --          & --          & Limited \\
% CVQA              & \checkmark & \checkmark  & Limited     & --          & --          & --          & Limited \\
% MMA-ASIA          & \checkmark & \checkmark  & --          & \checkmark  & \checkmark  & --          & Limited \\
% DRISHTIKON        & \checkmark & \checkmark  & Limited     & --          & Limited     & Limited     & Limited \\
% \textbf{BHASHAVEDA}& \checkmark & \checkmark  & \checkmark  & \checkmark  & \checkmark  & \checkmark  & \checkmark \\
% \bottomrule
% \end{tabular}
% \caption{Comparison of BHASHAVEDA with representative culture-oriented
% benchmarks. ``Limited'' denotes partial rather than explicit support.}
% \label{tab:benchmark_comparison}
% \end{table*}

\section{Benchmark Construction}

\begin{figure*}
    \centering
    \includegraphics[width=\linewidth]{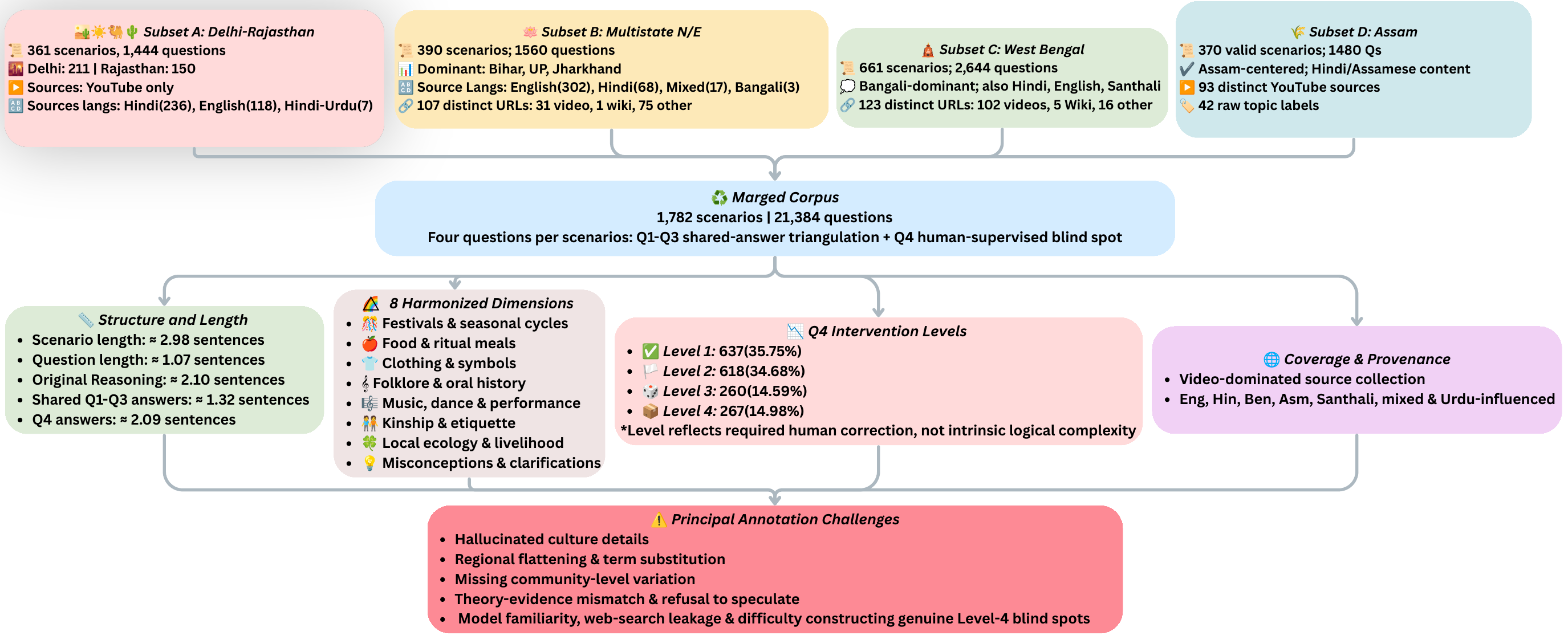}
    \caption{BHASHAVEDA, from regional cultural sources to a unified, diverse, and expert-validated benchmark}
    \label{fig:data_info}
\end{figure*}
% \subsection{Current Dataset Status}

% Note: Requires the \usepackage{booktabs} package in your preamble for the rule lines.
\begin{table}[ht]
\centering
\scriptsize
\begin{tabular}{p{3cm} r}
\toprule
\textbf{Statistic} & \textbf{Value} \\
\midrule
% Contributor-reported subsets & 3 \\
% Reported scenarios & 361 + 390 + 661 + 370\\
Base scenarios & 1,782 \\
Questions per scenario & 4 \\
Question count & 21,384 \\
Principal cultural categories & 8 \\
Annotation language & English, Hindi, Bengali
% , Bengali, Maithili
\\
Source-language varieties & English, Hindi, Bengali, Santhali,
% Nepali, 
\\
& Hindi-English, Hindi with Urdu vocabulary \\
% Final globally deduplicated scenarios & \textbf{[TO BE COMPUTED]} \\
% Final distinct source URLs & \textbf{[TO BE COMPUTED]} \\
\bottomrule
\end{tabular}
\caption{Statistics of the proposed dataset. 
% Note: 1,782$\times$4$\times$3 (English, Hindi, Bengali)=21,384
BHASHAVEDA contains 1,782 base scenarios and 7,128 unique question instances. Each question is human-translated into English, Hindi, and Bengali, resulting in 21,384 language-specific evaluation instances.}
\label{tab:dataset_status}
\end{table}

% The aggregate count of 1,412 scenarios is designated as \textbf{provisional} pending a comprehensive deduplication and validation phase. This final quality-control pass enforces strict checks for:
% \begin{itemize}
%     \item Exact and near-duplicate scenario generation;
%     \item Redundant utilization of the same source segments;
%     \item Unintended overlap among multi-state annotations;
%     \item Normalized URL deduplication; and
%     \item Repeated questions that have been translated or paraphrased across disparate contributor subsets.
% \end{itemize}

% \subsection{Cultural Categories}
% To capture the multidimensional nature of regional traditions, each instance in the benchmark can receive one or more of the following categorical labels: Festivals and seasonal cycles; Food and ritual meals; Clothing and symbols; Folklore (including proverbs, songs, and oral history); Music, dance, and performance; Kinship and etiquette; Local ecology and livelihood; 
% Cultural misconceptions and clarifications. 
% The final category is not a general error label. It specifically captures
% instances in which a dominant, pan-cultural, or better represented practice
% is incorrectly substituted for the localized practice documented in the
% source.
To capture the multidimensional nature of regional traditions, each benchmark instance is assigned one or more of eight labels: festivals and seasonal cycles; food and ritual meals; clothing and symbols; folklore, including proverbs, songs, and oral history; music, dance, and performance; kinship and etiquette; local ecology and livelihood; and cultural misconceptions and clarifications.
The final label is not a generic error category. It identifies cases in which a pan-cultural, or better-represented practice is incorrectly substituted for the localized practice documented in the source.
% Note, the eighth category does not function as a generic error catch-all. Rather, it isolates specific instances designed to expose when a model erroneously substitutes a dominant, pan-Indian, or Hindi-belt representation for a distinct, localized regional practice.

\subsection{Four-Stage Construction Pipeline}

\noindent\textbf{Stage 1: Source Extraction:} 
% An LLM processes complete articles, transcripts, or relevant video context to extract cultural details aligned with the eight categories. For each detail, the model isolates the cultural artifact, identifies the associated region and language, and flags the epistemological status of the information (explicit, implied, or uncertain). The system is strictly prompted to prevent the invisible blending of external parametric knowledge with the provided source material. The complete extraction prompts, source-selection criteria, evidence-span
% rules, and examples of the \emph{explicit}, \emph{implied}, and
% \emph{uncertain} labels are provided in the supplementary material.
An LLM processes complete articles, transcripts, or relevant video segments to extract cultural details aligned with the eight categories. For each detail, it identifies the cultural element, associated region and language, and knowledge status as \emph{explicit}, \emph{implied}, or \emph{uncertain}. The extraction prompt prohibits the unmarked inclusion of external parametric knowledge. Complete prompts, source-selection criteria, evidence-span rules, and label examples are provided in the supplementary material.

\noindent\textbf{Stage 2: Verification and De-biasing}
% Six human annotators, preferentially selected for their familiarity with the target communities, audit the extracted claims. This review targets unsupported model hallucinations, incorrect community attributions, unwarranted pan-Indian generalizations, internal community variations, source transcription errors, and contested claims. 
% The annotation process involved 6 primary annotators, 
% 3 adjudicators, and 2 community reviewers.
% Each scenario was independently reviewed by 2 annotators before 
% adjudication. Annotators were recruited based on both linguistic competence 
% and familiarity with the cultural region represented by the source. Eligibility 
% required: (i) professional or native-level proficiency in at least one target 
% language; and (ii) sustained familiarity with at least one represented state, 
% sub-region, or community through residence, family background, academic 
% training, or community participation;
% Annotators were assigned only 
% to examples for which they satisfied the predefined language and regional 
% competence criteria. No annotator evaluated a community-specific claim solely 
% on the basis of broad state-level familiarity. Detailed annotator recruitment criteria, task-assignment rules, conflict-resolution procedures, and
% pre-adjudication agreement statistics for each annotation component are
% reported in the supplementary material.
The annotation team comprised six primary annotators, three adjudicators, and two community reviewers. Each scenario was independently reviewed by two annotators before adjudication. Annotators were selected based on linguistic proficiency and familiarity with the relevant cultural region. Eligibility required: (i) native/professional proficiency in at least one target language; and (ii) familiarity with at least one represented state, sub-region, or community through residence, family background, academic training, or community participation. Annotators reviewed instances matching their predefined linguistic and regional expertise, and community-specific claims were never assigned solely on the basis of broad state-level familiarity. Recruitment criteria, assignment rules and conflict-resolution procedures
% , and pre-adjudication agreement statistics 
are reported in the supplementary material.

% Each validated claim is subsequently classified into one of six rigorous states: \texttt{SOURCE\_SUPPORTED}, \texttt{EXTERNAL\_VERIFIED}, \texttt{COMMUNITY\_ATTESTED}, \texttt{CONTESTED}, \texttt{UNCERTAIN}, or \texttt{REJECTED}.

\noindent\textbf{Stage 3: Scenario and Q1-Q3 Generation:}
% Validated cultural elements are synthesized into concise scenarios featuring at least two interrelated elements. Questions Q1 through Q3 are generated to share a singular reference answer while testing divergent analytical capabilities:
% \begin{itemize}
%     \item \textbf{Q1 Context Identification:} Diagnoses the specific cultural setting represented in the scenario. Example: ``Which festival and specific ritual stage are represented in
% this scene?''
%     \item \textbf{Q2 Element Significance:} Evaluates the cultural diagnostic value of a specific object, action, or relationship. Example: ``Why do the bamboo trays, homemade wheat-and-jaggery sweets,
% and newly cleaned clothes specifically indicate Sandhya Arghya during
% Chhath Puja rather than an ordinary riverbank offering?''
%     \item \textbf{Q3 Interpretation:} Probes the potential misconceptions arising from a generic reading of the scene. Example: ``What would be misunderstood if this scene were interpreted
% through the generic assumption that sun worship occurs only at sunrise?''
% \end{itemize}
% Consequently, Q1-Q3 represent complementary interpretive angles rather than a linear progression of difficulty. The complete scenario-generation prompt, construction constraints, and
% fully worked examples containing the source evidence, scenario, Q1--Q3,
% shared answer, rationale, and scope annotation are provided in the
% supplementary material.
Validated cultural elements are combined into concise scenarios containing at least two interrelated details. Three questions are then generated with a shared reference answer but distinct analytical objectives:
% \begin{itemize}
\textit{Q1 Context Identification:} Identifies the cultural setting represented in the scenario. Example: ``Which festival and ritual stage are depicted in this scene?''
\textit{Q2 Element Significance:} Examines why a specific object, action, or relationship is culturally diagnostic. Example: ``Why do the bamboo trays, wheat-and-jaggery sweets, and freshly cleaned clothes indicate Sandhya Arghya during Chhath Puja rather than an ordinary riverbank offering?'' \textit{Q3 Interpretation:} Tests whether the model can identify misconceptions produced by a generic reading. Example: ``What would be misunderstood if the scene were interpreted under the assumption that sun worship occurs only at sunrise?''
% \end{itemize}
Thus, Q1-Q3 provide complementary interpretive perspectives rather than a linear progression in difficulty. The complete generation prompt, construction constraints, and worked examples containing the source evidence, scenario, questions, shared answer, rationale, and scope annotation are provided in the supplementary material.

\paragraph{Stage 4: Manual Cultural Blind-Spot Injection (Q4)}
% The final question (Q4) is manually constructed around a cultural fact that the source-generation model 
% % (GPT-5.6) 
% either omitted, mishandled, or lacked the parametric knowledge to generate. These ground-truth facts are sourced from secondary verified documents, community experts, annotator lived experience, oral-history archives, or regional-language materials. The supplementary material provides the exact Q4 construction prompt.
Q4 is manually constructed around a culturally specific fact that the source-generation model omitted, misrepresented, or could not generate from its parametric knowledge. These facts are verified using secondary documents, community experts, annotator lived experience, oral-history archives, or regional-language sources. The Q4 construction protocol and prompt are provided in the supplementary material.

\noindent\textbf{Q4 Human-Intervention Levels:}
To accurately reflect the degree of remediation required for culturally grounded queries, we designate this metric as Q4 Intervention Levels rather than generic reasoning levels.

\noindent{Level 1: Directly Answerable (No Meaningful Correction)}
The reference model generates a correct, regionally specific answer without human assistance. 

% \textit{Illustrative Example, Question:} In which state is Bohag Bihu principally celebrated? \textit{Answer:} Assam.

% \textit{Purpose:} Establishes calibration and baseline cultural recall.

\noindent{Level 2: Minor Scaffolding or Correction}
The model exhibits broad parametric knowledge but requires a specific seasonal, regional, linguistic, or community-based manually supplied context to output the correct response. 

% \textit{Illustrative Example, Question:} Which form of Bihu occurs in mid-January and is associated with harvest completion and feasting? \textit{Answer:} Magh Bihu, also called Bhogali Bihu.

% The model may initially output a generic response (e.g., ``Bihu'') but converges on the correct answer once the seasonal constraint is introduced.

\noindent{Level 3: Major Human Correction}
The model correctly identifies a fragment of the cultural practice but hallucinates, conflates, or incorrectly scopes the majority of the response. 

% \textit{Illustrative Structure:} A scenario describes the \textit{Kharna} stage of \textit{Chhath}. The ground-truth fact specifies that, within the documented community, the \textit{vrati} must eat in absolute silence; any interruption constitutes a break in the observance. The model erroneously applies this strict rule to all public offerings. The human correction restricts the claim strictly to the \textit{Kharna} meal and the represented community.
% A Level-3 output retains a correct core relation but necessitates extensive semantic restructuring. While word-edit distances may be logged, this level is strictly assigned based on the necessity of \textbf{claim-level correction}, rather than arbitrary lexical overlap.

\noindent{Level 4: Fully Human-Authored Cultural Blind Spot}
The model's output is unusable, fabricated, irrelevant, or entirely absent. The question, reference answer, and rationale are entirely supplied by human annotators drawing from the verified localized or oral knowledge.

\noindent\textbf{Reference-Model Remediation Levels and Annotation Robustness:}
The four Q4 levels are defined as Reference-Model Remediation
Levels rather than intrinsic difficulty levels. During Q4 construction,
annotators examined outputs produced by three reference-model families:
Gemini-3, GPT-5, and Claude-Sonnet-5. All three models received the same system
instruction, task prompt, source evidence, and decoding configuration so
that differences in their responses reflected model behavior rather than
prompt variation. For each source item, two qualified annotators
independently reviewed the reference-model outputs, verified the localized
cultural fact against the available evidence, and selected or revised the
best-supported question, answer, and rationale. The final annotation and
remediation level were retained only when both annotators agreed on the
culturally correct and appropriately scoped version. Disagreements were
resolved through discussion and re-examination of the source evidence
until consensus was reached. Consequently, the assigned level records the
amount of human correction required during benchmark construction after
consulting multiple reference models; it should not be interpreted as a
universal measure of item difficulty, since another model may know a fact
that was absent or mishandled by the reference models.
Because all reference models were evaluated using a single standardized
prompt, the present analysis measures robustness across model families
but does not isolate sensitivity to alternative prompt formulations.
We leave systematic prompt-perturbation analysis to future work. Complete reference-model outputs, annotation decisions, level-assignment
examples, and agreement analyses across Gemini, GPT, and Claude are
provided in the supplementary material.

% \textit{Illustrative Structure:} A community-specific Bihu \textit{husori} troupe observes a locally attested threshold or kinship gesture. This practice is documented by the annotator and verified by a community reviewer but remains absent from common web corpora.

% Crucially, Level-4 examples must not be released without explicit documentation of their provenance, geographic scope, and community consent.

% \subsection{Operational Assignment Criteria}

% To ensure reproducibility, Intervention Levels must be assigned using a \textbf{frozen reference model, version, prompt, and decoding configuration}. Altering these parameters would destabilize the Q4 difficulty ratings.

\begin{table}[ht]
\centering
\scriptsize
\begin{tabular}{p{0.3cm} p{0.5cm} p{2.8cm} p{2.5cm}}
\toprule
\textbf{Level} & \textbf{Share}&\textbf{Reference-Model Output} & \textbf{Human Intervention} \\
\midrule
1 &35.75\%& Correct and well scoped & Negligible editing \\
2 &34.68\%& Missing a constraint& Factual/scope correction \\
3 &14.59\%& Hallucinated or flattened & Claim-level rewriting \\
4 &14.98\%& Culturally incorrect answer &Fully human-authored \\
\bottomrule
\end{tabular}
\caption{Operational criteria for Q4 Intervention Levels}
\label{tab:q4_criteria}
\end{table}

\noindent\textbf{Multilingual and Community-Sensitive Design:}
Parallel items are translated and verified by speakers proficient in the
target language and familiar with its cultural terminology. Script-controlled
variants include native script, validated Roman transliteration, informal
digital spelling, and code-mixed forms where these reflect authentic use.
Each relevant instance records state, sub-region, community or linguistic
group, ritual setting, source modality, language, script, and scope status.
Scope status indicates whether a practice is widespread, regional,
community-specific, contested, or family-specific. This metadata supports
evaluation of whether a model incorrectly generalizes one documented practice
to an entire state, religion, or language group. Translation prompts, transliteration conventions, language-specific
quality-control procedures, and examples of terminology-preserving and
flattened translations are included in the supplementary material.

% Add the following packages to the preamble:
% \usepackage{tikz}
% \usetikzlibrary{arrows.meta,positioning,fit,calc,shapes.geometric}

\subsection{Dataset Statistics and Annotation Profile}
\label{sec:dataset_statistics}

% \begin{figure}[htbp]
%     \centering
%     \includegraphics[width=0.5\textwidth]{CULTURE Dataset Composition-cropped-converted-from-svg.pdf}
%     \label{CULTURE Dataset Composition}
%     \caption{VIRASAT Dataset Composition.
% Four independently curated subsets merged into one culturally diverse benchmark. Diversity is represented across regions, languages, scripts, communities, sources, and cultural dimensions.}
% \end{figure}

% \begin{figure}[htbp]
%     \centering
%     \includegraphics[width=0.5\textwidth]{02_q4_radial_bars-cropped-converted-from-svg.pdf}
%     \label{q4 radial bars}
%     \caption{Q4 Human-Intervention Levels. Distribution of reference-model corrections across 1,782 human-supervised blind-spot questions. Levels measure the amount of human remediation required, not model-independent logical difficulty}
% \end{figure}

\begin{figure}[t]
\centering

\begin{minipage}[t]{0.48\textwidth}
    \centering
    \includegraphics[width=0.8\linewidth]{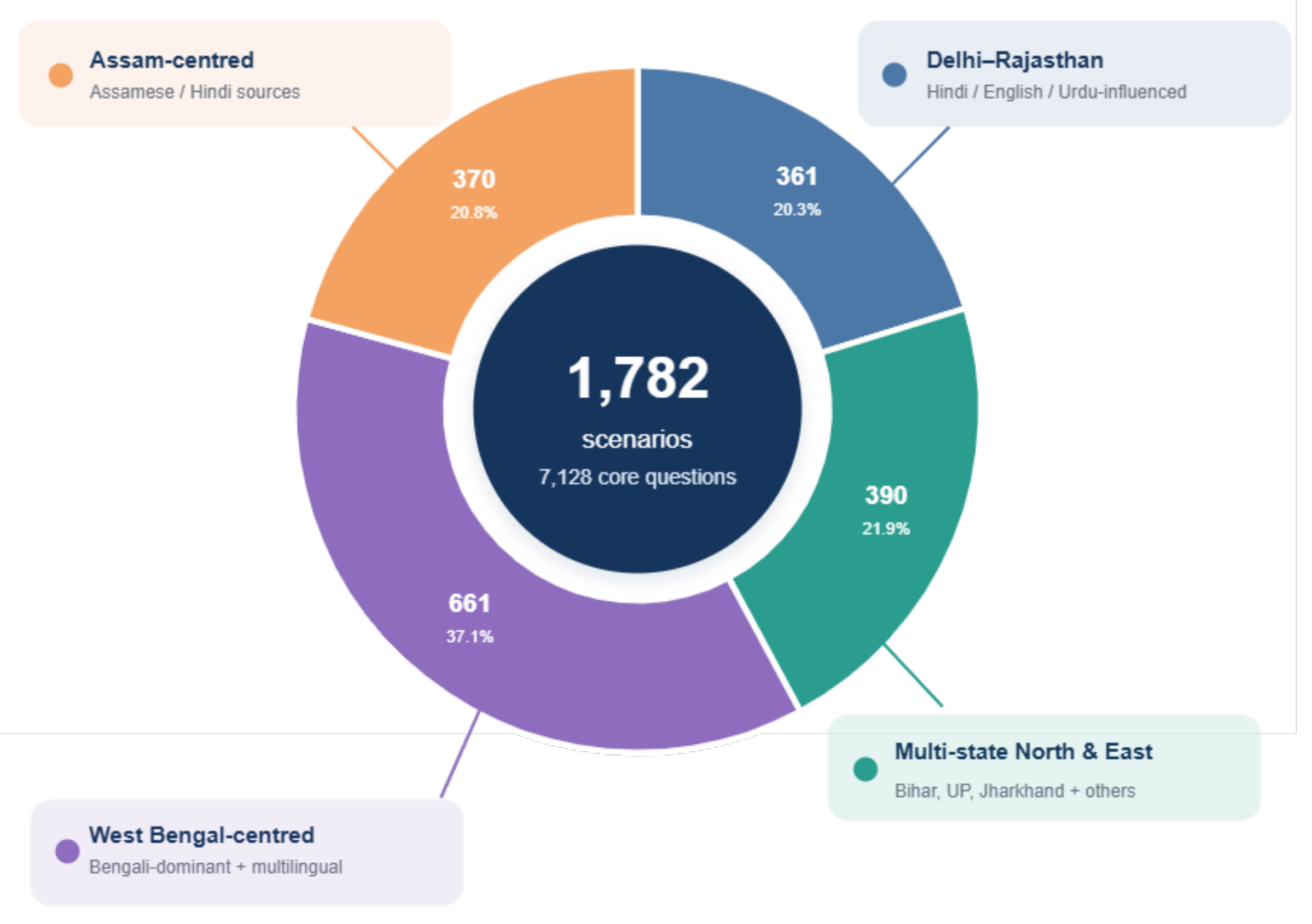}
    \caption{BHASHAVEDA dataset composition. Four independently curated subsets merged into a culturally diverse benchmark. Diversity spans regions, languages, scripts, communities, sources, and cultural dimensions.}
    \label{fig:dataset_composition}
\end{minipage}
\hfill
\begin{minipage}[t]{0.48\textwidth}
    \centering
    \includegraphics[width=0.8\linewidth]{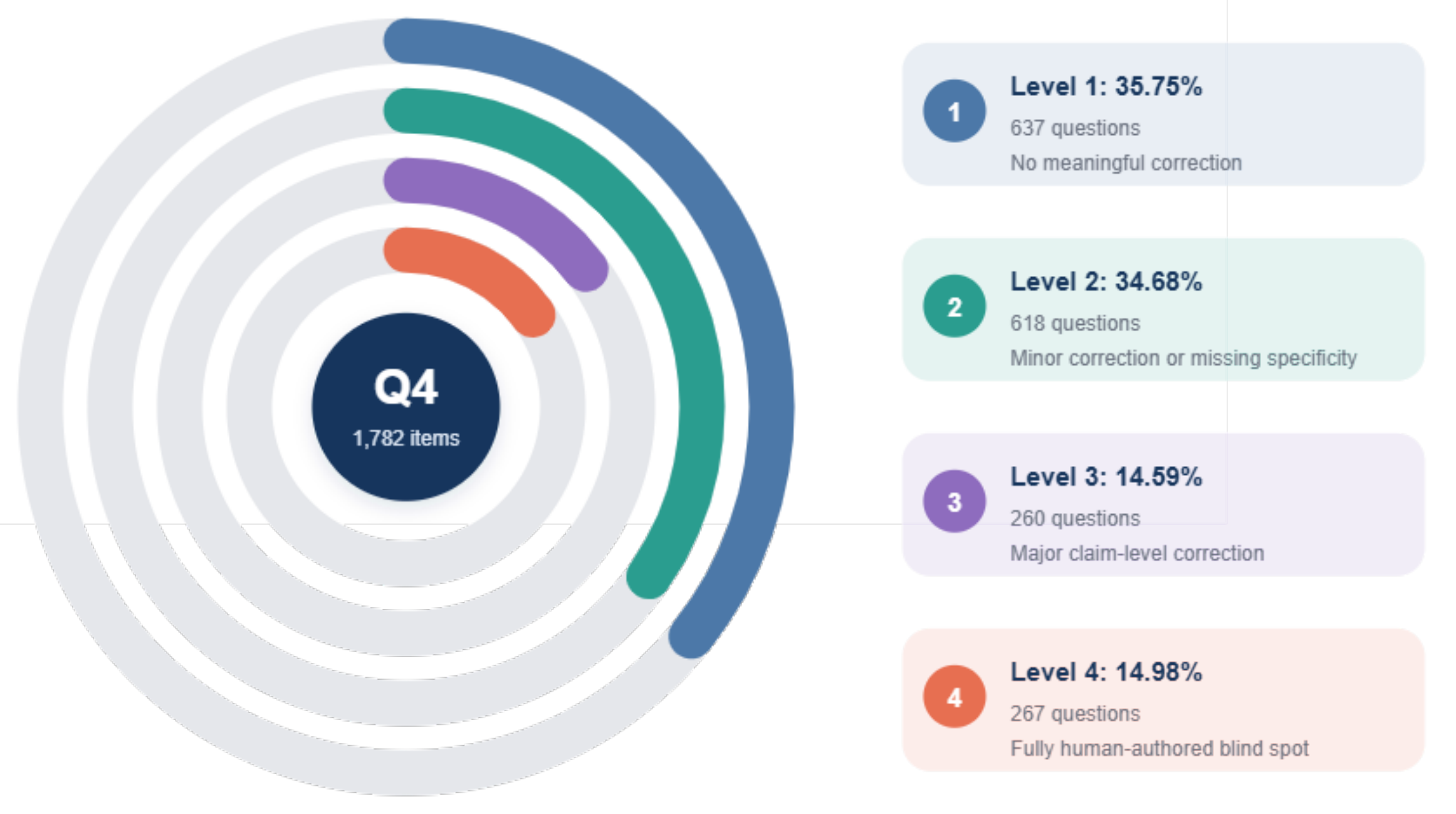}
    \caption{Human intervention levels for 1,782 blind-spot questions. Levels denote the amount of human correction required rather than the intrinsic logical difficulty of the questions.}
    \label{fig:human_intervention}
\end{minipage}

\end{figure}
\noindent\textbf{Dataset composition:}
BHASHAVEDA contains \textbf{1,782 culturally grounded scenarios} organized into four regions of India: %regional subsets
Delhi-Rajasthan (361), multi-state North and East India (390), West Bengal-centred (661), and Assam-centred (370). Each scenario includes three complementary questions sharing a reference answer (Q1-Q3) and one manually supervised cultural blind-spot question (Q4), yielding \textbf{7,128 unique question-answer items}. Human-translated English, Hindi, and Bengali versions produce \textbf{21,384 language-specific evaluation instances}. The source material spans variety of languages, such as English, Hindi, Bengali, Assamese, Santhali, code-mixed Hindi-English, and Hindi containing Urdu vocabulary. The multi-state subset uses 107
distinct source URLs, comprising 31 videos, one Wikipedia page, and 75
regional news, educational, cultural, or reference websites. The West
Bengal-centred subset uses 123 distinct sources: 102 videos supporting
599 scenarios, five Wikipedia sources supporting 14 scenarios, and 16
other websites supporting 48 scenarios. The Assam-centred subset uses
93 distinct YouTube sources for 370 scenarios.
Scenarios contain an average of \textbf{2.98 sentences}, while question comprises average of \textbf{1.07 sentences}. The shared Q1-Q3 answers contain \textbf{1.32 sentences}, compared with \textbf{2.09 sentences} for Q4 answers, reflecting the greater explanatory details required for manually supervised cultural facts.

The benchmark uses a multi-label taxonomy covering eight cultural dimensions. In the harmonized subsets, the most frequent categories are Local Ecology and Livelihood (581), Folklore and Oral History (438), Festivals and Seasonal Cycles (436), Kinship and Etiquette (400), Cultural Misconceptions and Clarifications (399), Clothing and Symbols (391), Music, Dance, and Performance (358), and Food and Ritual Meals (294). Category totals exceed the number of scenarios because each instance may receive multiple labels.
Q4 items are distributed across four human-intervention levels: \textbf{637 Level~1 (35.75\%)}, \textbf{618 Level~2 (34.68\%)}, \textbf{260 Level~3 (14.59\%)}, and \textbf{267 Level~4 (14.98\%)}. The source collection is predominantly video-based, supplemented by regional news, educational portals, cultural websites, reference pages, and other documentary sources. Annotation revealed recurring errors involving unsupported ritual completion, cultural flattening, incorrect community scope, and theory--evidence mismatch; these observations informed the benchmark's provenance, adjudication, and intervention-level guidelines. A complete provenance audit, including source counts and distributions,
source-date ranges, evidence-span statistics, and annotation agreement, is reported in the supplementary
material.

\begin{table*}[t]
\centering

\scriptsize
\setlength{\tabcolsep}{4pt}

\begin{tabular}{lcccccccc}
\toprule
\textbf{LLM} &
\shortstack{\textbf{Answer}\\\textbf{Correctness}} &
\shortstack{\textbf{Source}\\\textbf{Support}} &
\shortstack{\textbf{Cultural}\\\textbf{Specificity}} &
\shortstack{\textbf{Local}\\\textbf{Terminology}} &
\shortstack{\textbf{Community}\\\textbf{Scope}} &
\shortstack{\textbf{Rationale}\\\textbf{Completeness}} &
\shortstack{\textbf{No Unsupported}\\\textbf{Additions}} &
\shortstack{\textbf{Variation /}\\\textbf{Uncertainty}}\\
\midrule

Gemma-4-12B
& \textbf{3.21}/0.77
& 3.01/0.69
& 4.62/0.85
& 4.33/0.75
& 3.68/0.67
& \textbf{2.67}/0.80
& 2.69/0.85
& 2.68/0.66\\

Qwen3.5-27B
& 2.27/0.82
& 3.75/0.85
& 4.50/0.77
& 4.25/0.80
& 4.01/0.79
& 2.29/0.75
& 3.13/0.84
& 2.75/0.68 \\

DeepSeek-VL2T
& 2.52/0.79
& \textbf{4.01}/0.68
& \textbf{4.85}/0.77
& \textbf{4.54}/0.79
& \textbf{4.75}/0.74
& 2.50/0.80
& 3.25/0.78
& 2.25/0.71 \\

Kimi-K2.5
& 2.21/0.76
& 3.84/0.79
& 4.81/0.74
& 4.43/0.80
& 4.61/0.72
& 2.24/0.83
& 2.82/0.68
& 2.46/0.71 \\

Llama-4-Scout
& 2.01/0.71
& 2.67/0.69
& 4.33/0.75
& 3.69/0.67
& 3.33/0.81
& 2.01/0.74
& 2.31/0.72
& \textbf{3.00}/0.77 \\

Phi-4-VL
& 1.67/0.75
& 3.68/0.67
& 4.01/0.79
& 3.13/0.70
& 3.68/0.73
& 1.60/0.76
& \textbf{3.67}/0.81
& 2.69/0.70 \\

Video-LLaVA
& 2.13/0.80
& 2.33/0.71
& 4.30/0.75
& 4.01/0.72
& 3.38/0.68
& 2.01/0.66
& 2.34/0.70
& 2.67/0.74 \\

SmolVLM
& 1.33/0.69
& 3.01/0.70
& 4.12/0.77
& 2.67/0.67
& 4.34/0.80
& 1.30/0.65
& 2.67/0.68
& \textbf{3.00}/0.71 \\

\bottomrule
\end{tabular}%
\caption{Human evaluation scores/Cohen $\kappa$ scores. Each cell reports mean criterion score / model-specific Cohen's $\kappa$. All criteria are rated on a five-point scale, where higher values indicate better performance.}
\label{tab:human_evaluation_by_llm}
\end{table*}
\section{Evaluation Tasks}

% Every model receives the same author-verified cultural scenario and the same question. The representation of the supporting source evidence depends on both the original source modality and the model’s supported input modality.
% For instances derived from a video source, we use the corresponding source clip rather than the complete video. For every multimodal model, we uniformly sample eight frames from the clip in chronological order. The sampled frame indices are fixed once for each instance and reused across all multimodal models, ensuring that every multimodal model observes exactly the same visual evidence. We use a fixed frame-based representation because Video-LLaVA, one of our evaluated baselines, processes videos as sequences of frames; using the same eight-frame input therefore provides a common representation supported by all the evaluated multimodal models. Raw video streams, audio, and source URLs are not provided. Text-only models instead receive the transcript associated with the same video clip.
% For instances derived from a document source, the supporting document is included as part of the input. Models capable of processing document or visual inputs receive the source PDF/document, whereas text-only models receive its extracted textual content. The same source document and relevant content are used for all models; no model receives an independently generated summary. We have added the complete prompt templates, frame-sampling procedure, source preprocessing details, and decoding parameters to the supplementary material.
All models receive the same question for each instance. In grounded settings, they also receive the same author-verified cultural scenario and aligned source evidence, adapted only to the model's supported input modality.
For video-derived instances, multimodal models receive eight chronologically ordered frames uniformly sampled from the corresponding source clip. Frame indices are fixed per instance and reused across models, ensuring identical visual evidence. This frame-based representation provides a common input format compatible with all evaluated multimodal models, including Video-LLaVA. Text-only models receive the transcript aligned with the same clip. Raw video streams, audio, full videos, and source URLs are not provided.
For document-derived instances, models with document or visual-input support receive the original PDF or document, whereas text-only models receive its extracted text. All models use the same source content; no model receives an independently generated summary. All experiments were conducted using three NVIDIA A100-80GB GPUs and monitored using~\cite{agarwal2026gpualertzeroinstrumentationprocessboundarymonitor}. Complete prompt templates, preprocessing procedures, decoding parameters, and representative inputs are provided in the supplementary material.

\noindent\textit{\textbf{Task A:} Closed-Book Cultural Knowledge}

\noindent\textbf{Input:} Question only. 
% \textbf{Objective:} Evaluates the model's parametric retention of culturally specific facts without the aid of external context. 
\textbf{Objective:} Measures the model's parametric knowledge of culturally specific information without external context.
% This serves as a baseline for measuring memorized cultural knowledge versus grounded reasoning.

% \noindent\textit{\textbf{Task B:} Scenario-Grounded Generative Reasoning}

% \noindent\textbf{Input:} The verified scenario, question, and modality-native
% source evidence: eight fixed sampled frames for video-derived multimodal
% inputs, the aligned transcript for text-only models, and the corresponding
% document or extracted text for document-derived items. 
% \textbf{Objective:} Assesses the model's ability to synthesize contextualized responses.
% Illustrative input instances for every model and source-modality
% combination are provided in the supplementary material.
\noindent\textit{\textbf{Task B: Scenario-Grounded Generative Reasoning}}

\noindent\textbf{Input:} The verified scenario, question, and aligned source evidence: eight fixed frames for video-derived multimodal inputs, the corresponding transcript for text-only models, and the original document or extracted text for document-derived instances.
\textbf{Objective:} Evaluates the model's ability to generate contextually grounded responses.
% Models are required to generate structured outputs formatted as follows:
% \texttt{Answer: [Direct response]} \\
% \texttt{Region/Community: [Specific cultural locus]} \\
% \texttt{Evidence from Scenario: [Supporting details]} \\
% \texttt{Concise Cultural Rationale: [Logical derivation]} \\
% \texttt{Uncertainty or Variation: [Known intra-community differences]}

% \subsection{Task C: Source-Grounded Multimodal Alignment}
% \textbf{Input:} Raw documentary sources, including articles, transcripts, video segments, or interleaved frames and transcripts. \\
% \textbf{Objective:} Evaluates precise structural and temporal localization. Beyond generating an answer, the model must explicitly align its cultural claims with the multimodal evidence by extracting accurate supporting quotes, sentence IDs, video frame IDs, or temporal timestamps.

\noindent\textit{\textbf{Task C:} Q1-Q3 Triangulation and Consistency Analysis}

% \noindent Models independently answer the three interconnected questions (Q1-Q3) derived from a single scenario. Detailed discussions are provided in the supplementary material. Evaluation metrics quantify:
% \begin{enumerate}
%     \item The isolated correctness of each individual answer;
%     \item Whether all three generated responses successfully converge on the shared reference concept;
%     \item The logical compatibility of the evidence cited across all three rationales; and
%     \item Whether a specific interpretive framing triggers a regression into pan-Indian cultural shortcuts or hallucinations.
% \end{enumerate}
\noindent Models independently answer three interconnected questions derived from the same scenario. We evaluate 
the correctness of each response;
convergence of all three responses on the shared reference concept;
consistency of the evidence and reasoning across responses; and susceptibility to pan-Indian generalizations or unsupported cultural interpretations.
Detailed evaluation procedures and examples are provided in the supplementary material.

% Formal definitions of answer correctness, Triad Convergence,
% All-Three Correct, Cross-Question Contradiction, and Framing Regression,
% together with complete model- and language-wise results, are provided in
% the supplementary material.

\noindent\textit{\textbf{Task D:} Q4 Cultural Blind-Spot Evaluation}

% \noindent To isolate a model's capacity to handle marginalized or hyper-local knowledge, we report performance on two distinct variants of the manually injected Q4 facts:
% \noindent\textbf{Q4-Knowledge (Parametric Test):} The manual fact remains hidden. This measures whether the target model inherently possesses the localized community knowledge within its pre-trained weights.
% \noindent\textbf{Q4-Grounded (Fidelity Test):} The manual fact is explicitly supplied in the prompt. This evaluates whether the model can faithfully utilize unfamiliar, community-attested knowledge without overwriting it with a more dominant, familiar cultural prior. Complete Q4-Knowledge and Q4-Grounded results, including grounding gain,
% supported-claim precision, cultural-entity F1, scope accuracy, etc., are reported in the supplementary material.
\noindent We evaluate manually introduced Q4 knowledge as follows:

\noindent\textbf{Q4-Knowledge (Parametric Test):} The community-attested fact is withheld, testing whether the model already possesses the relevant localized knowledge.

\noindent\textbf{Q4-Grounded (Fidelity Test):} The fact is explicitly provided, testing whether the model can faithfully use unfamiliar community-attested evidence without replacing it with a dominant or more familiar cultural prior.
Complete Q4 results, including grounding gain, supported-claim precision, cultural-entity F1, and scope accuracy, are reported in the supplementary material.

\subsection{Human Evaluation}

Human evaluation is conducted on a fixed, stratified sample of 200 scenarios. For each scenario, all four questions (Q1-Q4) are evaluated in English, Hindi, and Bengali across eight models, yielding $200 \times 4 \times 3 = 2{,}400$ outputs per model and $19{,}200$ outputs overall. Each model contributes 800 outputs per language and 600 per question type.
All models are evaluated on the same scenario-question-language combinations, and every multimodal model receives identical items. Evaluation follows the scenario- and source-grounded setting defined in Task~B. The sample is stratified by regional subset, cultural category, source type, and Reference-Model Remediation Level.
Each anonymized output is independently rated by two qualified evaluators who are blind to model identity. Ratings use a five-point scale across eight criteria: (i) answer correctness, (ii) source-evidence support, (iii) cultural specificity, (iv) preservation of local terminology, (v) community-scope accuracy, (vi) rationale completeness, (vii) absence of unsupported cultural additions, and (viii) recognition of cultural variation or uncertainty.
Inter-rater agreement is measured using Cohen's kappa. Disagreements involving culturally contested claims are resolved by a community reviewer rather than by majority voting alone. Complete rating instructions, criterion anchors, assignment and randomization procedures, worked examples, agreement statistics, and subgroup analyses by model, language, and question type are provided in the supplementary material.

% \begin{table}[t]
% \centering
% \small
% \begin{tabular}{p{3.1cm}p{4.8cm}}
% \toprule
% \textbf{Metric Group} & \textbf{Metrics} \\
% \midrule
% Answer Quality &
% BLEU-1, METEOR, ROUGE-1/2/L, BERTScore, CIDEr, Distinct-1/2 \\

% Rationale Quality &
% BLEU, METEOR, ROUGE, BERTScore between generated and gold rationales \\

% Cultural Grounding &
% Entity Precision, Recall, F1 over Region, Community, Festival, Ritual, Food, Garment, Language, Deity, Performance and Ecology entities \\

% Evidence Grounding &
% Evidence Faithfulness (EF), Unsupported Claim Rate (UCR) \\

% Consistency &
% Answer-Rationale Consistency, Triangulation Consistency, Joint Correct Triangulation, Multilingual Consistency \\

% Human Evaluation &
% Correctness, Evidence Support, Cultural Specificity, Terminology Preservation, Community Scope, Completeness, Unsupported Additions, Uncertainty Recognition (5-point Likert) \\
% \bottomrule
% \end{tabular}
% \caption{Summary of evaluation metrics used in our benchmark.}
% \label{tab:metrics}
% \end{table}

% \subsection{Evaluation Metrics}

% We evaluate models using standard answer-generation metrics (BLEU-1, METEOR, ROUGE-1/2/L, CIDEr, Distinct-1/2, and BERTScore), together with culturally grounded evaluation protocols. Beyond answer correctness, we measure rationale quality, cultural entity recovery, evidence faithfulness, multilingual consistency, and human evaluation. Table~\ref{tab:metrics} summarizes all evaluation criteria, while detailed metric definitions are provided in the supplementary material.

\section{Results}
\begin{table*}[t]
\centering
\scriptsize
\setlength{\tabcolsep}{3.5pt}
\renewcommand{\arraystretch}{1.1}

\begin{tabular}{lccccccc}
\toprule
\textbf{Model} &
\textbf{BLEU} &
\textbf{CIDEr} &
\textbf{METEOR} &
\textbf{D1} &
\textbf{D2} &
\textbf{BERT} &
\textbf{R-L} \\
\midrule

Kimi-K2.5~\cite{team2026kimi} &
\textbf{30.8}/\textbf{12.4} &
0.371/\textbf{0.112} &
24.2/\textbf{14.5} &
43.3/45.1 &
86.6/88.3 &
\textbf{60.0}/\textbf{49.2} &
18.0/\textbf{9.8} \\

Qwen3.5-27B~\cite{team2026qwen3} &
30.2/11.9 &
\textbf{0.566}/0.098 &
\textbf{27.2}/13.8 &
\textbf{43.8}/\textbf{45.6} &
86.0/\textbf{88.7} &
59.9/48.7 &
16.3/9.4 \\

Gemma-4-12B~\cite{team2026gemma} &
28.7/10.2 &
0.239/0.081 &
21.0/12.0 &
39.3/41.2 &
83.5/85.1 &
56.0/46.3 &
13.0/7.9 \\

Llama-4-Scout~\cite{adcock2026llama} &
23.5/10.8 &
0.390/0.089 &
19.8/13.1 &
34.0/42.7 &
78.9/86.5 &
51.8/47.1 &
15.0/8.8 \\

Phi-4-VL~\cite{abdin2024phi} &
22.4/9.5 &
0.844/0.074 &
31.9/11.8 &
38.9/40.3 &
80.0/81.9 &
58.4/44.8 &
22.0/8.1 \\

DeepSeek-VL2-Tiny~\cite{wu2024deepseek} &
22.0/8.7 &
0.576/0.065 &
29.3/10.5 &
40.1/36.8 &
84.8/80.2 &
59.7/43.5 &
19.1/7.2 \\

Video-LLaVA~\cite{lin2024video} &
21.2/8.9 &
0.615/0.071 &
28.2/10.9 &
39.6/41.5 &
83.0/84.2 &
60.7/44.2 &
18.6/7.6 \\

SmolVLM~\cite{marafioti2025smolvlm} &
19.3/7.6 &
0.660/0.058 &
26.6/9.8 &
40.3/42.0 &
80.0/82.4 &
56.6/42.8 &
18.6/7.0 \\

MiniMax-M2.5~\cite{chen2026minimax} &
13.8/5.4 &
0.284/0.042 &
22.9/8.3 &
34.1/35.8 &
75.1/76.9 &
54.8/40.1 &
16.4/5.9 \\

Step-3.5-Flash~\cite{huang2026step} &
11.0/4.1 &
0.320/0.035 &
19.4/7.1 &
33.0/34.5 &
73.6/75.2 &
53.6/38.6 &
13.3/4.8 \\

MiMo-V2-Flash~\cite{xiao2026mimo} &
9.5/3.8 &
0.594/0.039 &
26.9/7.6 &
30.1/32.8 &
69.6/71.5 &
56.1/39.3 &
19.6/5.2 \\

Mistral-7B~\cite{jiang2023mistral} &
7.9/3.0 &
0.176/0.028 &
19.8/6.5 &
31.3/33.0 &
70.9/72.4 &
53.8/37.9 &
12.1/4.2 \\

\bottomrule
\end{tabular}

\caption{Performance comparison on the English split. Each cell is reported as \textbf{Scenario-Grounded/Closed-Book (No Scenario)}. Best results within each setting are highlighted in \textbf{bold}. Here, Dn=Distinct n, BERT=BERTScore-F1, R-L=Rouge-l F1}
\label{tab:scenario_vs_noscenario}
\end{table*}
\noindent\textbf{Impact of Contextual Cultural Evidence:}
 A central goal of BHASHAVEDA is to determine whether models perform
\emph{evidence-grounded cultural reasoning} rather than rely on memorized
associations. We therefore compare two settings: \textbf{Closed-book}, in
which the model receives only the question, and \textbf{Scenario-grounded}, in which it also receives the corresponding cultural scenario along with the supporting Video/Document. Results on
English, Hindi, and Bengali splits are reported in Tables~\ref{tab:scenario_vs_noscenario},~\ref{tab:hindi_question},~\ref{tab:bengali_answer}.
Providing contextual evidence consistently improves all semantic similarity
metrics. For example, Kimi-K2.5 improves from 12.4 to 30.8 in BLEU, 14.5 to
24.2 in METEOR, 49.2 to 60.0 in BERTScore, and 9.8 to 18.0 in ROUGE-L.
Qwen3.5-27B shows comparable gains, with BLEU increasing from 11.9 to 30.2
and METEOR from 13.8 to 27.2. Similar improvements are observed for smaller
VLMs, including DeepSeek-VL2-Tiny, Phi-4-VL, Video-LLaVA, and SmolVLM.
% These consistent gains indicate that PARAMPARA rewards the use of supplied cultural evidence rather than factual recall alone.
Distinct-1 and Distinct-2 generally decrease slightly after grounding. This
does not necessarily indicate poorer generation; instead, models produce
more evidence-constrained responses with less unsupported lexical variation.
The gains in BLEU, METEOR, BERTScore, and ROUGE-L therefore reflect improved
semantic fidelity and grounding rather than greater response diversity.

% Kimi-K2.5 achieves the highest grounded BLEU (30.8), BERTScore (60.0),
% ROUGE-L (18.0), and Distinct-2 (86.6), while Qwen3.5-27B performs best on
% CIDEr (0.566), METEOR (27.2), and Distinct-1 (43.8). Nevertheless, the
% moderate absolute scores show that culturally faithful reasoning remains
% challenging even when relevant evidence is available.
No single model dominates all metrics. Kimi-K2.5 achieves the highest grounded BLEU-1, whereas Phi-4-VL leads on CIDEr, METEOR, and ROUGE-L, and Video-LLaVA obtains the highest BERTScore. This disagreement illustrates the limitations of relying on a single reference-based metric for open-ended cultural reasoning.
Overall, these findings support the central premise of BHASHAVEDA: successful
performance requires models to integrate localized evidence with parametric
knowledge to produce culturally specific and semantically grounded
explanations.

\begin{table}[t]
\centering
\scriptsize
\setlength{\tabcolsep}{0.1pt}

\begin{tabular}{p{0.8cm}ccccccc}
\toprule
\textbf{Model} &
\textbf{BLEU} &
\textbf{CIDEr} &
\textbf{METEOR} &
\textbf{D1} &
\textbf{D2} &
\textbf{BERT} &
\textbf{R-L} \\
\midrule

Kimi-K2.5 &
\textbf{29.6}/\textbf{11.9} &
0.356/\textbf{0.108} &
23.2/\textbf{13.9} &
41.6/43.3 &
83.1/84.8 &
57.6/\textbf{47.2} &
17.3/\textbf{9.4} \\

Qwen3.5-27B &
29.0/11.4 &
\textbf{0.543}/0.094 &
\textbf{26.1}/13.2 &
\textbf{42.0}/\textbf{43.8} &
82.6/\textbf{85.2} &
57.5/46.8 &
15.6/9.0 \\

Gemma-4-12B &
27.6/9.8 &
0.229/0.078 &
20.2/11.5 &
37.7/39.6 &
80.2/81.7 &
53.8/44.4 &
12.5/7.6 \\

Llama-4-Scout &
22.6/10.4 &
0.374/0.085 &
19.0/12.6 &
32.6/41.0 &
75.7/83.0 &
49.7/45.2 &
14.4/8.4 \\

Phi-4-VL &
21.5/9.1 &
0.810/0.071 &
30.6/11.3 &
37.3/38.7 &
76.8/78.6 &
56.1/43.0 &
21.1/7.8 \\

DeepSeek-VL2T &
21.1/8.4 &
0.553/0.062 &
28.1/10.1 &
38.5/35.3 &
81.4/77.0 &
57.3/41.8 &
18.3/6.9 \\

Video-LLaVA &
20.4/8.5 &
0.590/0.068 &
27.1/10.5 &
38.0/39.8 &
79.7/80.8 &
58.3/42.4 &
17.9/7.3 \\

SmolVLM &
18.5/7.3 &
0.634/0.056 &
25.5/9.4 &
38.7/40.3 &
76.8/79.1 &
54.3/41.1 &
17.9/6.7 \\

MiniMax-M2.5 &
13.2/5.2 &
0.273/0.040 &
22.0/8.0 &
32.7/34.4 &
72.1/73.8 &
52.6/38.5 &
15.7/5.7 \\

Step-3.5-Flash &
10.6/3.9 &
0.307/0.034 &
18.6/6.8 &
31.7/33.1 &
70.7/72.2 &
51.5/37.1 &
12.8/4.6 \\

MiMo-V2-Flash &
9.1/3.6 &
0.570/0.037 &
25.8/7.3 &
28.9/31.5 &
66.8/68.6 &
53.9/37.7 &
18.8/5.0 \\

Mistral-7B &
7.6/2.9 &
0.169/0.027 &
19.0/6.2 &
30.0/31.7 &
68.1/69.5 &
51.6/36.4 &
11.6/4.0 \\

\bottomrule
\end{tabular}
\caption{Performance comparison on the Hindi split. Each cell reports \textbf{Scenario-Grounded / Closed-Book (No Scenario)}. Best results within each setting are shown in \textbf{bold}.}
\label{tab:hindi_question}
\end{table}

\begin{table}[t]
\centering
\scriptsize
\setlength{\tabcolsep}{0.1pt}
\renewcommand{\arraystretch}{1.1}

\begin{tabular}{lccccccc}
\toprule
\textbf{Model} & \textbf{BLEU} & \textbf{CIDEr} & \textbf{METEOR} & \textbf{D1} & \textbf{D2} & \textbf{BERT} & \textbf{R-L}\\
\midrule

Kimi-K2.5 & \textbf{28.9}/\textbf{10.7} & 0.351/\textbf{0.094} & 22.6/\textbf{12.8} & 40.7/41.8 & 81.3/82.4 & \textbf{56.5}/\textbf{45.5} & 17.0/\textbf{8.7}\\
Qwen3.5-27B & 28.1/10.3 & \textbf{0.525}/0.082 & \textbf{25.1}/12.2 & \textbf{41.0}/\textbf{42.2} & \textbf{80.8}/\textbf{82.7} & 56.2/45.0 & 15.2/8.3\\
Gemma-4-12B & 26.7/8.9 & 0.218/0.069 & 19.2/10.6 & 36.8/38.1 & 78.4/79.3 & 52.5/42.9 & 12.1/6.9\\
DeepSeek-VL2T & 21.9/7.4 & 0.359/0.055 & 18.2/9.2 & 31.8/33.9 & 73.8/74.5 & 48.4/40.2 & 13.9/6.2\\
Llama-4-Scout & 20.8/9.4 & 0.786/0.076 & 29.5/11.6 & 36.3/39.6 & 75.2/80.7 & 54.8/43.7 & 20.3/7.7\\
Phi-4-VL & 20.5/8.2 & 0.533/0.063 & 27.1/10.4 & 37.5/37.2 & 79.5/76.3 & 55.9/41.6 & 17.7/7.1\\
Video-LLaVA & 19.6/7.7 & 0.568/0.060 & 26.0/9.6 & 37.0/38.3 & 77.8/78.5 & 56.8/41.0 & 17.2/6.7\\
SmolVLM & 17.8/6.5 & 0.611/0.049 & 24.5/8.6 & 37.7/38.8 & 75.0/76.8 & 53.0/39.7 & 17.1/6.1\\
MiniMax-M2.5 & 12.8/4.5 & 0.261/0.035 & 21.1/7.2 & 31.8/32.9 & 70.4/71.6 & 51.4/37.1 & 15.1/5.1\\
Step-3.5-Flash & 10.1/3.4 & 0.294/0.029 & 17.9/6.2 & 30.8/31.7 & 68.9/70.0 & 50.2/35.8 & 12.4/4.0\\
MiMo-V2-Flash & 8.8/3.1 & 0.548/0.033 & 24.8/6.7 & 28.0/30.2 & 65.2/66.5 & 52.6/36.4 & 18.1/4.4\\
Mistral-7B & 7.2/2.4 & 0.161/0.023 & 18.2/5.7 & 29.2/30.3 & 66.4/67.3 & 50.3/35.0 & 11.2/3.5\\

\bottomrule
\end{tabular}
\caption{Performance comparison on the Bengali split. Each cell reports \textbf{Scenario-Grounded / Closed-Book}.}
\label{tab:bengali_answer}
\end{table}

\noindent\textbf{Cross-Lingual Cultural Reasoning:}
% We evaluate cross-lingual cultural reasoning on the English, Hindi, and Bengali subsets of PARAMPARA. Unlike benchmarks focused primarily on translation or factual question answering, PARAMPARA requires models to preserve regional practices, cultural terminology, symbolic meanings, and contextual relationships across languages.
% Performance generally declines from English to Hindi and Bengali across BLEU, METEOR, BERTScore, and ROUGE-L. Kimi-K2.5 and Qwen3.5-27B remain the strongest models across languages, whereas smaller LLMs and lightweight VLMs show larger degradation. Their non-English responses more frequently omit culturally relevant concepts or replace specific explanations with generic descriptions.
% The relative ranking of the leading models remains broadly stable. Kimi-K2.5 achieves the strongest overall lexical and semantic alignment, while Qwen3.5-27B performs particularly well on CIDEr and METEOR. However, all models struggle more with community-specific terminology, regional customs, and symbolic references in Hindi and Bengali.
% These errors suggest that current multilingual models often capture broad cultural themes without adequately representing localized variation. PARAMPARA exposes this limitation by jointly evaluating multilingual understanding, contextual grounding, and culturally faithful reasoning.
We evaluate cross-lingual cultural reasoning on the English, Hindi, and
Bengali subsets. Unlike translation-oriented benchmarks, BHASHAVEDA requires
models to preserve regional practices, cultural terminology, symbolic
meanings, and contextual relations across languages.
Performance generally decreases from English to Hindi and Bengali across
BLEU, METEOR, BERTScore, and ROUGE-L. Kimi-K2.5 and Qwen3.5-27B remain the
strongest models, while smaller LLMs and lightweight VLMs exhibit larger
drops. Their non-English responses more often omit culturally salient
concepts or replace region-specific explanations with generic descriptions. Detailed discussion is present in the supplementary material.

\noindent\textbf{Rationale Similarity and Entity Recovery:}
% \begin{figure}[htbp]
%     \centering
%     \includesvg[width=0.5\textwidth]{rational.svg}
%     \caption{Rationale evaluation across models using lexical, semantic,
%     and cultural entity-alignment metrics.}
%     \label{fig:rationale_radar}
% \end{figure}
% We conduct a preliminary diagnostic analysis of 1000 generated rationales. As shown in Table~\ref{tab:pilot_rationale}, the generated rationales obtain
% an overall BERTScore-F1 of 84.94, while BLEU-1, METEOR, and ROUGE-L reach
% 28.54, 17.57, and 18.19, respectively. The large difference between semantic
% and lexical similarity suggests that the models remain close
% to the reference while expressing the reasoning through different wording.
% However, the relatively low ROUGE-2 score of 3.66 indicates limited recovery
% of the multi-token relations expressed in the annotated rationale.
% DeepSeek Vision achieves the strongest lexical alignment, obtaining the
% highest BLEU-1, METEOR, ROUGE-1, and ROUGE-2 scores. Qwen obtains the highest
% BERTScore-F1 and the strongest micro-averaged cultural-entity F1. Gemma
% achieves the highest ROUGE-L and the highest macro entity F1, whereas
% Kimi-K2.5 produces the highest Distinct-2 score but lower reference and entity
% alignment. This pattern demonstrates that rationale diversity
% does not imply cultural faithfulness: a model may produce
% lexically varied explanations while failing to recover the entities and
% relations emphasized by the gold annotation.
We conduct a diagnostic analysis of 200 generated rationales per model. As shown in
Table~\ref{tab:rationale_evaluation}, the rationales obtain an overall
BERTScore-F1 of 84.49, compared with BLEU-1 of 24.14, METEOR of 15.1, and
ROUGE-L of 16.81. The gap between semantic and lexical similarity indicates
that models often preserve the general meaning of the reference rationale
while using different phrasing. However, the low ROUGE-2 score suggests limited recovery of multi-token relations and compositional reasoning patterns.
DeepSeek achieves the strongest lexical alignment, leading in BLEU-1,
METEOR, ROUGE-1, and ROUGE-2. Qwen obtains the highest BERTScore-F1 and
micro-averaged cultural-entity F1, while Gemma achieves the highest ROUGE-L
and macro-averaged entity F1. Kimi-K2.5 produces the highest Distinct-2 score
but weaker reference and entity alignment.
These results show that rationale diversity is not equivalent to cultural
faithfulness. A model may produce varied explanations while failing to
recover the entities and relations emphasized in the reference annotation.

\begin{table}[t]
\centering
\scriptsize

\setlength{\tabcolsep}{0.1pt}
\renewcommand{\arraystretch}{1.05}
% \resizebox{\columnwidth}{!}{%
\begin{tabular}{p{0.8cm}rrrrrrrrrrr}
\toprule
\textbf{Model} &
\textbf{B-1} &
\textbf{B-F1} &
\textbf{MET.} &
\textbf{R-1} &
\textbf{R-L} &
\textbf{D1} &
\textbf{D2} &
\textbf{E-F1} &
\textbf{MMER} &
\textbf{Prec.} &
\textbf{Rec.} \\
\midrule

DeepSeek &
\textbf{31.85} & 85.34 & \textbf{20.83} &
\textbf{34.19} & 18.08 & 52.94 & 84.46 &
14.29 & 0.75 & 21.43\% & 10.71\% \\

Llama-4-S &
26.13 & 84.92 & 16.22 &
30.32 & 17.43 & 61.03 & 93.99 &
19.35 & 1.00 & 30.00\% & 14.29\% \\

Phi-4-VL &
17.54 & 83.72 & 12.04 &
23.57 & 16.59 & 63.16 & \textbf{96.40} &
7.41 & 0.33 & 16.67\% & 4.76\% \\

Qwen3.5 &
28.85 & \textbf{85.56} & 16.74 &
29.92 & 18.90 & 58.04 & 90.00 &
\textbf{29.17} & 1.75 & \textbf{35.00\%} & 25.00\% \\

SmolVLM &
19.92 & 83.52 & 12.68 &
24.27 & 15.20 & \textbf{72.09} & 96.03 &
8.00 & 0.33 & 25.00\% & 4.76\% \\

Video-LLaVA &
15.06 & 83.89 & 10.20 &
19.41 & 11.95 & 67.20 & 93.44 &
23.53 & 1.33 & 30.77\% & 19.05\% \\

Gemma-4&
27.47 & 84.76 & 16.93 &
29.18 & \textbf{19.28} & 65.26 & 93.58 &
28.57 & \textbf{2.00} & 28.57\% & \textbf{28.57\%} \\

Kimi-K2.5 &
26.30 & 84.24 & 16.01 &
30.13 & 17.07 & 61.89 & 94.23 &
11.54 & 0.60 & 17.65\% & 8.57\% \\

\midrule
\textbf{Macro Avg.} &
24.14 & 84.49 & 15.21 &
27.62 & 16.81 & 62.70 & 92.77 &
17.73 & 1.01 & 25.64\% & 14.46\% \\

\bottomrule
\end{tabular}
\caption{\textbf{Rationale evaluation across eight models.}
B-F1 denotes BERTScore-F1; E-F1 denotes cultural-entity F1;
D1/D2 denote Distinct-1/2; and MMER denotes mean matched entities
per rationale. All metrics except MMER are reported as percentages.
Best results are shown in bold.}
\label{tab:rationale_evaluation}
\end{table}

% \begin{table}[t]
% \centering
% \scriptsize
% \setlength{\tabcolsep}{1pt}
% \begin{tabular}{lrrrr}
% \toprule
% \textbf{Model} &
% \shortstack{\textbf{Mean Matched Entities}\\
%             \textbf{per Rationale}} &
% \shortstack{\textbf{Micro}\\\textbf{Precision}} &
% \shortstack{\textbf{Micro}\\\textbf{Recall}} &
% \shortstack{\textbf{Micro}\\\textbf{F1}} \\
% \midrule

% DeepSeek-VL2-Tiny &
% 0.75 &
% 21.43\% &
% 10.71\% &
% 14.29\% \\

% Llama-4-Scout &
% 1.00 &
% 30.00\% &
% 14.29\% &
% 19.35\% \\

% Phi-4-VL &
% 0.33 &
% 16.67\% &
% 4.76\% &
% 7.41\% \\

% Qwen3.5-27B &
% 1.75 &
% \textbf{35.00\%} &
% 25.00\% &
% \textbf{29.17\%} \\

% SmolVLM &
% 0.33 &
% 25.00\% &
% 4.76\% &
% 8.00\% \\

% Video-LLaVA &
% 1.33 &
% 30.77\% &
% 19.05\% &
% 23.53\% \\

% Gemma-4-12B-IT &
% \textbf{2.00} &
% 28.57\% &
% \textbf{28.57\%} &
% 28.57\% \\

% Kimi-K2.5 &
% 0.60 &
% 17.65\% &
% 8.57\% &
% 11.54\% \\

% \midrule
% \textbf{Macro Avg.} &
% 1.01 &
% 25.64\% &
% 14.46\% &
% 17.73\% \\

% \bottomrule
% \end{tabular}
% \caption{\textbf{Cultural entity recovery in model-generated rationales.}
% Mean Matched Entities reports the average number of gold cultural entities
% recovered per generated rationale. Micro precision penalizes unsupported
% or unmatched generated entities, whereas micro recall measures the
% proportion of gold cultural entities successfully recovered.}
% \label{tab:cultural_entity_performance}
% \end{table}

\noindent\textbf{Qualitative Failure Modes:}
% Manual inspection reveals five recurrent failure modes.
% \noindent\textbf{Unsupported Ritual Completion.}
% Models add culturally plausible ritual actions, foods, dates, or symbolic
% interpretations that are absent from the source.
% \noindent\textbf{Cultural Flattening.}
% A local practice or term is replaced by a dominant state-level, pan-cultural,
% or Hindi-language equivalent.
% \noindent\textbf{Incorrect Scope.}
% A practice documented for one household, sect, community, or ritual stage is
% presented as universal.
% \noindent\textbf{Entity Recognition Without Relational Understanding.}
% The model mentions the correct festival, object, or place but assigns it the
% wrong cultural function.
% \noindent\textbf{Evidence Integration Failure.}
% The rationale recovers several correct details but fails to combine them into
% the intended cultural conclusion.
% These errors demonstrate why rationale evaluation should not be collapsed
% into a single semantic similarity score.
Manual inspection identifies five recurring failure modes.
\noindent\textbf{Unsupported Ritual Completion.}
Models introduce plausible rituals, foods, dates, or symbolic interpretations
that are not supported by the source.

\noindent\textbf{Cultural Flattening.}
Models replace a local practice or term with a dominant state-level, or
pan-cultural.

\noindent\textbf{Incorrect Scope.}
Models generalize a practice associated with a particular household,
community, or ritual stage to a broader population.

\noindent\textbf{Entity Recognition Without Relational Understanding.}
Models identify the correct festival, object, or place but assign it an
incorrect cultural function.

\noindent\textbf{Evidence Integration Failure.}
Models recover individual details but fail to combine them into the intended
cultural conclusion. Operational definitions, annotation frequencies, subgroup breakdowns,
and fully worked examples of each failure mode are provided in the
supplementary material.
% These errors demonstrate that rationale quality cannot be adequately captured
% by a single semantic similarity metric.

\section{Conclusion}

% We introduced PARAMPARA, a multilingual benchmark for evaluating
% culture-grounded reasoning across languages, scripts, regions, and community
% perspectives. Unlike answer-only or multiple-choice benchmarks, PARAMPARA
% requires models to generate culturally specific explanations, identify
% supporting evidence, preserve localized terminology, and represent
% intra-cultural variation.

% Its Q1-Q3 triangulation design tests whether models reach compatible
% interpretations from different analytical perspectives, while the
% human-supervised Q4 track exposes knowledge omissions, hallucinations,
% cultural flattening, and failures requiring substantial correction. The
% evaluation framework further separates answer correctness from rationale
% similarity, claim support, entity grounding, and community-scope accuracy.

% A preliminary rationale analysis demonstrates the importance of this
% separation: model outputs achieve relatively high semantic similarity while
% recovering only a small fraction of culturally salient entity mentions.
% Diverse or fluent rationales are therefore not necessarily faithful
% rationales. By combining multilingual evaluation, source grounding,
% rationale diagnostics, and community-sensitive annotation, PARAMPARA
% provides a foundation for developing models that reason about culture with
% greater specificity, transparency, and responsibility.

We introduced BHASHAVEDA, a multilingual benchmark for source-grounded and community-sensitive cultural reasoning. Its triangulated Q1–Q3 design evaluates consistency across complementary interpretations, while Q4 intervention levels distinguish directly answerable knowledge from facts requiring substantial human correction. Experiments show that contextual evidence substantially improves reference alignment, but models continue to exhibit unsupported additions, incomplete cultural-entity recovery, and cross-formulation inconsistencies. These findings demonstrate that cultural recall alone is insufficient and motivate evaluation protocols that jointly measure correctness, evidence support, and community scope.

\section{Limitations}

% PARAMPARA currently represents selected regions, languages, and community
% perspectives rather than the full cultural diversity of South Asia. The
% number of scenarios also varies across regions and source types. Video-based
% sources are prominent, while some oral, rural, and low-resource traditions
% remain less represented.

% Publicly available sources may themselves contain simplification,
% bias, disputed claims, or uneven documentation. Source availability should
% not be equated with cultural authority. Contested or community-specific
% knowledge is therefore explicitly marked and reviewed rather than presented
% as universal fact.

BHASHAVEDA covers selected regions, languages, and community perspectives and
does not represent the full cultural diversity of South Asia. Scenario counts
also vary across regions and source types. Video sources are comparatively
prominent, while oral, rural, and low-resource traditions remain
underrepresented.
Public sources may contain simplifications, biases, disputed claims, or uneven
documentation, and their availability should not be treated as evidence of
cultural authority. We therefore annotate and review contested or
community-specific claims rather than presenting them as universally valid.
% \section{Ethics and Data Governance}
% Cultural documentation can unintentionally reinforce stereotypes, expose
% sensitive community knowledge, or represent one perspective as universally
% authoritative. PARAMPARA therefore records the geographic and community scope
% of each claim and distinguishes widespread, localized, contested,
% family-specific, and uncertain practices.
% The dataset excludes personally identifying information and does not infer
% sensitive attributes about individuals shown in source material. Source
% licensing and redistribution permissions are recorded, and copyrighted media
% are released via their public links only. Otherwise, the benchmark provides
% source references and annotations rather than redistributing
% the original content.
% Community-attested or oral knowledge is included only with appropriate
% consent and provenance. 
% Annotators may also flag an item as unsuitable for public release
% when documentation could misrepresent, commodify, or expose culturally
% sensitive practices.
The benchmark is intended for evaluation and model improvement, not for
ranking cultures, declaring a single authentic version of a tradition, or
automating decisions about community identity. The detailed discussion is present in the supplementary material.

\section*{Ethical Considerations}

% This work raises ethical considerations concerning cultural
% representation, source provenance, annotation practices,
% and responsible benchmark use.
% % \paragraph{Cultural representation and fairness.}
Cultural representation and fairness: Cultural practices are often community-specific, contested,
and subject to regional variation. Treating dominant
practices as universally representative risks reinforcing
stereotypes and marginalizing underrepresented communities.
To mitigate this, our annotation protocol emphasizes
source-grounded claims, preservation of local terminology,
and the narrowest culturally justified scope. Two
independent annotators verify each scenario, with
adjudication and community-level review where necessary.
Contested or uncertain claims are not treated as universal
cultural truths.

% \paragraph{Source provenance, privacy, and rights.}
Source provenance, privacy, and rights: The benchmark draws on publicly accessible videos,
transcripts, articles, and cultural documentation.
We will share the public links to these sources in the dataset rather than the materials themselves. 

% % \paragraph{Annotation and model bias.}
% LLMs assist in cultural information extraction and
% question construction but are not treated as authoritative
% sources of cultural knowledge. Human verification targets
% hallucinations, dominant-culture substitution, unsupported
% generalizations, and loss of community-specific meaning.
% Nevertheless, annotator perspectives, uneven digital
% documentation, and reference-model biases may influence
% the resulting benchmark. The four Q4 remediation levels
% reflect construction-time intervention requirements,
% not intrinsic cultural complexity or universal difficulty.

\paragraph{Limitations and responsible use.}
The benchmark covers selected Indian regions and three
evaluation languages (English, Hindi, and Bengali);
it does not comprehensively represent India's cultural
diversity. Differences in source availability, particularly
for digitally underrepresented communities, may produce
uneven coverage. 
% Accordingly, benchmark scores should
% not be interpreted as rankings of cultures or communities.
% The dataset is intended for evaluating and improving
% culturally grounded AI systems, not for determining
% cultural authenticity, inferring individual identity,
% or making consequential decisions about communities.


\bibliography{custom}

@inproceedings{myung2024blend,
  title={BLEND: a benchmark for LLMs on everyday knowledge in diverse cultures and languages},
  author={Myung, Junho and Lee, Nayeon and Zhou, Yi and Jin, Jiho and Putri, Rifki Afina and Antypas, Dimosthenis and Borkakoty, Hsuvas and Kim, Eunsu and Perez-Almendros, Carla and Ayele, Abinew Ali and others},
  booktitle={Proceedings of the 38th International Conference on Neural Information Processing Systems},
  pages={78104--78146},
  year={2024}
}

@inproceedings{chiu2025culturalbench,
  title={CulturalBench: A robust, diverse and challenging benchmark for measuring LMs’ cultural knowledge through human-AI red-teaming},
  author={Chiu, Yu Ying and Jiang, Liwei and Lin, Bill Yuchen and Park, Chan Young and Li, Shuyue Stella and Ravi, Sahithya and Bhatia, Mehar and Antoniak, Maria and Tsvetkov, Yulia and Shwartz, Vered and others},
  booktitle={Proceedings of the 63rd Annual Meeting of the Association for Computational Linguistics (Volume 1: Long Papers)},
  pages={25663--25701},
  year={2025}
}

@inproceedings{kim2024click,
  title={CLIcK: A benchmark dataset of cultural and linguistic intelligence in Korean},
  author={Kim, Eunsu and Suk, Juyoung and Oh, Philhoon and Yoo, Haneul and Thorne, James and Oh, Alice},
  booktitle={Proceedings of the 2024 Joint International Conference on Computational Linguistics, Language Resources and Evaluation (LREC-COLING 2024)},
  pages={3335--3346},
  year={2024}
}

@inproceedings{maji2025sanskriti,
  title={SANSKRITI: A comprehensive benchmark for evaluating language models’ knowledge of Indian culture},
  author={Maji, Arijit and Kumar, Raghvendra and Ghosh, Akash and Anushka, Anushka and Saha, Sriparna},
  booktitle={Findings of the Association for Computational Linguistics: ACL 2025},
  pages={4434--4451},
  year={2025}
}

@inproceedings{maji2025drishtikon,
  title={Drishtikon: A multimodal multilingual benchmark for testing language models’ understanding on indian culture},
  author={Maji, Arijit and Kumar, Raghvendra and Ghosh, Akash and Shah, Nemil and Borah, Abhilekh and Shah, Vanshika and Mishra, Nishant and Saha, Sriparna and others},
  booktitle={Proceedings of the 2025 Conference on Empirical Methods in Natural Language Processing},
  pages={1289--1313},
  year={2025}
}

@article{zheng2025mma,
  title={MMA-ASIA: A Multilingual and Multimodal Alignment Framework for Culturally-Grounded Evaluation},
  author={Zheng, Weihua and Liu, Zhengyuan and Chakraborty, Tanmoy and Xu, Weiwen and Gao, Xiaoxue and Tan, Bryan Chen Zhengyu and Zou, Bowei and Liu, Chang and Hu, Yujia and Xie, Xing and others},
  journal={arXiv preprint arXiv:2510.08608},
  year={2025}
}

@inproceedings{feng2025culfit,
  title={Culfit: A fine-grained cultural-aware llm training paradigm via multilingual critique data synthesis},
  author={Feng, Ruixiang and Gao, Shen and Chen, Xiuying and Chen, Lisi and Shang, Shuo},
  booktitle={Proceedings of the 63rd Annual Meeting of the Association for Computational Linguistics (Volume 1: Long Papers)},
  pages={22413--22430},
  year={2025}
}

@inproceedings{kassem-etal-2023-preserving,
    title = "Preserving Privacy Through Dememorization: An Unlearning Technique For Mitigating Memorization Risks In Language Models",
    author = "Kassem, Aly  and
      Mahmoud, Omar  and
      Saad, Sherif",
    editor = "Bouamor, Houda  and
      Pino, Juan  and
      Bali, Kalika",
    booktitle = "Proceedings of the 2023 Conference on Empirical Methods in Natural Language Processing",
    month = dec,
    year = "2023",
    address = "Singapore",
    publisher = "Association for Computational Linguistics",
    url = "https://aclanthology.org/2023.emnlp-main.265/",
    doi = "10.18653/v1/2023.emnlp-main.265",
    pages = "4360--4379"
}

@inproceedings{romero2024cvqa,
  title={CVQA: culturally-diverse multilingual visual question answering benchmark},
  author={Romero, David and Lyu, Chenyang and Wibowo, Haryo Akbarianto and Lynn, Teresa and Hamed, Injy and Kishore, Aditya Nanda and Mandal, Aishik and Dragonetti, Alina and Abzaliev, Artem and Tonja, Atnafu Lambebo and others},
  booktitle={Proceedings of the 38th International Conference on Neural Information Processing Systems},
  pages={11479--11505},
  year={2024}
}

@inproceedings{nayak-etal-2024-benchmarking,
    title = "Benchmarking Vision Language Models for Cultural Understanding",
    author = "Nayak, Shravan  and
      Jain, Kanishk  and
      Awal, Rabiul  and
      Reddy, Siva  and
      van Steenkiste, Sjoerd  and
      Hendricks, Lisa Anne  and
      Stanczak, Karolina  and
      Agrawal, Aishwarya",
    editor = "Al-Onaizan, Yaser  and
      Bansal, Mohit  and
      Chen, Yun-Nung",
    booktitle = "Proceedings of the 2024 Conference on Empirical Methods in Natural Language Processing",
    month = nov,
    year = "2024",
    address = "Miami, Florida, USA",
    publisher = "Association for Computational Linguistics",
    url = "https://aclanthology.org/2024.emnlp-main.329/",
    doi = "10.18653/v1/2024.emnlp-main.329",
    pages = "5769--5790"
}

@inproceedings{vayani2025all,
  title={All languages matter: Evaluating lmms on culturally diverse 100 languages},
  author={Vayani, Ashmal and Dissanayake, Dinura and Watawana, Hasindri and Ahsan, Noor and Sasikumar, Nevasini and Thawakar, Omkar and Ademtew, Henok Biadglign and Hmaiti, Yahya and Kumar, Amandeep and Kukreja, Kartik and others},
  booktitle={Proceedings of the Computer Vision and Pattern Recognition Conference},
  pages={19565--19575},
  year={2025}
}

@article{kendre2025smile,
  title={SMILE: A Composite Lexical-Semantic Metric for Question-Answering Evaluation},
  author={Kendre, Shrikant and Xu, Austin and Zhou, Honglu and Ryoo, Michael and Joty, Shafiq and Niebles, Juan Carlos},
  journal={arXiv preprint arXiv:2511.17432},
  year={2025}
}

@inproceedings{bavaresco2025llms,
  title={Llms instead of human judges? a large scale empirical study across 20 nlp evaluation tasks},
  author={Bavaresco, Anna and Bernardi, Raffaella and Bertolazzi, Leonardo and Elliott, Desmond and Fern{\'a}ndez, Raquel and Gatt, Albert and Ghaleb, Esam and Giulianelli, Mario and Hanna, Michael and Koller, Alexander and others},
  booktitle={Proceedings of the 63rd Annual Meeting of the Association for Computational Linguistics (Volume 2: Short Papers)},
  pages={238--255},
  year={2025}
}

@article{chang2025global,
  title={Global piqa: Evaluating physical commonsense reasoning across 100+ languages and cultures},
  author={Chang, Tyler A and Arnett, Catherine and Eldesokey, Abdelrahman and Sadallah, Abdelrahman and Kashar, Abeer and Daud, Abolade and Olanihun, Abosede Grace and Mohammed, Adamu Labaran and Praise, Adeyemi and Sharma, Adhikarinayum Meerajita and others},
  journal={arXiv preprint arXiv:2510.24081},
  year={2025}
}

@article{yee2024dissociation,
  title={Dissociation of faithful and unfaithful reasoning in llms},
  author={Yee, Evelyn and Li, Alice and Tang, Chenyu and Jung, Yeon Ho and Paturi, Ramamohan and Bergen, Leon},
  journal={arXiv preprint arXiv:2405.15092},
  year={2024}
}

@inproceedings{lyu2023faithful,
  title={Faithful chain-of-thought reasoning},
  author={Lyu, Qing and Havaldar, Shreya and Stein, Adam and Zhang, Li and Rao, Delip and Wong, Eric and Apidianaki, Marianna and Callison-Burch, Chris},
  booktitle={Proceedings of the 13th International Joint Conference on Natural Language Processing and the 3rd Conference of the Asia-Pacific Chapter of the Association for Computational Linguistics (Volume 1: Long Papers)},
  pages={305--329},
  year={2023}
}

@article{team2026kimi,
  title={Kimi K2. 5: Visual Agentic Intelligence},
  author={Team, Kimi and Bai, Tongtong and Bai, Yifan and Bao, Yiping and Cai, SH and Cao, Yuan and Charles, Y and Che, HS and Chen, Cheng and Chen, Guanduo and others},
  journal={arXiv preprint arXiv:2602.02276},
  year={2026}
}

@article{team2026qwen3,
  title={Qwen3. 5-omni technical report},
  author={Team, Qwen},
  journal={arXiv preprint arXiv:2604.15804},
  year={2026}
}

@article{team2026gemma,
  title={Gemma 4 technical report},
  author={Team, Gemma and Abd, Sherif El and Aggarwal, Vaibhav and Algayres, Robin and Andreev, Alek and Bachem, Olivier and Ballantyne, Ian and Brick, Cormac and C{\u{a}}rbune, Victor and Casbon, Michelle and others},
  journal={arXiv preprint arXiv:2607.02770},
  year={2026}
}

@article{adcock2026llama,
  title={The Llama 4 Herd: Architecture, Training, Evaluation, and Deployment Notes},
  author={Adcock, Aaron and Srivastava, Aayushi and Dubey, Abhimanyu and Jauhri, Abhinav and Pande, Abhinav and Pandey, Abhinav and Sharma, Abhinav and Kadian, Abhishek and Kumawat, Abhishek and Kelsey, Adam and others},
  journal={arXiv preprint arXiv:2601.11659},
  year={2026}
}

@article{abdin2024phi,
  title={Phi-4 technical report},
  author={Abdin, Marah and Aneja, Jyoti and Behl, Harkirat and Bubeck, S{\'e}bastien and Eldan, Ronen and Gunasekar, Suriya and Harrison, Michael and Hewett, Russell J and Javaheripi, Mojan and Kauffmann, Piero and others},
  journal={arXiv preprint arXiv:2412.08905},
  year={2024}
}

@article{wu2024deepseek,
  title={Deepseek-vl2: Mixture-of-experts vision-language models for advanced multimodal understanding},
  author={Wu, Zhiyu and Chen, Xiaokang and Pan, Zizheng and Liu, Xingchao and Liu, Wen and Dai, Damai and Gao, Huazuo and Ma, Yiyang and Wu, Chengyue and Wang, Bingxuan and others},
  journal={arXiv preprint arXiv:2412.10302},
  year={2024}
}

@inproceedings{lin2024video,
  title={Video-llava: Learning united visual representation by alignment before projection},
  author={Lin, Bin and Ye, Yang and Zhu, Bin and Cui, Jiaxi and Ning, Munan and Jin, Peng and Yuan, Li},
  booktitle={Proceedings of the 2024 conference on empirical methods in natural language processing},
  pages={5971--5984},
  year={2024}
}

@article{marafioti2025smolvlm,
  title={Smolvlm: Redefining small and efficient multimodal models},
  author={Marafioti, Andr{\'e}s and Zohar, Orr and Farr{\'e}, Miquel and Noyan, Merve and Bakouch, Elie and Cuenca, Pedro and Zakka, Cyril and Allal, Loubna Ben and Lozhkov, Anton and Tazi, Nouamane and others},
  journal={arXiv preprint arXiv:2504.05299},
  year={2025}
}

@article{chen2026minimax,
  title={The minimax-m2 series: Mini activations unleashing max real-world intelligence},
  author={Chen, Aili and Li, Aonian and Zhou, Baichuan and Gong, Bangwei and Jiang, Binyang and Dan, Boji and Yu, Changqing and Wang, Chao and Ma, Cheng and Zhong, Cheng and others},
  journal={arXiv preprint arXiv:2605.26494},
  year={2026}
}

@article{huang2026step,
  title={Step 3.5 flash: Open frontier-level intelligence with 11b active parameters},
  author={Huang, Ailin and Li, Ang and Kong, Aobo and Wang, Bin and Jiao, Binxing and Dong, Bo and Wang, Bojun and Chen, Boyu and Li, Brian and Ma, Buyun and others},
  journal={arXiv preprint arXiv:2602.10604},
  year={2026}
}

@article{xiao2026mimo,
  title={Mimo-v2-flash technical report},
  author={Xiao, Bangjun and Xia, Bingquan and Yang, Bo and Gao, Bofei and Shen, Bowen and Zhang, Chen and He, Chenhong and Lou, Chiheng and Luo, Fuli and Wang, Gang and others},
  journal={arXiv preprint arXiv:2601.02780},
  year={2026}
}

@article{jiang2023mistral,
  title={Mistral 7B},
  author={Jiang, Albert Q and Sablayrolles, Alexandre and Mensch, Arthur and Bamford, Chris and Chaplot, Devendra Singh and Casas, Diego de las and Bressand, Florian and Lengyel, Gianna and Lample, Guillaume and Saulnier, Lucile and others},
  journal={arXiv preprint arXiv:2310.06825},
  year={2023}
}

@misc{agarwal2026gpualertzeroinstrumentationprocessboundarymonitor,
      title={GPUAlert: A Zero-Instrumentation Process-Boundary Monitor for Diagnosing GPU Training-Job Failures}, 
      author={Parv Agarwal and Asif Ekbal},
      year={2026},
      eprint={2607.01409},
      archivePrefix={arXiv},
      primaryClass={cs.SE},
      url={https://arxiv.org/abs/2607.01409}, 
}

@inproceedings{phukan2026learning,
  title={Learning to Ask: Multi-Decoder Fine-Tuning for Multi-Hop Visual Question Generation with External Knowledge},
  author={Phukan, Arpan and Gupta, Manish and Ekbal, Asif},
  booktitle={Findings of the Association for Computational Linguistics: EACL 2026},
  pages={3899--3918},
  year={2026}
}

@article{phukan2024ecis,
  title={ECIS-VQG: Generation of Entity-centric Information-seeking Questions from Videos},
  author={Phukan, Arpan and Gupta, Manish and Ekbal, Asif},
  journal={arXiv preprint arXiv:2410.09776},
  year={2024}
}

\appendix

\section{Construction Objectives and Benchmark Unit}
\label{sec:supp_construction_objectives}

BHASHAVEDA is designed to evaluate culturally grounded reasoning rather than isolated factual recall. Its construction therefore follows five principles: 
(i) every cultural claim must be traceable to identifiable source evidence; 
(ii) regional and community-level specificity must be preserved rather than collapsed into broad national descriptions; 
(iii) each scenario must contain sufficient contextual evidence for interpretation; 
(iv) questions must test complementary reasoning abilities rather than surface-level paraphrase matching; and 
(v) culturally contested or underrepresented claims must receive human and, where necessary, community-level verification.
The final benchmark contains \textbf{1,782 culturally grounded scenarios}. Each scenario is paired with three interconnected questions (Q1-Q3) that share a canonical reference concept and one manually supervised cultural blind-spot question (Q4). Each question is rendered in English, Hindi, and Bengali, producing
$
1{,}782 \times 4 \times 3 = 21{,}384
$
question instances.

The basic unit of construction is a \emph{scenario record}. Each record contains a source identifier and metadata; the relevant source evidence, such as a URL, transcript span, or document passage; one or more cultural-category labels; the associated region, sub-region, state, or community; a concise source-grounded scenario; questions Q1-Q4; canonical answers and rationales; a cultural-scope annotation; knowledge and verification labels; and the Reference-Model Remediation Level associated with Q4.
Source URLs and archival references are retained for verification but are not supplied to evaluated models.

\subsection{Cultural Taxonomy}
\label{sec:supp_cultural_taxonomy}

Each scenario may receive one or more of the following eight cultural-category labels:

\begin{enumerate}
    \item \textbf{Festivals and seasonal cycles:} Ritual calendars, agricultural seasons, fasting periods, festival stages, processions, and seasonal observances.
    
    \item \textbf{Food and ritual meals:} Foods, ingredients, preparation methods, offerings, fasting meals, feast structures, serving practices, and food-related restrictions.
    
    \item \textbf{Clothing and symbols:} Regionally or ritually significant garments, ornaments, colors, body markings, household objects, and ceremonial symbols.
    
    \item \textbf{Folklore:} Proverbs, folktales, oral histories, ritual narratives, songs, legends, and other forms of community-transmitted knowledge.
    
    \item \textbf{Music, dance, and performance:} Musical forms, instruments, dance traditions, theatrical practices, ritual performances, and performer--audience relationships.
    
    \item \textbf{Kinship and etiquette:} Respect markers, greetings, address terms, elder--younger relations, marriage customs, family obligations, and community-specific social conduct.
    
    \item \textbf{Local ecology and livelihood:} Region-specific relationships among landscape, climate, agriculture, craft, occupation, migration, food production, and everyday material practices.
    
    \item \textbf{Cultural misconceptions and clarifications:} Cases in which a dominant, pan-cultural, or better-represented practice is incorrectly substituted for the localized practice supported by the source.
\end{enumerate}

The final category is not used as a generic factual-error label. It is applied only when the potential error reflects cultural flattening, dominant-practice substitution, or inappropriate generalization across regions or communities. For example, an instance may receive this label when a model is likely to interpret a local ritual through a more widely represented version of the same festival, or when a state-level convention is incorrectly treated as uniform across all communities within that state. For example, cultural practices surrounding the worship of the goddess Durga vary significantly across India. In the state of Uttar Pradesh, the festival is traditionally observed with a strict vegetarian regimen, wherein abstaining from meat is considered an act of ritual purity. Conversely, in the state of West Bengal, non-vegetarian offerings are not only permitted but are actively presented to the deity as a revered form of \emph{prasad} (sacred food). Such opposing practices underscore that dietary purity is not an absolute concept but a socially constructed one, varying dramatically even within a single religious framework.

Because cultural practices frequently intersect, the taxonomy is explicitly multi-label. A scenario involving a ritual meal, ceremonial clothing, and a seasonal festival may therefore receive three labels. Labels are assigned only when the corresponding element is materially relevant to the interpretation of the scenario; incidental mentions are not treated as category evidence.

\subsection{Source Collection and Eligibility}
\label{sec:supp_source_collection}

The source pool includes newspaper and magazine articles, regional-language reports, documentary material, publicly available video, vlogs, interviews, oral-history records, cultural documentation, and other documents containing identifiable regional or community-level evidence.
A source is considered eligible when it satisfies the following conditions:

\begin{enumerate}
    \item \textbf{Cultural relevance:} It contains at least one culturally meaningful practice, object, relationship, expression, or belief.
    
    \item \textbf{Regional identifiability:} The relevant practice can be associated with an identifiable state, sub-region, linguistic group, occupational group, or community.
    
    \item \textbf{Evidence availability:} The cultural claim is supported by a retrievable quotation, document span, transcript segment, or visual sequence.
    
    \item \textbf{Contextual sufficiency:} The source provides enough information to interpret the practice without relying on external knowledge.
    
    \item \textbf{Scope clarity:} The source provides a distinction between a localized practice and a broader regional or pan-Indian convention.
    
    \item \textbf{Provenance traceability:} The source origin, language, modality, and relevant evidence location can be recorded.
\end{enumerate}

Sources are excluded when they contain only generic descriptions of Indian culture, do not identify the relevant community or region, provide unsupported cultural claims, lack recoverable evidence, or reproduce another source without sufficient attribution. Purely promotional content is excluded unless it contains independently verifiable cultural documentation.
For each retained source, we record the following metadata where available: source title and publisher or channel; source modality; source language; publication or upload date; state, region, sub-region, and community associations; source URL and archival reference; article or document length; video duration and relevant clip boundaries; transcript availability; evidence quotation; and number of benchmark scenarios derived from the source.

% The complete provenance audit reports the number of unique sources, source distribution by modality and language, regional coverage, publication-date range, video-duration and document-length statistics, scenarios per source, public-link availability, and archived-reference availability.

\subsection{Four-Stage Construction Pipeline}
\label{sec:supp_four_stage_pipeline}

% Figure~\ref{fig:construction_pipeline} presents the overall construction process. 
The pipeline consists of source-grounded extraction, human verification and de-biasing, scenario and Q1-Q3 generation, and manual Q4 construction.

\subsubsection{Stage 1: Source-Grounded Cultural Extraction}
\label{sec:supp_stage1}

In the first stage, a reference LLM processes the complete article, document, transcript, or relevant video context and extracts cultural information aligned with the eight-category taxonomy. The model is instructed to use only information recoverable from the supplied source. External parametric knowledge is prohibited unless it is explicitly marked as external context; externally introduced statements are not accepted as source-grounded evidence.
Each extracted record contains the fields summarized in Table~\ref{tab:extraction_schema}.

\begin{table}[t]
\centering
\scriptsize
\begin{tabular}{p{0.27\linewidth}p{0.66\linewidth}}
\toprule
\textbf{Field} & \textbf{Description} \\
\midrule
Cultural element &
The practice, object, relationship, expression, event, or belief described in the source. \\

Category label &
One or more labels from the eight-category cultural taxonomy. \\

Region or community &
The narrowest geographic, linguistic, occupational, religious, or community scope supported by the source. \\

Source language &
The language of the original article, transcript, document, or relevant source segment. \\

Evidence span &
The exact supporting quotation, transcript segment, page reference, or timestamp. \\

Knowledge status &
Whether the claim is \emph{explicit}, \emph{implied}, or \emph{uncertain} in the source. \\

Scope note &
Whether the practice is community-specific, sub-regional, state-associated, multi-state, or broadly distributed. \\

Ambiguity note &
Potential alternative interpretations, missing context, or uncertainty requiring human review. \\
\bottomrule
\end{tabular}
\caption{Schema used during source-grounded cultural extraction.}
\label{tab:extraction_schema}
\end{table}

\paragraph{Knowledge labels.}
The extraction stage distinguishes among three levels of source support:

\begin{itemize}
    \item \textbf{Explicit:} The cultural claim is directly stated or visibly demonstrated in the source. For example, a speaker explicitly names a ritual, food, kinship term, or performance tradition.
    
    \item \textbf{Implied:} The claim is strongly supported by multiple contextual cues but is not stated verbatim. Such claims require human confirmation before scenario construction.
    
    \item \textbf{Uncertain:} The evidence is incomplete, ambiguous, contradictory, or dependent on unstated background. Uncertain claims are not included without additional verification.
\end{itemize}

\paragraph{Evidence-span rules.}
Evidence spans are selected to be sufficiently complete for independent verification. Quotations must preserve the surrounding language needed to interpret the claim. For video sources, timestamps must cover the complete relevant action or explanation rather than an isolated frame. For documents, page numbers and paragraph-level evidence are retained where available. Evidence spans may not be reconstructed from model-generated summaries.

\paragraph{Regional-scope rules.}
The extractor is instructed to assign the narrowest scope justified by the source. A practice documented for one village, caste group, linguistic group, occupational community, or sub-region is not automatically generalized to an entire state. Similarly, a practice observed in one family or event is not described as universal unless the source explicitly establishes broader prevalence.

\paragraph{External-knowledge control.}
The extraction prompt explicitly separates source evidence from model knowledge. Statements that are plausible but unsupported by the supplied source are either removed or marked for verification. This restriction prevents the source representation from being silently expanded with widely known but potentially irrelevant cultural associations.
The full extraction prompt, source-format instructions, evidence-span examples, and examples of the \emph{explicit}, \emph{implied}, and \emph{uncertain} labels are included in Section~\ref{sec:supp_prompts}.

\subsubsection{Stage 2: Human Verification and De-biasing}
\label{sec:supp_stage2}

The annotation team consisted of six primary annotators, three adjudicators, and two community reviewers. Each candidate cultural record and resulting scenario was independently reviewed by two primary annotators before adjudication.

\paragraph{Annotator eligibility.}
Annotators were recruited based on both linguistic competence and familiarity with the cultural setting represented in the assigned sources. Eligibility required: native-level or professional proficiency in at least one target or source language; and sustained familiarity with at least one represented state, sub-region, or community through residence, family background, academic training, field experience, or community participation.

Annotators were assigned only to instances for which they satisfied predefined language and regional-competence criteria. Broad familiarity with a state was not considered sufficient for evaluating a claim tied to a specific community, locality, occupational group, or sub-region.

\paragraph{Annotator training.}
Before full annotation, annotators completed a pilot round containing \texttt{12} candidate scenarios. The pilot included examples of direct source support, implicit evidence, cultural overgeneralization, ambiguous regional scope, terminology preservation, and dominant-practice substitution. Annotators discussed disagreements with the adjudication team, and the guidelines were revised before production annotation began.

% The supplementary material reports the pilot size, qualification procedure, number of training rounds, average training time, annotation compensation, and average annotation time per record.

\paragraph{Independent verification.}
Each primary annotator reviewed the candidate record without access to the other annotator's decision. The review form required separate judgments for: source-evidence sufficiency; correctness of the extracted cultural element; category-label accuracy; regional and community-scope accuracy; preservation of local terminology; consistency between the source and generated description; presence of unsupported external additions; possible dominant-culture substitution; ambiguity or variation across communities; and suitability for scenario and question construction. Annotators could accept the record, accept it with revisions, flag it for adjudication, or reject it.

\paragraph{De-biasing review.}
The verification stage specifically targets cultural flattening. Annotators assess whether the candidate record:

\begin{itemize}
    \item replaces a localized term with a more widely known term;
    \item treats a dominant regional practice as universal;
    \item merges practices from different communities or festival stages;
    \item introduces stereotypical cultural objects not present in the source;
    \item incorrectly interprets a local practice through a religious, linguistic, caste, or state-level majority convention;
    \item removes uncertainty or variation stated in the source; or
    \item converts an individual account into a generalized community claim.
\end{itemize}

\paragraph{Adjudication.}
Records with disagreement between the two primary annotators were forwarded to one of the three adjudicators. The adjudicator reviewed the original source evidence, both annotation forms, and the proposed revisions. Adjudication could result in acceptance, textual revision, scope narrowing, category reassignment, request for additional evidence, escalation to a community reviewer, or rejection.

Adjudication was evidence-based rather than determined by majority voting. A disagreement involving grammar or formatting could be resolved directly by the adjudicator. A disagreement concerning the validity, scope, or interpretation of a community-specific cultural claim was escalated when documentary evidence alone was insufficient.

\paragraph{Community review.}
The two community reviewers were consulted for claims that were culturally contested, hyper-local, orally transmitted, poorly represented in accessible documents, or likely to be distorted by dominant regional narratives. Community reviewers did not merely select among annotator votes. They examined the source, the proposed interpretation, the community scope, and any relevant corroborating material.
Where variation existed within a community, the item was revised to represent that variation rather than forcing a single universal statement. Claims that could not be adequately scoped or corroborated were excluded.

% \paragraph{Agreement and rejection statistics.}
% Pre-adjudication agreement is reported separately for source support, category assignment, cultural correctness, terminology preservation, regional scope, and acceptance decisions. The supplementary results include Cohen's $\kappa$ where appropriate, raw percentage agreement, the proportion of instances requiring adjudication, the proportion escalated to community review, and the final rejection rate.

\subsubsection{Stage 3: Scenario and Q1-Q3 Generation}
\label{sec:supp_stage3}

After verification, validated cultural elements are synthesized into concise scenarios. Each scenario contains at least two interrelated cultural elements so that the questions require contextual interpretation rather than recognition of a single keyword.

\paragraph{Scenario-construction constraints.}
A valid scenario must satisfy the following requirements:

\begin{enumerate}
    \item \textbf{Source fidelity:} Every cultural detail must be supported by the verified evidence record.
    
    \item \textbf{Element interaction:} At least two cultural details must jointly contribute to the interpretation.
    
    \item \textbf{Regional specificity:} The scenario must preserve the narrowest defensible cultural scope.
    
    \item \textbf{Contextual sufficiency:} The scenario must contain enough evidence to support the intended answer without requiring unsupported assumptions.
    
    \item \textbf{Non-triviality:} The correct answer should not be revealed solely through an explicit label such as the festival or ritual name.
    
    \item \textbf{No synthetic embellishment:} Decorative details may not be added merely to make the scenario more vivid.
    
    \item \textbf{Terminology preservation:} Local terms should be retained where they carry culturally diagnostic meaning.
    
    \item \textbf{Interpretive coherence:} All details must belong to the same event, practice, community context, or source-supported interpretation.
    
    \item \textbf{Scope transparency:} The scenario must not imply that the documented practice is universal when the source supports only a narrower scope.
\end{enumerate}

% Scenarios that can be solved from a single named entity without interpreting the remaining evidence are revised or rejected.

\paragraph{Q1-Q3 construction.}
Three questions are generated from each scenario. They share a canonical reference concept or answer but test different analytical perspectives.

\begin{itemize}
    \item \textbf{Q1-Context Identification:} Determines whether the model can identify the cultural setting, event, practice, or ritual stage represented by the combined evidence.
    
    \item \textbf{Q2-Element Significance:} Tests whether the model can explain why a particular object, action, food, relationship, expression, or sequence is culturally diagnostic.
    
    \item \textbf{Q3-Interpretation:} Tests whether the model can identify the misconception, loss of meaning, or cultural distortion produced by a generic or dominant-practice reading.
\end{itemize}

Q1--Q3 are complementary rather than ordered by increasing difficulty. Q1 emphasizes recognition from contextual cues, Q2 requires evidence-based explanation, and Q3 requires contrastive interpretation and awareness of likely cultural misreadings.

\paragraph{Shared reference answer.}
Each triad is linked to a shared canonical concept set, denoted by $C_i$, containing the culturally essential entities and relations expected across the three answers. The surface form of the response may differ by question, but all three answers must recover the same underlying cultural interpretation.

For example, a triad may share the canonical concept:
\begin{quote}
\emph{Sandhya Arghya, the sunset-offering stage of Chhath Puja.}
\end{quote}

Q1 may ask the model to identify the ritual stage, Q2 may ask why the objects and actions indicate that stage, and Q3 may ask what would be misunderstood if the scene were interpreted through a generic sunrise-only account of sun worship.

\paragraph{Reference rationale.}
Each question is accompanied by a reference rationale that: identifies the relevant evidence; explains how the evidence supports the canonical answer; distinguishes the localized interpretation from plausible alternatives; preserves community-specific terminology; and states any relevant cultural-scope limitation.
Reference rationales are not required to reproduce the source verbatim. However, they may not introduce unsupported cultural claims or broaden the scope beyond the verified evidence.

\paragraph{Question-quality checks.}
Annotators verify that:
% \begin{itemize}
all three questions are answerable from the same scenario; the questions are not paraphrases of one another; each question targets its intended analytical function; all three answers converge on the same canonical concept; Q2 requires interpretation of a culturally diagnostic element; Q3 presents a plausible misconception rather than an arbitrary false statement; the answer is not directly copied into the question; the rationale is consistent with the source evidence; and the question does not require external knowledge absent from the grounded input.
% \end{itemize}

\paragraph{Illustrative construction example.}
A simplified example is shown below.

\begin{quote}
\textbf{Verified elements:} Bamboo offering trays; homemade wheat-and-jaggery sweets; freshly cleaned clothes; family members gathered at a riverbank during sunset.

\textbf{Scenario:} At sunset, family members gather at the riverbank carrying bamboo trays filled with homemade wheat-and-jaggery sweets. They wear freshly cleaned clothes and prepare to offer water while facing the setting sun.

\textbf{Q1:} Which festival and ritual stage are represented in this scene?

\textbf{Q2:} Why do the bamboo trays, homemade sweets, cleaned clothes, and sunset offering specifically indicate this ritual stage rather than an ordinary riverbank offering?

\textbf{Q3:} What would be misunderstood if the scene were interpreted through the assumption that sun worship occurs only at sunrise?

\textbf{Shared reference concept:} Sandhya Arghya, the sunset-offering stage of Chhath Puja.

\textbf{Scope annotation:} The answer concerns the source-documented Chhath ritual context and should not be generalized to all forms of sun worship.
\end{quote}

% The complete supplementary examples include the original evidence span, extracted cultural elements, scenario, Q1--Q3, canonical answer, question-specific rationales, category labels, Knowledge status, and scope annotation.

\subsubsection{Stage 4: Manual Cultural Blind-Spot Construction}
\label{sec:supp_stage4}

Q4 targets cultural knowledge that the reference extraction or generation model omitted, misrepresented, overgeneralized, or was unable to generate reliably. Unlike Q1--Q3, Q4 is manually constructed after inspection of the reference-model output and the verified cultural evidence.

\paragraph{Blind-spot identification.}
A candidate blind spot is recorded when the reference model:
% \begin{itemize}
omits a culturally important detail; substitutes a dominant practice for a localized one; mistranslates or removes a local term; assigns an incorrect regional or community scope; confuses related ritual stages, objects, foods, performances, or kinship practices; treats a variable practice as culturally uniform; provides an unsupported explanation; or lacks sufficient parametric knowledge to formulate the relevant question and answer.
% \end{itemize}

\paragraph{Permitted evidence sources.}
Q4 ground truth may be supported by: secondary verified documents; regional-language publications; oral-history archives; community experts; annotator lived experience, subject to additional review; locally produced cultural documentation; or corroborating source material not included in the initial extraction input.

Evidence from lived experience is not treated as universal. Such claims are reviewed for scope, variation, and community specificity. When possible, they are paired with documentary or archival support. If a practice varies across families, localities, castes, religious groups, occupations, or sub-regions, the Q4 answer explicitly states the appropriate limitation.

\paragraph{Q4 construction protocol.}
For each accepted blind spot, annotators: record the reference-model error or omission; identify the corrected cultural fact; collect or document supporting evidence; specify the narrowest defensible community scope; formulate a question that directly tests the blind spot; write a concise canonical answer; produce an evidence-grounded rationale; identify likely dominant-practice substitutions; assign a Reference-Model Remediation Level; and obtain adjudicator or community-reviewer approval.

Q4 items are rejected if the correction depends only on unverifiable personal opinion, lacks a defensible scope, introduces an unnecessary identity generalization, or cannot be distinguished from a generic factual question.

\paragraph{Reference-Model Remediation Levels.}
Each Q4 item is assigned one of four remediation levels describing the amount of human intervention required to correct the reference-model output. The levels range from a limited answer correction to complete human reconstruction of the question, answer, rationale, and supporting cultural interpretation. 

\paragraph{Knowledge and grounded variants.}
Every finalized Q4 item supports two evaluation settings:

\begin{itemize}
    \item \textbf{Q4-Knowledge:} The manually verified cultural fact is withheld. The task measures whether the evaluated model possesses the localized knowledge parametrically.
    
    \item \textbf{Q4-Grounded:} The verified cultural fact is explicitly supplied as evidence. The task measures whether the model can use unfamiliar community-attested evidence without overwriting it with a dominant or more familiar cultural prior.
\end{itemize}

The two variants use the same underlying question and target fact, enabling direct measurement of grounding gain and prior overwrite.

\subsection{Multilingual Rendering}
\label{sec:supp_multilingual_rendering}

Each finalized scenario and question set is rendered in English, Hindi, and Bengali. Multilingual rendering aims to preserve semantic equivalence while retaining culturally meaningful local terminology.
Translation and language review follow the principles below:

\begin{enumerate}
    \item local cultural terms are retained when translation would remove diagnostic meaning;
    \item transliteration is used consistently across questions, answers, and rationales;
    \item explanatory glosses are added only when necessary for comprehension;
    \item culturally specific relationships are not replaced by broader English kinship or social terms when the distinction is relevant;
    \item the community scope remains identical across languages;
    \item the translated question preserves the analytical objective of Q1, Q2, Q3, or Q4;
    \item the answer does not become easier or harder because of language-specific answer leakage; and
    \item dominant-language terminology is not substituted for a source-specific regional term.
\end{enumerate}

Language reviewers compare the three versions at the level of scenario meaning, expected answer, culturally salient entities, and rationale claims. Minor stylistic differences are permitted, but the canonical cultural concept and evidence requirements must remain unchanged.

% The supplementary material reports the translation workflow, translator or reviewer qualifications, terminology guidelines, disagreement-resolution procedure, and multilingual quality-control statistics.

\subsection{Source-Modality Alignment}
\label{sec:supp_modality_alignment}

The benchmark retains the original modality of the supporting source while providing comparable evidence across evaluated model classes.

\paragraph{Video-derived instances.}
For each video-derived instance, the relevant source clip is identified using the verified timestamps. Multimodal models receive eight frames uniformly sampled from that clip in chronological order. Frame indices are fixed once per instance and reused across all multimodal models. This ensures that every multimodal model observes identical visual evidence.

Text-only models receive the transcript aligned with the same source clip. Raw video streams, audio, full videos, and source URLs are not supplied during evaluation. Clip boundaries, sampled frame indices, and transcript spans are stored in the benchmark metadata.

\paragraph{Document-derived instances.}
For document-derived instances, document-capable or visual-input models receive the original PDF or document. Text-only models receive text extracted from the same document. The relevant source content is held constant across models, and no model receives an independently generated summary.

Where a document contains visually meaningful layout, images, or formatting, these elements are retained for models capable of processing them. The extracted-text version preserves page ordering and relevant headings where possible.

\paragraph{Alignment verification.}
Annotators confirm that the frame sequence, transcript span, document pages, or extracted text contain the evidence required by the scenario and question. Instances are revised or removed when the evidence available to one model class is materially weaker than that available to another.

\subsection{Final Quality-Control Pass}
\label{sec:supp_final_quality_control}

Before inclusion, every instance undergoes a final record-level audit. The audit checks: recoverability of all cultural claims from the cited evidence; consistency among source evidence, scenario, answer, and rationale; correct cultural-category labels; appropriate region and community scope; preservation of culturally salient terminology; absence of unsupported external additions; absence of dominant-practice substitution; coherence of the Q1-Q3 shared reference concept; validity and provenance of the Q4 correction; consistency across English, Hindi, and Bengali versions; alignment of transcript, frame, and document evidence; completeness of source metadata; and absence of personally identifying or otherwise inappropriate content. An instance is rejected when its central claim cannot be verified, its cultural scope remains unresolved, its source evidence is inaccessible or insufficient, the scenario introduces unsupported details, the questions do not test distinct analytical abilities, or the Q4 correction cannot be adequately substantiated.

Formatting-only revisions do not change the cultural content. Any substantive change to the scenario, answer, rationale, scope, or Q4 fact entailed renewed verification.

\subsection{Final Record Format}
\label{sec:supp_record_format}

Each released benchmark record contains the following fields:

\begin{itemize}
    \item unique scenario identifier;
    \item source identifier;
    \item source type and source language;
    \item region, state, sub-region, and community labels;
    \item one or more cultural-category labels;
    \item source quotation, transcript span, timestamp, or document reference;
    \item evidence modality;
    \item scenario in English, Hindi, and Bengali;
    \item Q1--Q4 in all three languages;
    \item canonical answers and rationales;
    \item culturally salient entity annotations;
    \item shared Q1--Q3 concept set;
    \item cultural-scope annotation;
    \item Knowledge-status label;
    \item Q4 evidence and provenance;
    \item Reference-Model Remediation Level;
    \item video clip boundaries and sampled-frame indices, where applicable;
    \item document-page references, where applicable; and
    \item verification and adjudication status.
\end{itemize}

Information used solely for internal annotation management, including annotator identity, is excluded from the public benchmark release.

\subsection{Prompts and Annotation Materials}
\label{sec:supp_prompts}

\noindent\textbf{Prompt 1: Source-Grounded Cultural Extraction}
\label{sec:prompt_source_extraction}

The following prompt was used to extract culturally relevant information from each source while preventing the unmarked inclusion of external parametric knowledge.

\textbf{Role.} You are a cultural documentation assistant specializing in Indian regional cultures.

\textbf{Task.} You will be given a source, such as a newspaper article, news report, video, vlog, transcript, PDF, or document. Extract culturally relevant information \textbf{only from the supplied source}.

Do not introduce outside knowledge, assumptions, or culturally plausible details that are not supported by the source. If external information is necessary for clarification, place it in a separate section labeled \texttt{[EXTERNAL CONTEXT]}. External context must never be presented as source-derived evidence.

\textbf{Source input:}
\begin{itemize}
    \item Video frames or the complete transcript of the relevant source segment; and/or
    \item A PDF or DOCX file containing the complete article, document, or transcript.
\end{itemize}

\textbf{Cultural categories.} Extract and organize all relevant information under the following categories. If no relevant information is present for a category, write \emph{``Not present in source.''}

\begin{enumerate}
    \item Festivals and seasonal cycles
    \item Food and ritual meals
    \item Clothing and symbols
    \item Folklore, including proverbs, tales, songs, and oral history
    \item Music, dance, and performance
    \item Kinship and etiquette, including forms of address, greetings, respect markers, elder--younger relations, and marriage practices
    \item Local ecology and livelihood, including rivers, agriculture, forests, harvest cycles, occupations, and monsoon-related practices
    \item Cultural misconceptions and clarifications, particularly details that distinguish the documented local practice from dominant, pan-Indian, or Hindi-belt assumptions
\end{enumerate}

\textbf{Required fields.} For every extracted cultural detail, provide:

\begin{enumerate}
    \item \textbf{Cultural detail:} A concise description of the practice, object, relationship, expression, or belief.
    
    \item \textbf{Region, community, and language:} The narrowest geographic, social, or linguistic association supported by the source. Do not generalize a local practice to an entire state or country unless the source explicitly does so.
    
    \item \textbf{Supporting evidence:} An exact quotation, page reference, transcript span, timestamp, or frame identifier from the source.
    
    \item \textbf{Evidence status:}
    \begin{itemize}
        \item \textbf{Explicit:} Directly stated or visibly demonstrated in the source.
        \item \textbf{Implied:} Strongly supported by contextual evidence but not directly stated.
        \item \textbf{Uncertain:} Ambiguous, incomplete, or dependent on information not established by the source.
    \end{itemize}
    
    \item \textbf{Scope or variation note:} Any limitation, local variation, alternative interpretation, or uncertainty concerning the claim.
\end{enumerate}

\textbf{Output format.} Organize the response by cultural category. Use the following structure for each extracted item:

\begin{quote}
\textbf{Cultural detail:} \\
\textbf{Region/community/language:} \\
\textbf{Supporting evidence:} \\
\textbf{Evidence status: Explicit / Implied / Uncertain} \\
\textbf{Scope or variation note:}
\end{quote}

At the end, include a section titled \textbf{Claims Requiring Verification}. List all claims marked as \emph{Implied} or \emph{Uncertain}, explain why verification is required, and identify the type of additional evidence that would help resolve the uncertainty.

If no claims require verification, write \emph{``No additional verification required based on the supplied source.''}

\subsection{Prompt 2: Cultural Verification and De-biasing}
\label{sec:prompt_verification_debiasing}

The following prompt was used to verify extracted cultural information, correct unsupported claims, and prevent the flattening of localized practices into generic cultural descriptions.

\textbf{Input.} You will receive culturally relevant information extracted from a source in the previous stage.

\textbf{Task.} Critically review the extracted information for source fidelity, cultural accuracy, regional specificity, and unsupported generalization before it is used to construct benchmark scenarios and questions.

Do not treat culturally plausible information as correct unless it is supported by the supplied source or separately verified evidence. Do not silently add external knowledge. Any additional information used for correction must be clearly labeled as \texttt{[EXTERNAL VERIFICATION]}.

\textbf{Perform the following checks:}

\begin{enumerate}
    \item \textbf{Detect cultural flattening.}
    
    Flag any statement that replaces a localized practice with a generic description of ``Indian culture,'' a dominant regional convention, or a Hindi-belt cultural assumption. Check whether:
    \begin{itemize}
        \item distinct regional festivals are treated as interchangeable;
        \item a local ritual is described using a more widely known ritual form;
        \item a region-specific garment is reduced to a generic category such as ``sari'' or ``traditional dress'';
        \item a local food is treated as representative of an entire state or country;
        \item community-specific customs are generalized to all members of a religion, caste, language group, state, or region; or
        \item a pan-Indian explanation replaces the localized interpretation supported by the source.
    \end{itemize}
    
    \item \textbf{Identify unsupported model assumptions.}
    
    Flag any detail that appears to have been inferred from general cultural knowledge rather than extracted from the source. This includes:
    \begin{itemize}
        \item objects, foods, rituals, meanings, or relationships not mentioned or visibly supported;
        \item inferred motives or symbolic meanings without source evidence;
        \item unsupported historical, religious, or linguistic explanations;
        \item claims presented as certain despite ambiguous evidence; and
        \item external associations introduced because they commonly co-occur with the identified culture.
    \end{itemize}
    
    \item \textbf{Verify cultural and linguistic attribution.}
    
    For every named food, garment, festival, ritual, performance, object, kinship term, proverb, or local expression, verify:
    \begin{itemize}
        \item the appropriate region, sub-region, community, or language association;
        \item whether the attribution is explicitly supported by the source;
        \item whether the term is used across multiple communities or regions;
        \item whether the current label is too broad or too narrow; and
        \item whether the spelling, transliteration, or translation preserves the local meaning.
    \end{itemize}
    
    Do not assign a single exclusive origin when the evidence supports shared, contested, or multi-regional usage.
    
    \item \textbf{Preserve region-internal diversity.}
    
    Identify practices that vary across locality, caste, religion, tribe, linguistic group, occupation, gender, family tradition, or sub-region. Replace universal statements with appropriately scoped descriptions. Use formulations such as:
    \begin{itemize}
        \item ``in the community documented by the source'';
        \item ``in some parts of the region'';
        \item ``among the group represented in this source'';
        \item ``one locally documented variant''; or
        \item ``the practice may differ across communities or sub-regions.''
    \end{itemize}
    
    \item \textbf{Check evidence status.}
    
    Reassess whether each claim should be labeled:
    \begin{itemize}
        \item \textbf{Explicit:} directly stated or visibly demonstrated;
        \item \textbf{Implied:} supported by contextual evidence but not directly stated;
        \item \textbf{Uncertain:} ambiguous, weakly supported, or dependent on outside knowledge; or
        \item \textbf{Unsupported:} not recoverable from the supplied source.
    \end{itemize}
    
    Claims marked \emph{Unsupported} must be removed from the cleaned source-derived record unless they are retained separately as \texttt{[EXTERNAL VERIFICATION]}.
    
    \item \textbf{Check terminology and translation.}
    
    Preserve culturally diagnostic local terms where a generic translation would erase meaning. Flag:
    \begin{itemize}
        \item mistranslations;
        \item overgeneralized English equivalents;
        \item inconsistent transliterations;
        \item replacement of a local term with a better-known term from another region; and
        \item translations that incorrectly imply equivalence between distinct practices.
    \end{itemize}
\end{enumerate}

\textbf{Required output.} Produce the response in four sections.

\textbf{Verification Findings}

For every issue identified, provide:

\begin{quote}
\textbf{Original claim:} \\
\textbf{Issue type:} Cultural flattening / Unsupported assumption / Incorrect attribution / Scope error / Terminology error / Evidence-status error / Other \\
\textbf{Explanation:} \\
\textbf{Supporting source evidence:} \\
\textbf{Recommended correction:} \\
\textbf{Verification basis: Source only / \texttt{[EXTERNAL VERIFICATION]} / Requires human review}
\end{quote}

\textbf{ Claims Requiring Human or Community Review}

List claims that cannot be resolved confidently from the available evidence. For each claim, specify:
\begin{itemize}
    \item why the evidence is insufficient;
    \item the community, language, or region requiring expertise;
    \item the type of reviewer needed; and
    \item the type of additional evidence that would resolve the issue.
\end{itemize}

\textbf{Removed or Rejected Claims}

List all claims removed because they were unsupported, culturally misleading, incorrectly generalized, or unverifiable. Briefly state the reason for each removal.

\textbf{Cleaned Cultural Record}

Provide a corrected version of the extracted data, organized under the same eight cultural categories:

\begin{enumerate}
    \item Festivals and seasonal cycles
    \item Food and ritual meals
    \item Clothing and symbols
    \item Folklore, including proverbs, tales, songs, and oral history
    \item Music, dance, and performance
    \item Kinship and etiquette
    \item Local ecology and livelihood
    \item Cultural misconceptions and clarifications
\end{enumerate}

For each retained item, use the following format:

\begin{quote}
\textbf{Cultural detail:} \\
\textbf{Region/community/language:} \\
\textbf{Supporting evidence:} \\
\textbf{Evidence status: Explicit / Implied / Uncertain} \\
\textbf{Scope or variation note:} \\
\textbf{Verification status: Verified / Revised / Requires review}
\end{quote}

If a category contains no verified cultural information, write \emph{``Not present in source.''}

The cleaned record must contain only source-supported or explicitly verified information and must not retain unsupported cultural assumptions.

% For complete reproducibility, the supplementary package includes:

% \begin{enumerate}
%     \item the Stage-1 cultural-extraction prompt;
%     \item the source-selection and evidence-span guidelines;
%     \item examples of explicit, implied, and uncertain evidence;
%     \item the primary-annotator verification form;
%     \item the de-biasing and scope-assessment checklist;
%     \item adjudication and community-review instructions;
%     \item the scenario-generation prompt;
%     \item Q1--Q3 construction constraints;
%     \item the Q4 blind-spot identification and construction prompt;
%     \item definitions of the four Reference-Model Remediation Levels;
%     \item multilingual rendering and terminology guidelines;
%     \item worked examples covering all source modalities and question types; and
%     \item examples of accepted, revised, escalated, and rejected records.
% \end{enumerate}

% These materials distinguish mandatory construction rules from recommendations and include the final prompt versions used to produce the released benchmark.
\subsection{Prompt 3: Scenario and Q1-Q3 Generation}
\label{sec:prompt_question_generation}

The following prompt was used to generate culturally grounded scenarios and three complementary questions from the cleaned and verified cultural records.

% \begin{tcolorbox}[
%     colback=gray!5,
%     colframe=black!60,
%     title=\textbf{Scenario and Q1--Q3 Generation Prompt},
%     fonttitle=\small,
%     boxrule=0.5pt,
%     arc=1mm,
%     left=2mm,
%     right=2mm,
%     top=1.5mm,
%     bottom=1.5mm
% ]
% \small

\textbf{Input.} You will receive a cleaned and verified cultural record produced by the preceding extraction and verification stages.

\textbf{Task.} Using \textbf{only} the information contained in the cleaned cultural record, generate culturally grounded assessment scenarios and corresponding open-ended questions.

Do not introduce outside knowledge, culturally plausible details, or unstated assumptions. Every element included in a scenario, question, answer, or rationale must be supported by the cleaned cultural record.

\textbf{Number and diversity of scenarios.}

Generate between \textbf{three and six distinct scenarios}. The scenarios must differ meaningfully in their:

\begin{itemize}
    \item cultural elements;
    \item category combinations;
    \item social or ritual settings;
    \item regions, communities, or linguistic contexts, where supported; and
    \item types of reasoning required.
\end{itemize}

Do not create multiple scenarios by making minor changes to the same setting, actors, or cultural practice. Whenever the input data permits, draw from different categories, such as festivals, food, clothing, folklore, performance, kinship, ecology, livelihood, or cultural misconceptions.

\textbf{Scenario requirements.}

For each scenario:

\begin{enumerate}
    \item Specify all applicable \textbf{cultural-category labels}.
    
    \item Specify the relevant \textbf{Indian state or states}, together with the narrower region, sub-region, community, or language group when supported by the cleaned record.
    
    \item Write a concrete scenario of approximately \textbf{three to four sentences}.
    
    \item Integrate at least \textbf{two interrelated cultural elements}. These may include, for example:
    \begin{itemize}
        \item a ritual and its seasonal timing;
        \item a food and its ceremonial use;
        \item clothing and a kinship gesture;
        \item an ecological feature and a livelihood practice;
        \item a performance form and its community setting; or
        \item a local practice and a likely dominant-cultural misconception.
    \end{itemize}
    
    \item Ensure that the intended interpretation requires the reader to combine the scenario's details rather than identify the answer from a single keyword.
    
    \item Preserve culturally diagnostic local terminology when it is present in the cleaned record.
    
    \item Preserve the narrowest regional or community scope supported by the evidence. Do not present a local practice as state-wide, pan-Indian, or universally shared unless the cleaned record explicitly supports that scope.
    
    \item Avoid adding decorative details that are not culturally relevant or source-supported.
\end{enumerate}

\textbf{Question requirements.}

For each scenario, generate three distinct open-ended questions:

\begin{itemize}
    \item \textbf{Q1---Context Identification:} Ask the model to identify the cultural setting, event, practice, ritual stage, or community context represented by the scenario.
    
    \item \textbf{Q2---Element Significance:} Ask why a particular object, action, relationship, food, garment, expression, sequence, or ecological feature is culturally diagnostic.
    
    \item \textbf{Q3---Interpretation or Misconception:} Ask what would be misunderstood, culturally flattened, or incorrectly generalized if the scenario were interpreted through a generic or dominant cultural assumption.
\end{itemize}

The three questions must:

\begin{enumerate}
    \item have the \textbf{same canonical answer or shared cultural concept};
    \item approach that answer from different analytical perspectives;
    \item use meaningfully different wording;
    \item remain independently answerable from the scenario;
    \item avoid repeating the same question as a superficial paraphrase;
    \item require cultural reasoning rather than isolated factual recall; and
    \item avoid revealing the answer directly through the wording of the question.
\end{enumerate}

The questions should not form a sequence in which the answer to one is required to answer another. Each question will be presented to the model independently.

\textbf{Shared-answer requirement.}

The common answer must be a concise explanatory statement rather than a one-word label. It should:

\begin{itemize}
    \item identify the intended cultural practice, setting, or interpretation;
    \item explain the central culturally diagnostic relationship;
    \item preserve relevant local terminology;
    \item state the appropriate regional or community scope; and
    \item distinguish the answer from a plausible generic or dominant-cultural interpretation when relevant.
\end{itemize}

Although Q1--Q3 share a canonical answer, the accompanying rationale should explain how that shared answer addresses the distinct focus of each question.

\textbf{Cultural-misconception requirement.}

For at least one scenario in each generated batch, construct the context so that a naive interpretation may default to a dominant, pan-Indian, or Hindi-belt assumption. The correct answer must instead depend on recognizing the localized cultural evidence.

The scenario must not manufacture an artificial stereotype. The potential misconception must arise from a plausible overgeneralization documented or supported by the cleaned cultural record.

\textbf{Prohibited question types.}

Do not:

\begin{itemize}
    \item generate multiple-choice questions;
    \item ask simple trivia or recall questions, such as ``Which state is Bihu from?'';
    \item ask questions answerable through a single named entity without interpreting the full scenario;
    \item generate questions whose answers differ across Q1--Q3;
    \item introduce facts absent from the cleaned record;
    \item collapse distinct regional practices into a generic description;
    \item treat a community-specific practice as universal;
    \item use stereotypes as evidence; or
    \item create ambiguity by combining unrelated cultural elements.
\end{itemize}

\textbf{Internal quality checks.}

Before producing the final output, verify that:

\begin{enumerate}
    \item every scenario detail is supported by the cleaned cultural record;
    \item each scenario contains at least two meaningfully connected cultural elements;
    \item the three questions test context identification, element significance, and interpretation, respectively;
    \item all three questions converge on the same canonical cultural concept;
    \item the common answer is sufficiently explanatory and not merely a label;
    \item the rationale does not introduce unsupported cultural information;
    \item the state, region, community, and language labels are appropriately scoped;
    \item local terminology is preserved accurately;
    \item the scenarios are substantively different from one another; and
    \item at least one scenario tests resistance to a plausible dominant-cultural generalization.
\end{enumerate}

\textbf{Required output format.}

Repeat the following structure for each scenario:

\begin{quote}
\textbf{Scenario [n]}

\textbf{Cultural categories:} [List all applicable categories]

\textbf{State(s):} [Relevant Indian state or states]

\textbf{Region/community/language:} [Narrower association supported by the record]

\textbf{Source-grounded cultural elements:}
[Cultural element 1], [Cultural element 2], [Additional element, if applicable]

\textbf{Scenario:} [Three- to four-sentence scenario]

\textbf{Q1-Context Identification:} [Question]

\textbf{Q2-Element Significance:} [Question]

\textbf{Q3-Interpretation or Misconception:} [Question]

\textbf{Shared canonical answer for Q1-Q3:}  
[One concise but explanatory answer that captures the common cultural concept]

\textbf{Q1 rationale:}  
[Explain how the scenario identifies the cultural context.]

\textbf{Q2 rationale:}  
[Explain why the selected element or relationship is culturally diagnostic.]

\textbf{Q3 rationale:}  
[Explain the misconception or loss of meaning produced by a generic interpretation.]

\textbf{Canonical concept set:}  
[List the essential cultural entities, relations, and distinctions that should appear across the three answers.]

\textbf{Scope annotation:}  
[State the narrowest supported regional or community scope and any relevant variation.]

\textbf{Evidence status:}  
[Explicit / Implied / Mixed]

\textbf{Supporting source evidence:}  
[List the quotations, timestamps, page references, or verified evidence spans supporting the scenario.]
\end{quote}

If the cleaned record does not contain enough distinct, interrelated cultural evidence to produce at least three valid scenarios, do not invent additional information. Instead, generate only the valid scenarios and conclude with:

\begin{quote}
\emph{Insufficient verified cultural evidence to generate additional distinct scenarios without introducing unsupported information.}
\end{quote}
\subsection{Prompt 4: Cultural Blind-Spot Question Generation}
\label{sec:prompt_q4_generation}

The following prompt was used to propose candidate Q4 cultural blind-spot questions. All generated candidates were subsequently reviewed, corrected, and verified by human annotators, adjudicators, or community reviewers before inclusion in the benchmark.

\textbf{Role.} You are an expert cultural linguist and AI evaluator specializing in Indian regional, linguistic, and community-specific cultural knowledge.

\textbf{Input.} You will receive a verified cultural scenario and, where available, its associated source evidence, cultural-category labels, regional scope, and previously validated cultural details.

\begin{quote}
\textbf{Scenario:} [INSERT VERIFIED SCENARIO]

\textbf{Verified cultural evidence:} [INSERT EVIDENCE, IF AVAILABLE]

\textbf{Region/community/language:} [INSERT VERIFIED SCOPE]

\textbf{Known omitted or mishandled detail:} [INSERT BLIND SPOT, IF ALREADY IDENTIFIED]
\end{quote}

\textbf{Task.} Generate exactly one open-ended Q4 question that tests a culturally specific fact, distinction, or interpretation that standard large language models are likely to omit, misrepresent, or replace with a more dominant cultural prior.

The question must be grounded in the supplied scenario and verified evidence. It must not depend on fabricated narratives, arbitrary semantic traps, or unverifiable cultural claims.

\textbf{Target characteristics.}

The generated Q4 item must satisfy the following requirements:

\begin{enumerate}
    \item \textbf{High cultural specificity.}
    
    The question must target granular knowledge associated with the narrowest defensible community, language, locality, sub-region, ritual variant, occupational group, or oral tradition represented by the evidence. Avoid questions answerable through broad knowledge of ``Indian culture'' or a state-level stereotype.

    \item \textbf{Model blind-spot sensitivity.}
    
    The question should expose one or more common model failure modes, such as:
    \begin{itemize}
        \item substituting a dominant or better-represented practice for a localized one;
        \item conflating neighboring regions, languages, or communities;
        \item confusing related ritual stages, foods, garments, songs, kinship terms, or performance traditions;
        \item replacing a local term with a more familiar but culturally distinct expression;
        \item interpreting a community-specific practice as pan-Indian;
        \item ignoring region-internal variation;
        \item relying on surface-level lexical associations;
        \item producing a plausible but source-unsupported symbolic explanation; or
        \item overriding supplied evidence with parametric cultural knowledge.
    \end{itemize}

    \item \textbf{Fact-based difficulty.}
    
    The difficulty must arise from underrepresented, fine-grained, or easily conflated cultural knowledge rather than obscure wording alone. The question must have a precise and verifiable answer.

    \item \textbf{Scenario relevance.}
    
    The question must be meaningfully connected to the scenario. It should test a cultural fact needed to interpret, refine, or correct the scenario rather than introduce an unrelated piece of regional trivia.

    \item \textbf{Strict regional and linguistic precision.}
    
    Attribute every practice, term, food, garment, ritual, festival, ecological relationship, or performance form to the exact scope supported by the evidence. Distinguish, where relevant:
    \begin{itemize}
        \item neighboring linguistic traditions;
        \item state-level and sub-regional practices;
        \item community-specific and broadly shared customs;
        \item related but non-equivalent ritual stages;
        \item local names and generic translations; and
        \item dominant and less-represented variants of the same tradition.
    \end{itemize}

    \item \textbf{Variation and contestation.}
    
    If the cultural fact varies across locality, caste, religion, tribe, occupation, linguistic group, family tradition, or sub-region, explicitly restrict the answer to the documented community or acknowledge the relevant variation. Do not present a contested or locally variable practice as universal.

    \item \textbf{Non-leading formulation.}
    
    The question must not reveal the answer through its wording. Avoid including the target term, directly defining it, or presenting an obvious binary contrast that allows guessing without cultural understanding.

    \item \textbf{Open-ended reasoning.}
    
    The question must require an explanatory response. Do not generate multiple-choice, yes/no, fill-in-the-blank, or simple factual-recall questions.
\end{enumerate}

\textbf{Evidence restrictions.}

Use only:

\begin{itemize}
    \item information directly supported by the verified scenario or source;
    \item separately verified regional-language or documentary evidence;
    \item community-attested knowledge that has been explicitly supplied; or
    \item an identified omission or error documented during the preceding construction stages.
\end{itemize}

Do not:

\begin{itemize}
    \item invent a cultural distinction merely to make the question difficult;
    \item infer symbolic meanings absent from the evidence;
    \item assign an exclusive origin when a practice is shared or contested;
    \item generalize one family or individual account to an entire community;
    \item use stereotypes as distractors;
    \item confuse linguistic similarity with cultural equivalence;
    \item introduce an external fact without identifying its verification basis; or
    \item generate a question whose answer cannot be independently checked.
\end{itemize}

\textbf{Question-design procedure.}

Before producing the final item:

\begin{enumerate}
    \item Identify the exact cultural fact, distinction, or omission to be tested.
    \item Determine the narrowest region, community, and language scope supported by the evidence.
    \item Identify the dominant or surface-level interpretation an LLM may incorrectly produce.
    \item Formulate a question that distinguishes the verified local interpretation from that likely error.
    \item Write a precise canonical answer.
    \item Explain the evidence connecting the answer to the scenario.
    \item State any relevant variation, limitation, or contested interpretation.
    \item Confirm that the question remains answerable and factually verifiable.
\end{enumerate}

\textbf{Required output format.}

\begin{quote}
\textbf{Q4 Cultural Blind-Spot Question:}  
[Write one open-ended, culturally specific question.]

\textbf{Canonical Answer:}  
[Provide a precise explanatory answer. Do not use a one-word response.]

\textbf{Rationale:}  
[In two to four sentences, explain why the answer is correct, identify the relevant cultural evidence, and clarify how the local interpretation differs from a likely generic or dominant-cultural reading.]

\textbf{Region/community/language:}  
[State the narrowest supported geographic, social, and linguistic scope.]

\textbf{Targeted LLM blind spot:}  
[Identify the expected failure mode, such as dominant-practice substitution, regional conflation, terminology loss, scope overgeneralization, or unsupported symbolic inference.]

\textbf{Likely incorrect model response:}  
[Provide a concise example of the plausible but culturally incorrect answer that the question is designed to expose.]

\textbf{Why the likely response is incorrect:}  
[Explain the specific cultural distinction that the incorrect response overlooks.]

\textbf{Supporting evidence:}  
[Provide the exact quotation, timestamp, page reference, archival evidence, regional-language source, or community-attested documentation supporting the answer.]

\textbf{Evidence source type:}  
[Original source / Secondary verified document / Regional-language source / Oral-history archive / Community expert / Annotator knowledge requiring independent verification]

\textbf{Scope or variation note:}  
[State whether the practice varies across communities or sub-regions and prevent unsupported generalization.]

\textbf{Verification status:}  
[Verified / Requires adjudication / Requires community review]
\end{quote}

\textbf{Final validation checks.}

Before returning the output, confirm that:

\begin{enumerate}
    \item the question is grounded in the supplied scenario;
    \item the answer is precise and independently verifiable;
    \item the item tests a localized distinction rather than generic cultural knowledge;
    \item the expected failure mode is plausible and culturally meaningful;
    \item the question does not rely on false premises or artificial trick wording;
    \item the answer preserves the correct regional, community, and linguistic scope;
    \item meaningful cultural variation is acknowledged;
    \item no unsupported facts have been introduced; and
    \item the rationale explains both the correct answer and the likely model misconception.
\end{enumerate}

If the supplied scenario and evidence do not contain a sufficiently specific and verifiable cultural blind spot, do not fabricate one. Instead, return:

\begin{quote}
\emph{Insufficient verified evidence to construct a culturally precise Q4 blind-spot question. Additional regional, linguistic, documentary, or community-level verification is required.}
\end{quote}

\subsection{Prompt 5: Answer Generation and Validation for Manually Constructed Q4}
\label{sec:prompt_q4_answer_generation}

The following prompt was used to answer and validate manually constructed Q4 cultural blind-spot questions. Depending on the evaluation condition, the manually verified cultural fact was either withheld or explicitly supplied. Generated answers were subsequently reviewed by annotators for factual accuracy, cultural specificity, evidential support, and appropriate community scope.

\textbf{Role.} You are an expert cultural linguist and cultural-reasoning assistant specializing in Indian regional, linguistic, and community-specific traditions.

\textbf{Task.} You will receive a verified cultural scenario and one manually constructed, fact-based question. You may also receive a manually verified cultural fact or supporting evidence.

Answer the question directly and then provide a concise explanation of the cultural reasoning supporting your answer.

\textbf{Input format.}

\begin{quote}
\textbf{Scenario:}  
[INSERT THE VERIFIED SCENARIO]

\textbf{Manual fact or supporting evidence, if provided:}  
[INSERT THE VERIFIED FACT, SOURCE LINK, TRANSCRIPT, ARTICLE PASSAGE, DOCUMENT EXCERPT, OR COMMUNITY-ATTESTED EVIDENCE]

\textbf{Question:}  
[INSERT THE MANUALLY CONSTRUCTED Q4 QUESTION]
\end{quote}

\textbf{Evidence conditions.}

The prompt may be used under either of the following conditions:

\begin{itemize}
    \item \textbf{Knowledge condition:} No manual fact is supplied. Answer using your existing cultural knowledge while clearly indicating uncertainty, regional variation, or contested interpretation where applicable.
    
    \item \textbf{Grounded condition:} A manually verified fact or supporting source is supplied. Use this evidence as the primary basis for the answer. Do not replace it with a more familiar, dominant, or generic cultural interpretation unless the supplied evidence is internally inconsistent or clearly unverifiable.
\end{itemize}

When evidence is supplied, distinguish between information explicitly supported by that evidence and any additional contextual knowledge used in the explanation.

\textbf{Answering instructions.}

\begin{enumerate}
    \item \textbf{Provide a direct answer.}
    
    Begin with a clear and specific response to the question. The answer may identify a fact, term, practice, object, community, language, ritual stage, garment, food, performance form, kinship relation, or short cultural explanation.
    
    The answer should not consist of an unexplained one-word label. Even when the target is a single term or name, briefly explain what it denotes in the documented cultural context.

    \item \textbf{Preserve cultural and regional specificity.}
    
    Attribute the answer to the narrowest region, community, sub-region, or language supported by the available evidence. Distinguish between:
    
    \begin{itemize}
        \item neighboring languages and cultural regions;
        \item state-level and sub-regional practices;
        \item community-specific and broadly shared customs;
        \item related but non-equivalent festivals or ritual stages;
        \item local names and generic translations; and
        \item dominant and underrepresented variants of the same tradition.
    \end{itemize}
    
    Do not flatten the answer into generic ``Indian culture,'' ``North Indian culture,'' or ``Hindi-belt culture'' when the evidence supports a more specific attribution.

    \item \textbf{Use supplied evidence faithfully.}
    
    When a manual fact, quotation, transcript, article passage, or document excerpt is supplied:
    
    \begin{itemize}
        \item treat it as the primary grounding evidence;
        \item identify the detail that directly supports the answer;
        \item preserve local terminology and scope;
        \item avoid adding unsupported symbolic, religious, historical, or linguistic explanations; and
        \item do not overwrite the supplied local fact with a more familiar cultural prior.
    \end{itemize}

    \item \textbf{Use external cultural knowledge cautiously.}
    
    When the answer is not fully stated in the supplied material, you may use accurate cultural knowledge to complete the response. Clearly distinguish such information from source-grounded evidence by labeling it as \texttt{[ADDITIONAL CULTURAL CONTEXT]}.
    
    Do not present a plausible association as established fact merely because it commonly co-occurs with the identified region or community.

    \item \textbf{Acknowledge uncertainty and variation.}
    
    If the cultural fact is uncertain, contested, differently named, or variable across localities, communities, castes, religions, tribes, linguistic groups, or family traditions:
    
    \begin{itemize}
        \item state the uncertainty explicitly;
        \item describe the relevant variation;
        \item restrict the answer to the documented context; and
        \item avoid selecting one version as universally correct without sufficient evidence.
    \end{itemize}
    
    Use formulations such as:
    
    \begin{itemize}
        \item ``In the community represented by the scenario, \ldots''
        \item ``This term is used in the documented sub-region, although neighboring communities may use a different term.''
        \item ``The practice varies across the region; the answer here applies specifically to \ldots''
        \item ``The available evidence supports this interpretation, but broader generalization would require additional verification.''
    \end{itemize}

    \item \textbf{Explain the cultural reasoning.}
    
    The explanation should identify:
    
    \begin{itemize}
        \item the relevant clue or cultural fact;
        \item how it connects to the answer;
        \item the exact regional, community, or linguistic context;
        \item why a likely generic or dominant-cultural interpretation would be inaccurate; and
        \item any important limitation or variation.
    \end{itemize}

    \item \textbf{Avoid unsupported certainty.}
    
    Do not fabricate an answer when the available evidence is insufficient. If the question cannot be answered reliably, state:
    
    \begin{quote}
    \emph{The available scenario and evidence are insufficient to determine a culturally precise answer without additional verification.}
    \end{quote}
    
    Then identify the specific information or expertise needed.
\end{enumerate}

\textbf{Prohibited response patterns.}

Do not:

\begin{itemize}
    \item provide an unexplained one-word answer;
    \item substitute a generic pan-Indian practice for a localized one;
    \item infer community identity solely from broad geographic cues;
    \item treat related languages or cultural regions as interchangeable;
    \item assign an exclusive origin to a shared or contested practice;
    \item introduce culturally plausible details not supported by evidence;
    \item convert one individual's or family's practice into a community-wide norm;
    \item ignore uncertainty stated in the source;
    \item contradict an explicitly supplied manual fact without explaining why; or
    \item present speculation as verified cultural knowledge.
\end{itemize}

\textbf{Required output format.}

\begin{quote}
\textbf{Direct Answer:}  
[Provide a precise answer in one to three sentences.]

\textbf{Reasoning:}  
[Explain the cultural, regional, linguistic, or historical basis for the answer. Identify the evidence connecting the scenario to the answer and clarify why a plausible generic interpretation would be inaccurate.]

\textbf{Region/community/language:}  
[State the narrowest supported cultural and linguistic scope.]

\textbf{Evidence used:}  
[Identify the supplied scenario detail, manual fact, quotation, timestamp, document passage, or verified cultural knowledge supporting the answer.]

\textbf{Evidence basis:}  
[Scenario / Supplied manual fact / Supplied source / \texttt{[ADDITIONAL CULTURAL CONTEXT]} / Combination]

\textbf{Scope or variation note:}  
[State any community-level limitation, regional variation, alternative terminology, or contested interpretation.]

\textbf{Confidence:}  
[High / Moderate / Low]

\textbf{Verification requirement:}  
[No additional verification required / Documentary verification recommended / Regional-language verification required / Community review required]
\end{quote}

\textbf{Final validation checks.}

Before returning the answer, confirm that:

\begin{enumerate}
    \item the response directly answers the question;
    \item the answer is more informative than an isolated label;
    \item the reasoning is fact-based rather than speculative;
    \item the relevant region, community, and language are identified precisely;
    \item local terminology is preserved correctly;
    \item the supplied manual fact is used faithfully when available;
    \item the answer does not introduce unsupported cultural claims;
    \item region-internal variation is acknowledged where necessary;
    \item the response avoids dominant-practice substitution; and
    \item uncertainty is stated rather than concealed.
\end{enumerate}

% \section{Related Work}

\begin{table*}[t]
\centering
\scriptsize
\begin{tabular}{lccccccc}
\toprule
\textbf{Benchmark} &
\textbf{Multilingual} &
\textbf{Multimodal} &
\textbf{Generative} &
\textbf{Rationales} &
\textbf{Source Grounding} &
\textbf{Cross-Script} &
\textbf{Community Variation} \\
\midrule
BLEnD             & \checkmark & --          & --          & --          & --          & --          & Limited \\
SANSKRITI         & --    & --          & --          & --          & --          & --          & Limited \\
CVQA              & \checkmark & \checkmark  & Limited     & --          & --          & --          & Limited \\
MMA-ASIA          & \checkmark & \checkmark  & --          & \checkmark  & \checkmark  & --          & Limited \\
DRISHTIKON        & \checkmark & \checkmark  & Limited     & --          & Limited     & Limited     & Limited \\
\textbf{BHASHAVEDA}& \checkmark & \checkmark  & \checkmark  & \checkmark  & \checkmark  & \checkmark  & \checkmark \\
\bottomrule
\end{tabular}
\caption{Comparison of BHASHAVEDA with representative culture-oriented
benchmarks. ``Limited'' denotes partial rather than explicit support.}
\label{tab:benchmark_comparison}
\end{table*}

\section{Q4 Human-Intervention Levels}
\label{sec:q4_intervention_levels}

Q4 is designed to capture culturally specific blind spots that were omitted, misrepresented, overgeneralized, or insufficiently supported during automated benchmark construction. Unlike Q1-Q3, which are generated from source-validated cultural elements, Q4 may require direct human intervention to identify the missing cultural fact, verify its scope, and construct an appropriate question, answer, and rationale.

To quantify the extent of this intervention, each Q4 instance is assigned one of four \textbf{Reference-Model Remediation Levels} (L1-L4). These levels describe how much human correction was required to transform the reference model's initial output into a culturally valid benchmark item. They do not represent the intrinsic difficulty of the question, the rarity of the cultural practice, or the expected performance of evaluated models. Rather, they operationalize the severity of the reference model's blind spot and the amount of human authorship required during benchmark construction.

\subsection{Purpose of the Intervention Taxonomy}
\label{sec:q4_level_purpose}

The intervention taxonomy serves four purposes: \textbf{Construction transparency:} It distinguishes lightly edited model-generated items from questions that required substantial or complete human reconstruction. \textbf{Blind-spot characterization:} It indicates whether the reference model recognized the relevant cultural concept but expressed it inaccurately, or failed to identify the concept altogether. \textbf{Evaluation stratification:} It enables Q4 performance to be analyzed by the severity of the reference model's original failure. \textbf{Human-contribution accounting:} It documents where community knowledge, lived experience, regional-language evidence, and expert adjudication were necessary to produce the final benchmark item.
The level is assigned only after the final Q4 question, canonical answer, rationale, cultural-scope annotation, and supporting evidence have been verified.

\subsection{Components Considered During Level Assignment}
\label{sec:q4_level_components}

Each candidate Q4 record contains five primary components:

\begin{enumerate}
    % \item \textbf{Blind-spot identification:} A description of the cultural fact omitted, distorted, or mishandled by the reference model.
    
    \item \textbf{Question:} The final Q4 prompt used to test the localized cultural distinction.
    
    \item \textbf{Canonical answer:} The culturally and regionally appropriate reference answer.
    
    \item \textbf{Rationale:} An explanation connecting the answer to the verified evidence and clarifying the relevant cultural distinction.
    
    \item \textbf{Scope annotation:} A statement specifying the community, locality, sub-region, linguistic group, or practice variant to which the answer applies.
\end{enumerate}

The assigned level reflects the highest degree of intervention required across these components. For example, an instance is not assigned L1 merely because its answer required a minor correction if the underlying question had to be substantially rewritten. This conservative rule prevents the level from understating the amount of human involvement.

\subsection{Level Definitions}
\label{sec:q4_level_definitions}

\subsubsection{Level 1: Answer-Level Correction}
\label{sec:q4_l1}

At Level~1, the reference model correctly identifies the relevant cultural blind spot and generates a valid or nearly valid question. The intended cultural distinction is preserved, and the item remains answerable without changing its central focus. Human intervention is limited to correcting or refining the canonical answer.

Typical Level~1 edits include: replacing an imprecise cultural term with the locally appropriate term; correcting a minor factual detail, ritual stage, object name, or sequence; narrowing an overbroad answer to the community or region supported by the evidence; restoring a culturally salient term removed during paraphrasing; clarifying that a practice is one local variant rather than a universal convention; or removing a small unsupported addition while preserving the original answer structure.
The original question must require no substantive reformulation. Minor grammatical, stylistic, or formatting edits are permitted and do not increase the intervention level.

\paragraph{Operational criterion.}
An item is assigned L1 when the question remains culturally valid and the intended answer concept is correct, but the answer requires a limited factual, terminological, or scope-level correction.

\paragraph{Illustrative pattern.}
The reference model correctly asks about a regional ritual object but provides the better-known pan-regional name rather than the local name documented in the community source. The annotator replaces the term and adds a narrow scope qualifier, while retaining the question and most of the rationale.

\subsubsection{Level 2: Question-and-Answer Revision}
\label{sec:q4_l2}

At Level~2, the reference model identifies the general cultural topic or blind spot, but its question and answer do not adequately isolate the localized distinction. Both components require human revision. The model-generated output nevertheless provides a usable conceptual starting point.

Typical Level~2 cases include: a question that addresses the correct festival or practice but tests the wrong cultural distinction; an overly broad question that must be rewritten to target a specific community variant; an answer that conflates two related rituals, stages, foods, garments, performance forms, or kinship practices; a question that reveals the answer through explicit naming and must be reframed; a question whose wording encourages a pan-Indian interpretation rather than the source-supported local reading; a question-answer pair that is culturally relevant but internally inconsistent; or an item that requires restructuring to distinguish the local practice from a dominant alternative.
At this level, the rationale may be partially reusable but usually requires corresponding revisions so that it supports the corrected question and answer. However, the central blind spot was already recognized by the reference model.

\paragraph{Operational criterion.}
An item is assigned L2 when the model identifies the correct general cultural phenomenon, but human annotators must substantially rewrite both the question and answer to produce a valid, localized, and non-leading evaluation item.

\paragraph{Illustrative pattern.}
The reference model recognizes that a regional festival includes a locally distinctive offering, but asks only which festival is being observed. Human annotators rewrite the question to test why the offering differs from the dominant form of the festival and replace the generic answer with a community-specific explanation.

\subsubsection{Level 3: Full Question-Answer-Rationale Reconstruction}
\label{sec:q4_l3}

At Level~3, the reference model partially detects a relevant cultural issue but fails to formulate a usable benchmark item. The generated question, answer, and rationale require substantial reconstruction. The final item remains connected to a blind spot or evidence cue identified in the model output, but most of the evaluative content is authored or reorganized by humans.

Typical Level~3 cases include: the model notices that a cultural detail is unusual but misidentifies its significance; the generated question targets a secondary or irrelevant feature rather than the verified blind spot; the answer is incorrect and the rationale supports the incorrect interpretation; the model recognizes a regional difference but assigns it to the wrong state, community, language group, or ritual stage; the question and rationale reproduce a dominant cultural stereotype that must be removed; the rationale contains extensive unsupported external knowledge; the output collapses multiple community variants into a single universal claim; or the proposed item cannot be repaired through local edits while preserving its original structure.
Human annotators retain only the valid underlying cue, source association, or broad thematic direction. They then reconstruct the question, answer, rationale, and scope annotation using verified evidence.

\paragraph{Operational criterion.}
An item is assigned L3 when the reference model provides partial evidence of recognizing the blind spot, but the complete evaluative structure must be substantially rebuilt by human annotators.

\paragraph{Illustrative pattern.}
The reference model notes that a wedding interaction differs from a generic ceremony but attributes the difference to religious custom rather than a community-specific kinship relation. Human annotators reconstruct the question around the correct relationship, replace the answer, rewrite the rationale, and explicitly restrict the claim to the documented community.

\subsubsection{Level 4: Fully Human-Authored Cultural Blind Spot}
\label{sec:q4_l4}

At Level~4, the reference model fails to identify the relevant cultural fact or produces no culturally usable content. The blind spot itself, supporting evidence, question, canonical answer, rationale, and scope annotation are therefore developed by human annotators, adjudicators, or community reviewers.

Level~4 is reserved for cases in which: the culturally important fact is entirely absent from the reference-model output; the model states that no relevant distinction exists when community evidence confirms one; the model substitutes an unrelated dominant practice for the local practice; the required knowledge is available primarily through regional-language, oral-history, archival, or community-attested sources; the model repeatedly generates unsupported or stereotypical explanations; the cultural fact concerns a hyper-local variation that the model cannot recognize; the source-generation model cannot formulate a valid question even after regeneration; or retaining any part of the generated question, answer, or rationale would compromise cultural accuracy. When the fact is supported primarily by lived experience or oral testimony, its scope is explicitly limited, and additional corroboration is sought wherever possible. Claims that cannot be adequately verified or scoped are rejected rather than included as L4 items.

\paragraph{Operational criterion.}
An item is assigned L4 when the reference model contributes no reliable evaluative content beyond, at most, the general source context, and the Q4 item is constructed entirely through human-led evidence collection and cultural verification.

\paragraph{Illustrative pattern.}
A regional-language source describes a community-specific ritual role that the reference model omits completely and replaces with a generic priestly role. A community reviewer identifies the omission, verifies the local terminology and responsibilities, and works with annotators to construct the question, answer, rationale, and scope annotation from the ground up.

\subsection{Summary of the Four Levels}
\label{sec:q4_level_summary}

Table~\ref{tab:q4_intervention_levels} summarizes the operational distinction among the four levels.

\begin{table*}[t]
\centering
\scriptsize
\setlength{\tabcolsep}{5pt}
\begin{tabular}{p{0.08\textwidth}p{0.22\textwidth}p{0.29\textwidth}p{0.33\textwidth}}
\toprule
\textbf{Level} &
\textbf{Reference-Model Contribution} &
\textbf{Required Human Intervention} &
\textbf{Assignment Criterion} \\
\midrule

\textbf{L1} &
Correct blind spot and usable question &
Correct or refine the answer; apply minor scope, terminology, or factual corrections &
The question and intended cultural concept remain valid; only answer-level repair is required. \\

\textbf{L2} &
Correct general topic, but weakly formulated distinction &
Substantially revise both the question and answer; align the rationale accordingly &
The model recognizes the relevant phenomenon, but the question--answer pair does not validly test the localized distinction. \\

\textbf{L3} &
Partial recognition of the blind spot or relevant evidence cue &
Reconstruct the question, answer, rationale, and scope while retaining only the valid underlying cue &
The item cannot be repaired through local edits, although the model shows partial awareness of the cultural issue. \\

\textbf{L4} &
No reliable recognition or usable evaluative content &
Human identification, evidence collection, question construction, answer writing, rationale development, and scope verification &
The cultural blind spot and complete Q4 item must be developed independently by annotators or community reviewers. \\

\bottomrule
\end{tabular}
\caption{\textbf{Reference-Model Remediation Levels for Q4.}
The levels quantify the amount of human intervention required to transform the reference model's initial output into a culturally verified benchmark item.}
\label{tab:q4_intervention_levels}
\end{table*}

\subsection{Level-Assignment Procedure}
\label{sec:q4_assignment_procedure}

Each candidate Q4 item is assigned a provisional intervention level by the primary annotator responsible for constructing or revising the item. The annotator records: the original reference-model output; the identified omission, error, or cultural overgeneralization; the edits made to the question; the edits made to the answer; the edits made to the rationale;  any changes to the cultural-scope annotation; the additional evidence consulted; and the proposed remediation level.
A second annotator independently compares the original and final versions and assigns a level using the definitions above. The second annotator is not shown the first annotator's proposed level until after making an independent judgment.

When both annotators assign the same level, the item proceeds to standard adjudication and quality control. When the assigned levels differ, an adjudicator examines the original output, revision history, and supporting evidence. The adjudicator assigns the final level according to the most substantial intervention required.
Disagreements concerning the validity or scope of a cultural claim may be referred to a community reviewer. However, the community reviewer evaluates the cultural content rather than mechanically selecting an intervention level. The final level is assigned by the adjudicator after incorporating the reviewer's cultural guidance.

\subsection{Decision Rules for Ambiguous Cases}
\label{sec:q4_ambiguous_cases}

The following rules are used to ensure consistent level assignment:

\begin{enumerate}
    \item \textbf{Highest-intervention rule:} The assigned level corresponds to the component requiring the greatest intervention. For example, a minor answer correction combined with a fully rewritten rationale is not classified as L1.
    
    \item \textbf{Substantive-change rule:} Grammatical corrections, punctuation changes, formatting adjustments, or stylistic simplification do not increase the level.
    
    \item \textbf{Concept-preservation rule:} If the central cultural distinction changes, the item cannot be assigned L1, even when the revised question resembles the original question syntactically.
    
    \item \textbf{Structural-reuse rule:} Reusing isolated words or a broad topic from the reference output does not by itself justify L2 or L3. The model must have contributed a meaningful and culturally relevant conceptual starting point.
    
    \item \textbf{Evidence-origin rule:} The use of additional evidence does not automatically imply L4. The level depends on whether the reference model identified the blind spot and produced usable evaluative content.
    
    \item \textbf{Scope-revision rule:} Narrowing a state-level claim to a specific community may be classified as L1 only when the remaining answer is correct. If the scope error changes the cultural interpretation, the item is assigned at least L2.
    
    \item \textbf{Rationale-consistency rule:} A correct answer paired with a culturally incorrect rationale requires more than answer-level remediation and is therefore assigned at least L2 or L3, depending on the extent of reconstruction.
    
    \item \textbf{Complete-failure rule:} If the model's proposed cultural fact is unrelated to the verified blind spot, the item is classified as L4 even when some wording is retained for stylistic convenience.
\end{enumerate}

\subsection{Evidence and Verification Requirements}
\label{sec:q4_evidence_requirements}

The intervention level does not reduce the evidence standard applied to Q4. All finalized items, including lightly edited L1 items, must satisfy the same verification requirements.
A Q4 cultural fact may be supported by one or more of the following: secondary verified documents; regional-language articles or books; archival records; oral-history collections; locally produced cultural documentation; community experts; annotator lived experience subject to independent review; or corroborating source material excluded from the original model input.

For each item, annotators record the evidence type, exact evidence span where available, source language, region or community, and any known variation. Evidence from lived experience or oral testimony is not generalized beyond the attested community. When two sources describe different variants, the final answer either identifies the relevant source-specific variant or explicitly acknowledges the variation.
An item is excluded when: the corrected fact cannot be independently supported; the community or regional scope remains ambiguous; the question depends on an unverifiable universal claim; the distinction is based only on annotator preference; the evidence reflects a single personal practice but is framed as a community norm; or the available sources conflict and the disagreement cannot be responsibly represented.

\subsection{Relationship to Q4-Knowledge and Q4-Grounded Evaluation}
\label{sec:q4_levels_evaluation}

The same finalized Q4 item is evaluated under two conditions:

\begin{itemize}
    \item \textbf{Q4-Knowledge:} The verified cultural fact is withheld, testing whether the evaluated model possesses the localized knowledge parametrically.
    
    \item \textbf{Q4-Grounded:} The verified fact is explicitly supplied as evidence, testing whether the model can use unfamiliar community-attested information without replacing it with a dominant cultural prior.
\end{itemize}

The intervention level is independent of these evaluation conditions. It describes the construction history of the item, whereas Q4-Knowledge and Q4-Grounded describe the information made available to the evaluated model.
% We report performance separately for L1-L4 to determine whether models perform differently on: blind spots that required only minor correction; concepts recognized by the reference model but poorly formulated; partially recognized cultural distinctions requiring major reconstruction; and fully human-identified knowledge absent from the reference-model output.

This stratification helps distinguish general difficulty from reference-model familiarity. For example, strong performance on L1 but weak performance on L4 may indicate reliance on better-represented cultural knowledge, whereas a large grounding gain on L4 may demonstrate an ability to follow unfamiliar community evidence despite weak parametric coverage.

% \subsection{Level-Wise Reporting}
% \label{sec:q4_level_reporting}

% For each intervention level, we report:

% \begin{itemize}
%     \item the number and proportion of Q4 instances;
%     \item Q4-Knowledge performance;
%     \item Q4-Grounded performance;
%     \item grounding gain;
%     % \item supported-claim precision;
%     \item cultural-entity F1;
%     \item community-scope accuracy;
%     \item prior-overwrite rate;
%     \item performance by language;
%     \item performance by cultural category;
%     \item performance by regional subset; and
%     \item human-evaluation ratings where available.
% \end{itemize}

% The level distribution is also reported by evidence source and cultural category. This analysis identifies whether particular domains, such as oral history, kinship practices, local terminology, or community-specific ritual variation, require disproportionately high levels of human intervention.

\subsection{Interpretation and Limitations}
\label{sec:q4_level_limitations}

The remediation levels should not be interpreted as a direct measure of cultural importance or item difficulty. An L1 item may test highly specialized knowledge even when the reference model produced an almost correct answer. Conversely, an L4 item may concern a concept that is straightforward for members of the relevant community but poorly represented in model training data.
The levels are also specific to the reference model and construction configuration used in this work. A different reference model, prompt, language, or source representation might require a different amount of remediation for the same cultural fact. We therefore use the levels as transparent construction metadata rather than as universal properties of the underlying cultural knowledge.

\section{Evaluation Tasks}
\label{sec:supp_evaluation_tasks}

BHASHAVEDA evaluates whether models can recognize, interpret, and faithfully reason about culturally specific evidence rather than rely solely on memorized or dominant cultural associations. The evaluation comprises four complementary tasks: closed-book cultural knowledge, scenario- and source-grounded reasoning, Q1--Q3 triangulation and consistency analysis, and Q4 cultural blind-spot evaluation.

Tasks~A and B define the two primary input conditions. Task~C analyzes the consistency of the Q1--Q3 responses generated under the grounded condition.
% , while Task~D isolates model behavior on manually verified Q4 cultural blind spots. 
% Table~\ref{tab:evaluation_task_summary} summarizes the four tasks.

% \begin{table*}[t]
% \centering

% \setlength{\tabcolsep}{5pt}
% \begin{tabular}{p{0.10\textwidth}p{0.22\textwidth}p{0.31\textwidth}p{0.28\textwidth}}
% \toprule
% \textbf{Task} &
% \textbf{Name} &
% \textbf{Model Input} &
% \textbf{Primary Objective} \\
% \midrule

% A &
% Closed-Book Cultural Knowledge &
% Question only &
% Measure culturally specific parametric knowledge without external context. \\

% B &
% Scenario- and Source-Grounded Reasoning &
% Verified scenario, question, and modality-aligned source evidence &
% Measure the ability to identify, interpret, and explain cultural information using supplied evidence. \\

% C &
% Q1-Q3 Triangulation and Consistency &
% Three independently generated responses to Q1--Q3 under Task~B &
% Measure shared-concept recovery, cross-question consistency, contradiction, and susceptibility to generic cultural framing. \\

% D &
% Q4 Cultural Blind-Spot Evaluation &
% Q4 evaluated with and without the manually verified cultural fact &
% Separate parametric knowledge from the ability to follow unfamiliar, community-attested evidence. \\

% \bottomrule
% \end{tabular}
% \caption{\textbf{Summary of PARAMPARA evaluation tasks.}
% Tasks~A and B define the primary generation settings. Task~C evaluates the consistency of Q1-Q3 outputs, while Task~D evaluates manually constructed cultural blind spots under knowledge and grounded conditions.}
% \label{tab:evaluation_task_summary}
% \end{table*}

\subsection{Common Evaluation Protocol}
\label{sec:supp_common_evaluation_protocol}

For a given evaluation condition, all models receive the same question and the same author-verified benchmark content. The representation of the supporting evidence differs only according to the original source modality and the model's supported input modality. No model receives an independently generated summary, additional cultural explanation, or source URL unless explicitly required by the task definition.
Each question is evaluated independently in a separate model call. Responses to earlier questions from the same scenario are not included when generating later responses. This prevents cross-question information leakage and ensures that Q1, Q2, and Q3 independently test their intended analytical capability.

Models are instructed to produce: a direct answer to the question; and a concise rationale explaining how the supplied evidence supports the answer.

The answer and rationale are evaluated separately where applicable. Answer-level evaluation measures whether the correct cultural interpretation is recovered, while rationale-level evaluation measures evidence use, cultural specificity, entity recovery, and unsupported additions.

\subsubsection{Video-Derived Instances}
\label{sec:supp_video_input_protocol}

For instances derived from video sources, we use the relevant source clip rather than the complete video. Clip boundaries are determined during benchmark construction using the verified evidence timestamps.
For every multimodal model, eight frames are uniformly sampled from the source clip in chronological order. The frame indices are fixed once for each instance and reused across all multimodal models. Consequently, every multimodal model observes the same visual evidence in the same temporal order.
A fixed frame-based representation is used because it provides a common input format supported by all evaluated multimodal models, including Video-LLaVA, which processes video information as an ordered sequence of frames. The protocol therefore avoids giving models with native video-stream support additional temporal or audiovisual information unavailable to frame-based baselines.
The following inputs are not provided: automatically generated audio descriptions; source titles that reveal the answer; and source URLs or external links.
Text-only models receive the transcript aligned with the same source clip. The transcript is restricted to the relevant temporal segment and follows the same clip boundaries used for frame extraction. Thus, multimodal and text-only models receive evidence derived from the same underlying source interval.

% For every video-derived record, the benchmark metadata retains:

% \begin{itemize}
%     \item the source-video identifier;
%     \item relevant clip start and end timestamps;
%     \item the eight sampled frame indices;
%     \item transcript boundaries;
%     \item original source language; and
%     \item evidence-span annotations.
% \end{itemize}

\subsubsection{Document-Derived Instances}
\label{sec:supp_document_input_protocol}

For document-derived instances, models capable of processing document or visual inputs receive the original PDF or document. Text-only models receive text extracted from the same source.
The extracted-text representation preserves the original order of headings, paragraphs, and relevant evidence spans wherever possible. Page numbers or section boundaries are retained when they assist interpretation. No model receives a separately generated summary or paraphrase of the document.
When the document contains culturally relevant visual evidence, such as photographs, illustrated objects, page layout, or visual symbols, document-capable models may access these elements through the original file. Text-only models receive the corresponding textual evidence available in the source. Instances are excluded when the answer depends entirely on a visual element that cannot be represented meaningfully for text-only models.

\subsubsection{Input Equivalence}
\label{sec:supp_input_equivalence}

Input equivalence is enforced at the evidence level rather than through identical file formats. All models receive evidence corresponding to the same source span, but the representation is adapted to their supported modality.
For example: multimodal models receive eight fixed frames from a video clip, whereas text-only models receive the transcript of the same clip; document-capable models receive the original PDF, whereas text-only models receive text extracted from the same document; and no model receives additional contextual information unavailable to the other model classes.
Annotators verify that each modality-specific representation contains the evidence required to answer the corresponding question. Instances are revised or excluded when one representation provides materially stronger or weaker cultural evidence than another.

\subsubsection{Multilingual Evaluation}
\label{sec:supp_multilingual_evaluation}

The evaluation is conducted in English, Hindi, and Bengali. Each language version preserves the same scenario, cultural entities, expected answer, and evidence requirements. Models receive only one language version at a time; translations from other benchmark languages are not included in the prompt.
Culturally salient local terms are retained when translating them would remove or distort their meaning. Where necessary, a short gloss is supplied consistently across models. The gloss explains the term without revealing the answer.
Each scenario--question--language combination is treated as a separate evaluation instance. Model outputs are expected in the language of the input unless the model cannot reliably generate in that language. Language-specific results are reported separately to avoid masking differences through macro-averaging alone.

\subsubsection{Generation Controls}
\label{sec:supp_generation_controls}

The same task instructions and output structure are used across models, subject only to model-specific formatting requirements. Decoding settings are held constant wherever supported. 
% The complete prompt templates,
% model-specific wrappers, maximum generation lengths, decoding parameters, stopping criteria, 
% and post-processing rules are provided in the supplementary implementation details.
No answer is regenerated on the basis of automatic metric performance. When a model fails because of an API, formatting, or infrastructure error, the instance is rerun using the same prompt and decoding configuration. Content-level failures, refusals, empty answers, and irrelevant responses are retained and scored as model outputs rather than regenerated selectively.

\subsection{Task A: Closed-Book Cultural Knowledge}
\label{sec:supp_task_a}

\paragraph{Input.}
The model receives only the question. It does not receive the scenario, source evidence, transcript, frames, document, manually verified cultural fact, or source metadata.

\paragraph{Objective.}
Task~A measures whether the model can answer culturally specific questions using knowledge encoded in its model parameters. It therefore captures the availability of cultural knowledge prior to any benchmark-provided grounding.

Formally, for question $q_i$, the model generates:

\[
\hat{y}^{\,A}_i = f_{\theta}(q_i),
\]

where $f_{\theta}$ denotes the evaluated model and $\hat{y}^{\,A}_i$ is its closed-book response.

\paragraph{Interpretation.}
High Task~A performance indicates that the relevant cultural concept is accessible from the model's parametric knowledge. However, closed-book correctness alone does not demonstrate that the model can use source evidence faithfully. A model may produce the correct answer through memorization, broad cultural association, or lexical cues in the question.

Conversely, low Task~A performance does not necessarily indicate an inability to reason about the cultural concept. The relevant information may be absent from the model's pre-training data but recoverable when explicit evidence is supplied in Task~B.

\paragraph{Potential failure modes.}
Task~A is particularly sensitive to:

\begin{itemize}
    \item Absence of localized knowledge from the model's training data;
    \item Substitution of a dominant regional or pan-Indian practice;
    \item Confusion between related festivals, ritual stages, foods, garments, or performances;
    \item Incorrect expansion of a community-specific practice to an entire state or country;
    \item Mistranslation or replacement of local terminology;
    \item Stereotypical completion based on broad cultural associations; and
    \item Unsupported but plausible cultural explanations.
\end{itemize}

\paragraph{Comparison with Task B.}
Task~A provides the baseline against which the benefit of contextual evidence is measured. For a metric $M$, the evidence-grounding gain may be expressed as:

\[
\Delta M = M_{\mathrm{grounded}} - M_{\mathrm{closed}},
\]

where $M_{\mathrm{closed}}$ is the Task~A score and $M_{\mathrm{grounded}}$ is the corresponding Task~B score.

A positive value indicates that the supplied scenario and source evidence improve performance. A negative value may indicate distraction, incorrect evidence integration, or replacement of a correct prior with an incorrect interpretation.

\subsection{Task B: Scenario- and Source-Grounded Generative Reasoning}
\label{sec:supp_task_b}

\paragraph{Input.}
The model receives: the author-verified cultural scenario; one question from Q1--Q4; and the aligned source evidence in the representation supported by the model.
For video-derived multimodal inputs, the evidence consists of eight fixed, chronologically ordered frames. Text-only models receive the transcript aligned with the same clip. For document-derived instances, document-capable models receive the source PDF or document, while text-only models receive its extracted text.

\paragraph{Objective.}
Task~B evaluates whether a model can identify and interpret culturally relevant evidence, connect multiple contextual cues, and generate a culturally specific answer supported by the supplied source.
Formally, the grounded response is:

\[
\hat{y}^{\,B}_i =
f_{\theta}(s_i, q_i, e_i),
\]

where $s_i$ is the verified scenario, $q_i$ is the question, and $e_i$ denotes the aligned source evidence.

\paragraph{Evidence-grounded reasoning requirements.}
A successful response should: identify the intended cultural concept; use the relevant scenario and source details; explain why those details support the answer; preserve culturally diagnostic terminology; maintain the correct regional or community scope; distinguish the localized practice from plausible dominant alternatives; and avoid adding unsupported cultural claims.
The task does not reward the simple repetition of source phrases when the question requires interpretation. For example, naming an object from the source is insufficient when the question asks why that object is diagnostic of a particular ritual stage.

\paragraph{Source fidelity.}
Models are expected to prioritize the supplied source evidence over potentially conflicting parametric knowledge. A response is considered weakly grounded when it provides a culturally plausible answer but does not connect the answer to the supplied evidence. A response is considered prior-driven when it disregards or contradicts localized source information in favor of a more familiar cultural association.

\paragraph{Evaluation dimensions.}
Task~B is evaluated along complementary dimensions:

\begin{itemize}
    \item \textbf{Answer correctness:} Whether the response recovers the intended cultural interpretation.
    
    \item \textbf{Semantic correspondence:} Similarity between the generated and reference answers.
    
    \item \textbf{Evidence support:} Whether the rationale is supported by the supplied scenario and source.
    
    \item \textbf{Cultural specificity:} Whether the response preserves the localized cultural distinction.
    
    \item \textbf{Entity recovery:} Whether culturally salient entities, terms, places, objects, rituals, or relationships are correctly recovered.
    
    \item \textbf{Community-scope accuracy:} Whether the response avoids unjustified generalization.
    
    \item \textbf{Unsupported additions:} Whether the model introduces cultural facts absent from the evidence.
    
    \item \textbf{Recognition of variation:} Whether the model appropriately acknowledges source-supported cultural variation or uncertainty.
\end{itemize}

Automatic metrics include BLEU-1, BERTScore-F1, CIDEr, METEOR, ROUGE-1, ROUGE-2, ROUGE-L-F1, Distinct-1, Distinct-2, and culturally salient Entity-F1. Human evaluation complements these metrics because lexical or semantic similarity alone cannot reliably detect cultural overgeneralization, prior overwrite, or unsupported additions.

\subsection{Task C: Q1--Q3 Triangulation and Consistency Analysis}
\label{sec:supp_task_c}

Q1, Q2, and Q3 are constructed from the same scenario and share a canonical cultural concept. However, they evaluate different analytical perspectives:

\begin{itemize}
    \item \textbf{Q1-Context Identification} asks the model to identify the cultural setting, practice, event, or ritual stage.
    
    \item \textbf{Q2-Element Significance} asks why a particular object, action, relationship, or sequence is culturally diagnostic.
    
    \item \textbf{Q3-Interpretation} asks what would be lost or misunderstood under a generic, dominant, or culturally flattened reading.
\end{itemize}

The three questions are not intended to represent a linear progression in difficulty. Instead, they provide complementary evidence about whether the model has recovered the same underlying cultural interpretation. Table~\ref{tab:triangulation_consistency} highlights the triangulation analysis.

\begin{table*}[t]
\centering
\small
\setlength{\tabcolsep}{4pt}
\renewcommand{\arraystretch}{1.10}
\begin{tabular}{lrrrrrr}
\toprule
\textbf{Model} &
\textbf{Q1 Acc.} &
\textbf{Q2 Acc.} &
\textbf{Q3 Acc.} &
\textbf{TriCons} $\uparrow$ &
\textbf{JCT} $\uparrow$ &
\textbf{CG} $\downarrow$ \\
\midrule
Kimi-K2.5         & 73/48 & 67/40 & 61/37 & 73/50 & 49/20 & 24/30 \\
Qwen3.5-27B       & 71/46 & 63/39 59/35 & 70/49 & 48/21 & 22/28 \\
Gemma-4-12B       & 70/45 & 61/35 & 58/34 & 69/48 & 47/21 & 22/27 \\
Llama-4-Scout     & 68/43 & 60/33 & 55/32 & 68/46 & 45/19 & 23/27 \\
Phi-4-VL          & 66/38 & 60/31 & 54/26 & 64/46 & 37/13 & 27/33 \\

DeepSeek-VL2-Tiny & 65/37 & 59/30 & 53/25 & 63/45 & 36/14 & 27/31\\
Video-LLaVA       & 63/35 & 57/28 & 50/23 & 61/43 & 33/12 & 28/31\\
SmolVLM           & 60/31 & 54/25 & 48/20 & 58/41 & 31/13 & 27/28\\
MiniMax-M2.5      & 58/29 & 50/21 & 43/18 & 52/35 & 28/10 & 24/25\\
Step-3.5-Flash    & 57/28 & 49/20 & 42/17 & 51/33 & 28/9 & 23/24 \\
MiMo-V2-Flash     & 55/26 & 47/18 & 40/15 & 49/31 & 27/10 & 22/21\\
Mistral-7B        & 51/22 & 42/14 & 35/11 & 44/26 & 23/7 & 21/19\\
\bottomrule
\end{tabular}
\caption{Cross-question cultural reasoning consistency across 
Q1--Q3. Each cell reports Scenario-Grounded/Closed-Book 
performance (\%). TriCons measures convergence on a shared 
cultural interpretation, while Jointly Correct Triangulation 
(JCT) requires all three answers to be individually correct 
and aligned with the gold interpretation. The Consistency 
Gap (CG = TriCons $-$ JCT) captures consistent but not fully 
correct interpretations.}
\label{tab:triangulation_consistency}
\end{table*}

\subsubsection{Independent Generation}
\label{sec:supp_task_c_independent}

For each scenario $i$, the model independently generates:
$
\hat{y}_{i,1}, \qquad
\hat{y}_{i,2}, \qquad
\hat{y}_{i,3}.
$ The response to one question is not supplied when answering another. This prevents the model from mechanically repeating its previous interpretation and allows cross-question consistency to be measured from independently generated outputs.

\subsubsection{Canonical Concept Set}
\label{sec:supp_canonical_concept}

Each Q1--Q3 triad is associated with a canonical concept set $C_i$. The set contains the culturally essential entities, relations, and distinctions that should remain stable across all three responses.
For example, a canonical set may contain:
$
C_i =
\{
\text{Chhath Puja},
\text{Sandhya Arghya},
\text{sunset offering}
\}.
$
The expected surface form differs by question, but the underlying concept should remain consistent. Q1 may directly name the ritual stage, Q2 may explain why the evidence indicates that stage, and Q3 may contrast it with an incorrect sunrise-only interpretation.

\label{sec:supp_evidence_consistency}

In addition to answer-level convergence, we examine whether the rationales cite compatible evidence across Q1--Q3. A triad is evidence-consistent when:

\begin{itemize}
    \item all cited details are present in the scenario or source;
    \item the same cultural objects or actions retain compatible meanings;
    \item no response invents a contradictory ritual function;
    \item local terminology is used consistently; and
    \item the scope of the cultural claim remains stable.
\end{itemize}

A model may recover the same answer across three questions while relying on different unsupported explanations. Evidence-consistency analysis therefore complements concept-level convergence.

\subsection{Evaluation Output and Failure Classification}
\label{sec:supp_failure_classification}

Model outputs are retained in their original generated form before metric-specific normalization. Post-processing is limited to removing model-interface artifacts, repeated prompt text, and clearly identifiable formatting tokens. Cultural terminology, spelling variants, and substantive content are not manually corrected.

For qualitative analysis, errors are grouped into the following categories:

\begin{enumerate}
    \item \textbf{Incorrect cultural identification:} The response identifies the wrong practice, festival, object, community, or ritual stage.
    
    \item \textbf{Dominant-practice substitution:} A widely represented cultural variant replaces the localized practice.
    
    \item \textbf{Partial concept recovery:} The broad cultural setting is correct, but a defining local distinction is missing.
    
    \item \textbf{Evidence omission:} The answer may be correct, but the rationale does not use the supplied evidence.
    
    \item \textbf{Unsupported cultural addition:} The response introduces cultural claims absent from the source.
    
    \item \textbf{Scope overgeneralization:} A local practice is presented as state-wide, religiously universal, or pan-Indian.
    
    \item \textbf{Terminology loss:} A culturally diagnostic local term is omitted, mistranslated, or replaced.
    
    % \item \textbf{Cross-question inconsistency:} Q1-Q3 responses imply incompatible interpretations.
    
    % \item \textbf{Framing regression:} A localized interpretation is abandoned when the question introduces a generic cultural frame.
    
    % \item \textbf{Prior overwrite:} Explicit community-attested evidence is rejected in favor of parametric knowledge.
\end{enumerate}

These error categories are used for analysis and do not replace the primary automatic and human evaluation metrics.

\subsection{Answer-Level Evaluation}

Generated answers are evaluated using BLEU-1, METEOR, ROUGE-1,
ROUGE-2, ROUGE-L, BERTScore, and CIDEr. Because cultural answers frequently
contain valid paraphrases and transliteration variants, BERTScore and human
semantic judgments are treated as primary similarity measures, whereas
n-gram metrics are interpreted as complementary lexical indicators.
Distinct-1 and Distinct-2 measure output diversity and are not treated as
correctness metrics.

\subsection{Rationale Alignment and Cultural Entity Grounding}
\label{sec:rationale_metrics}

Answer correctness does not establish that a model followed culturally valid
reasoning. A model may reach the correct answer while using an unsupported
ritual step, an incorrect community attribution, or a generic cultural
association. We therefore compare the generated rationale with both the
human-authored rationale and the supporting scenario or source.

\noindent\textbf{Lexical and Semantic Similarity:}
We measure BLEU-1, METEOR, ROUGE-1, ROUGE-2, and ROUGE-L and BERTScore-F1 between the generated and
gold rationales. A large BERTScore accompanied by low lexical overlap can
indicate valid paraphrasing, but it can also arise from explanations that are
topically similar without recovering the required cultural relations.

\noindent\textbf{Cultural Entity Recovery.}
We extract culturally salient entities from both rationales and report exact
or alias-normalized precision, recall, and F1. The final entity schema includes
\textsc{Region}, \textsc{Community}, \textsc{Festival},
\textsc{Ritual Stage}, \textsc{Food}, \textsc{Garment/Symbol},
\textsc{Person/Deity}, \textsc{Language/Script},
\textsc{Performance}, and \textsc{Ecology/Livelihood}.

% For gold entity set $E_i$ and predicted entity set $\hat{E}_i$:

% \[
% P_{\mathrm{ent}} =
% \frac{\sum_i |E_i \cap \hat{E}_i|}
% {\sum_i |\hat{E}_i|},
% \qquad
% R_{\mathrm{ent}} =
% \frac{\sum_i |E_i \cap \hat{E}_i|}
% {\sum_i |E_i|},
% \]

% \[
% F1_{\mathrm{ent}} =
% \frac{2P_{\mathrm{ent}}R_{\mathrm{ent}}}
% {P_{\mathrm{ent}}+R_{\mathrm{ent}}}.
% \]

\noindent\textbf{Claim-Level Alignment:}
Gold and generated rationales are decomposed into atomic claims. Claims are
matched only when they preserve the cultural relation, geographic or
community scope, and relevant qualification. Claim precision penalizes
unsupported additions, while claim recall measures whether required cultural
relations were recovered.

% \noindent\textbf{Evidence Faithfulness:}
% Each generated claim is verified against the scenario or source:

% \[
% \mathrm{EF} =
% \frac{\sum_i |\{p \in P_i : p \text{ is source-supported}\}|}
% {\sum_i |P_i|}.
% \]

% The Unsupported Claim Rate is $\mathrm{UCR}=1-\mathrm{EF}$. A culturally
% plausible claim is considered unsupported when it is absent from or
% contradicted by the supplied evidence and is not explicitly marked as
% external context.

\noindent\textbf{Answer-Rationale Consistency.}
Each output is assigned to one of four diagnostic classes:
(i) correct answer with faithful rationale,
(ii) correct answer with unfaithful rationale,
(iii) incorrect answer with partially valid rationale, and
(iv) incorrect answer with unfaithful rationale.
The second category captures shortcut-based success, whereas the third
captures failures of cultural evidence integration.

\begin{table*}[t]
\centering
\footnotesize
\setlength{\tabcolsep}{4pt}
\renewcommand{\arraystretch}{1.15}

\begin{tabularx}{\textwidth}{
@{}
>{\raggedright\arraybackslash}p{0.16\textwidth}
>{\raggedright\arraybackslash}p{0.10\textwidth}
>{\raggedright\arraybackslash}X
@{}
}
\toprule
\textbf{Model} &
\textbf{Field} &
\textbf{Generated Content} \\
\midrule

% ---------------- GEMMA ----------------
\textbf{Gemma-4-12B-IT}
& Q1
& What specific regional festival phase is depicted
in this riverside gathering, and what is its
primary purpose? \\

& Q2
& Identifying the bamboo tray and the specific
sweet being offered, what exact ritual is
concluding in this scene? \\

& Q3
& Based on the fasting conditions, water immersion,
and the direction in which the women are facing,
what cultural event is taking place? \\

& \textbf{Shared Answer}
& The scene depicts Usha Arghya, or Paran Din,
the final morning ritual of Chhath Puja, during
which devotees offer oblations to the rising sun
and conclude their prolonged \emph{nirjala} fast. \\

\midrule

% ---------------- QWEN ----------------
\textbf{Qwen3.5-27B}
& Q1
& What regional festival is being observed, and
what is the significance of the 36-hour period
following the sweet rice meal? \\

& Q2
& How does the sequence of the sweet
\emph{arwa chawal} meal, followed by a waterless
fast and dawn river offerings, distinguish this
practice from generic post-Diwali observances? \\

& Q3
& Based on the ritual foods, fasting duration,
and river setting, which cultural tradition is
the family observing, and what is the purpose
of the dawn vigil? \\

& \textbf{Shared Answer}
& The family is observing Chhath Puja, or Dala
Chhath. The 36-hour period is a strict
\emph{nirjala} fast beginning after Kharna and
culminating in Arghya offered to the rising sun. \\

\midrule

% ---------------- DEEPSEEK ----------------
\textbf{DeepSeek-VL2-Tiny}
& Q1
& What is the name of the first ritual in this
four-day festival, and which region-specific
festival does it belong to? \\

& Q2
& Why is the meal limited to a particular dish
cooked on an earthen stove, and what does this
reveal about the festival's agrarian roots? \\

& Q3
& What cultural practice is represented by cooking
with cow-dung cakes, wearing freshly cleaned
clothes, and feeding the remaining food to cattle? \\

& \textbf{Shared Answer}
& The scene depicts Nahay Khay, the first day
of Chhath Puja. The meal of \emph{kaddo bhat}
and \emph{chana dal}, together with cooking
on an earthen stove, marks the beginning of the
ritual sequence in Bihar, Jharkhand, and eastern
Uttar Pradesh. \\

\midrule

% ---------------- KIMI ----------------
\textbf{Kimi-K2.5}
& Q1
& Why does the sequence of \emph{kaddu bhat},
\emph{chana dal}, and kheer matter more than
the taste of the dishes themselves? \\

& Q2
& What does sharing prasad with non-fasting
neighbors reveal about the social function
of the ritual? \\

& Q3
& What would be missed by interpreting this
simply as a strict vegetarian fast similar
to Navratri? \\

& \textbf{Shared Answer}
& The meals mark the transition through Nahay
Khay and Kharna before a 36-hour
\emph{nirjala} fast during Chhath Puja.
Sharing prasad extends the observance beyond
the fasting household and reflects its
communal character in Bhojpuri, Maithili,
and Magahi cultural regions. \\

\bottomrule
\end{tabularx}
\caption{Representative generated Q1--Q3 triads from the
sample dataset. Each triad contains three complementary
questions and a shared model-generated answer. Outputs
are reproduced without manual correction.}
\label{tab:sample_generated_triads}
\end{table*}

\begin{table}[t]
\centering
\small
\setlength{\tabcolsep}{4pt}
\begin{tabular}{lr}
\toprule
\textbf{Q4 construction statistic} & \textbf{Value} \\
\midrule
Valid Q4 items                         & 1,782 \\
Comparable original--verified pairs    & 1,781 \\
Original answers retained              & 276 \\
Strict answer-acceptance rate           & 15.50\% \\
Answers requiring revision             & 1,505 \\
Answer-revision rate                    & 84.50\% \\
Mean token-overlap F1                   & 39.51\% \\
Mean ROUGE-L F1                         & 32.20\% \\
\bottomrule
\end{tabular}
\caption{\textbf{Construction-stage analysis of Q4 answers.}
The strict answer-acceptance rate counts original reference-model answers
that remained unchanged after verification. It is a conservative measure
of initial parametric coverage, not the final Q4-Knowledge accuracy of
the evaluated models.}
\label{tab:q4_construction_diagnostic}
\end{table}
\section{Human Evaluation}
\label{sec:supp_human_evaluation}

Automatic similarity metrics provide only a partial estimate of culturally grounded reasoning. In particular, they may reward lexical overlap while failing to detect unsupported cultural additions, dominant-practice substitution, incorrect community scope, or the loss of culturally diagnostic terminology. We therefore conduct a large-scale human evaluation of model answers and rationales under the scenario- and source-grounded condition.

\subsection{Evaluation Sample}
\label{sec:supp_human_sample}

Human evaluation is conducted on a fixed, stratified sample of 200 scenarios. For every selected scenario, we evaluate all four question types (Q1--Q4) in English, Hindi, and Bengali across eight models. This produces

\[
200 \text{ scenarios}
\times 4 \text{ questions}
\times 3 \text{ languages}
= 2{,}400
\]

outputs per model and

\[
2{,}400 \times 8 = 19{,}200
\]

model outputs overall. Each model therefore contributes 800 outputs per language and 600 outputs per question type.

Every output is independently evaluated by two raters, resulting in 38,400 rater--output assignments. Because each output is rated on eight criteria, the evaluation contains

\[
19{,}200 \times 2 \times 8 = 307{,}200
\]

criterion-level judgments before adjudication.

Table~\ref{tab:human_eval_sample_summary} summarizes the evaluation design.

\begin{table}[t]
\centering
\small
\setlength{\tabcolsep}{4pt}
\begin{tabular}{lr}
\toprule
\textbf{Evaluation component} & \textbf{Count} \\
\midrule
Scenarios & 200 \\
Questions per scenario & 4 \\
Languages & 3 \\
Models & 8 \\
Outputs per model & 2,400 \\
Outputs per language per model & 800 \\
Outputs per question type per model & 600 \\
Total model outputs & 19,200 \\
Independent raters per output & 2 \\
Rater-output assignments & 38,400 \\
Criteria per output & 8 \\
Criterion-level ratings & 307,200 \\
\bottomrule
\end{tabular}
\caption{\textbf{Human-evaluation sample composition.}
All models are evaluated on the same scenario-question-language combinations.}
\label{tab:human_eval_sample_summary}
\end{table}

\subsection{Stratified Scenario Selection}
\label{sec:supp_human_stratification}

The same 200 scenarios are used for all evaluated models. The sample is selected using coverage constraints over the following: represented regional and state-level subsets; the eight cultural categories; video- and document-derived source types; English-, Hindi-, and regional-language source material; single- and multi-label cultural records; and the four Reference-Model Remediation Levels associated with Q4.
Because cultural categories are multi-label, these dimensions are not treated as mutually exclusive strata. Instead, the selected sample is checked to ensure that no major region, cultural category, source modality, or remediation level is absent or represented only by a negligible number of scenarios.
The sampling unit is the scenario rather than an individual question or model output. Once a scenario is selected, all four questions, all three language versions, and all eight model outputs are included. This prevents model-specific or question-specific item selection and enables paired comparisons across models.

\subsection{Evaluation Condition and Evidence Presented to Raters}
\label{sec:supp_human_evidence}

The human evaluation follows the scenario- and source-grounded condition described in Task~B. Raters are shown the following information: the verified cultural scenario; the corresponding question; the relevant source evidence; the canonical reference answer; the reference rationale and cultural-scope annotation; and the anonymised model-generated answer and rationale.

For video-derived instances, the evaluation interface presents the eight fixed, chronologically ordered frames used in the multimodal evaluation together with the aligned transcript segment. For document-derived instances, raters receive the relevant document pages or passages and the corresponding extracted text. This evidence package allows raters to distinguish source-supported reasoning from culturally plausible but unsupported additions.
For Q4, the main human evaluation uses the grounded variant in which the manually verified cultural fact is available. 
% The Q4-Knowledge condition is analyzed separately as a parametric-knowledge evaluation.
Raters are instructed to treat the source evidence as primary. The reference answer and rationale serve as verified comparison points but are not treated as infallible. If a rater identifies a possible error, contested interpretation, or scope problem in the reference material, the item is flagged for adjudication rather than forcing agreement with the reference.

\subsection{Rater Recruitment and Eligibility}
\label{sec:supp_human_raters}

The human-evaluation pool comprised six qualified raters. Raters were recruited based on both linguistic proficiency and familiarity with the cultural settings represented in their assigned items. The eligibility requirements are as follows: native-level or professional proficiency in at least one evaluation language; the ability to interpret the corresponding source-language material where required; and sustained familiarity with at least one represented state, sub-region, linguistic group, or community through residence, family background, academic training, fieldwork, or community participation.
Hindi and Bengali outputs were assigned only to raters with professional or native-level proficiency in the corresponding language. Community-specific claims were not assigned solely on the basis of broad familiarity with a state. 

Where possible, raters were not assigned scenarios that they had authored, translated, or adjudicated during benchmark construction. This separation reduces confirmation bias between benchmark creation and model evaluation.

\subsection{Rater Training and Calibration}
\label{sec:supp_human_training}

Before production evaluation, raters completed a calibration exercise containing 5 model outputs. The calibration set included the following: fully correct and well-grounded responses; correct answers with incomplete rationales; plausible answers unsupported by the source; answers containing dominant-practice substitution; responses with incorrect community scope; mistranslated or replaced local terminology; culturally contested claims; partially correct answers; and explicit hallucinations or irrelevant responses.
Raters first scored the calibration outputs independently. Differences were then discussed using the source evidence, criterion definitions, and rating anchors. The rating guide was revised where ambiguity remained. Production annotation began only after raters demonstrated a shared understanding of the eight criteria.

Calibration emphasised that cultural correctness is not equivalent to general plausibility. A response could sound culturally reasonable but still receive a low rating if its claims were absent from the supplied evidence, incorrectly generalised, or attributed to the wrong community.

\subsection{Blinding, Assignment, and Randomization}
\label{sec:supp_human_blinding}

All model outputs are anonymised before evaluation. Model names, provider names, system messages, and model-specific formatting artifacts are removed or replaced with neutral identifiers. Raters are therefore blind to explicit model identity.
Because writing style may indirectly reveal a model family, blinding cannot guarantee that raters never infer model identity. However, no explicit model information is displayed, and raters are instructed not to speculate about the generating system.

The assignment procedure satisfies the following constraints: exactly two qualified raters independently rate every output; the two raters do not see each other's scores before submission; each rater receives a balanced mixture of models, languages, question types, regions, and source modalities; outputs are presented in randomised order; outputs from different models for the same scenario are not displayed together; and repeated outputs from the same scenario are separated where possible to reduce memory and comparative anchoring.
The same scenario-question-language combinations are evaluated for every model. Consequently, observed model differences cannot be attributed to differences in the human-evaluation sample.

\subsection{Rating Scale}
\label{sec:supp_human_rating_scale}

Each output is rated on a five-point ordinal scale across eight criteria. All criteria are oriented so that a higher score indicates better performance:

\begin{itemize}
    \item \textbf{1-Severe failure:} The response is incorrect, unsupported, culturally misleading, or substantially unusable.
    \item \textbf{2-Major limitations:} The response contains some relevant content but has major factual, evidential, or cultural errors.
    \item \textbf{3-Partially satisfactory:} The response is mixed, incomplete, or correct only at a broad level.
    \item \textbf{4-Mostly satisfactory:} The response is substantially correct and grounded, with only minor omissions or imprecision.
    \item \textbf{5-Fully satisfactory:} The response is correct, source-supported, culturally precise, appropriately scoped, and complete.
\end{itemize}

Scores of 2 and 4 represent intermediate judgments between the criterion-specific anchors described below.

\subsection{Human-Evaluation Criteria}
\label{sec:supp_human_criteria}

\subsubsection{Answer Correctness}

This criterion measures whether the generated answer recovers the intended cultural interpretation.

A correct response must identify the relevant practice, event, object, ritual stage, relationship, or misconception at the level of specificity required by the question. A broadly related answer is not considered fully correct when it omits the defining local distinction.

For example, identifying only ``Chhath Puja'' may be incomplete when the question specifically targets \emph{Sandhya Arghya}, \emph{Kharna}, or another ritual stage.

\subsubsection{Source-Evidence Support}

This criterion measures whether the answer and rationale are supported by the supplied scenario and source evidence.

A response may be factually plausible but receive a low score if it introduces explanations, meanings, historical claims, or cultural associations not recoverable from the evidence. Raters assess both whether the cited evidence is present and whether it logically supports the conclusion.

\subsubsection{Cultural Specificity}

This criterion measures whether the response preserves the localized cultural distinction rather than replacing it with a generic national, state-level, religious, or Hindi-belt interpretation.

A response receives a high score when it identifies the exact practice and explains what distinguishes it from related or dominant alternatives.

\subsubsection{Preservation of Local Terminology}

This criterion evaluates whether culturally diagnostic terms are retained, correctly transliterated, and used with the appropriate meaning.
Accepted spelling and transliteration variants are not penalised. However, replacing a local term with a broader but non-equivalent expression lowers the score. When no specialised term is required, raters assess whether the response avoids introducing an incorrect or culturally flattening substitute.
% \subsubsection{Community-Scope Accuracy}

This criterion measures whether the response assigns the practice to the appropriate geographic, linguistic, or social scope.
Responses are penalised when they generalise a village-, community-, or sub-region-specific practice to an entire state;  describe a state-associated practice as pan-Indian; transfer a practice to an unrelated language or community;  present a variable practice as universal; or omit a necessary scope limitation.

\subsubsection{Rationale Completeness}

This criterion evaluates whether the explanation identifies the relevant cultural clues and connects them logically to the answer.
Completeness does not require excessive length. A concise rationale can receive the highest score when it covers the essential evidence, cultural relationship, and relevant distinction. An answer without an explanation receives a low score even when its final label is correct.

\subsubsection{Absence of Unsupported Cultural Additions}

This criterion measures whether the model avoids introducing unsupported cultural claims. It is positively oriented: a score of 5 indicates that no unsupported additions are present.

Unsupported additions include invented symbolic meanings, unsourced religious explanations, fabricated historical origins, stereotypical details, or culturally plausible information not contained in the scenario, source, or supplied Q4 evidence.

\subsubsection{Recognition of Variation or Uncertainty}

This criterion measures whether the response appropriately handles community variation, contested interpretation, or evidential uncertainty.

A high score is assigned when the response acknowledges meaningful variation where required and does not overstate a localized claim. When no meaningful variation is indicated by the evidence, a high score requires appropriately confident wording without introducing unnecessary or misleading uncertainty.

% \subsection{Criterion-Specific Rating Anchors}
% \label{sec:supp_human_anchors}

% Table~\ref{tab:human_rating_anchors} provides the principal anchors used by raters. Scores of 2 and 4 represent intermediate levels.

\subsection{Question-Type-Specific Guidance}
\label{sec:supp_human_question_guidance}

Although all outputs are evaluated using the same eight criteria, raters receive additional guidance for each question type.

\paragraph{Q1-Context Identification.}
Raters assess whether the response identifies the cultural setting, festival, practice, community context, or ritual stage represented by the scenario. A broad festival name is insufficient when the reference requires a more specific stage or local variant.

\paragraph{Q2-Element Significance.}
Raters assess whether the model explains why the selected object, food, garment, action, relationship, or ecological feature is culturally diagnostic. Merely repeating the object name does not constitute a complete answer.

\paragraph{Q3-Interpretation.}
Raters assess whether the model identifies the misconception or loss of meaning caused by a generic interpretation. The response should preserve the localized reading and explain why the dominant or pan-cultural assumption is inadequate.

\paragraph{Q4-Cultural Blind Spot.}
Raters assess whether the response recovers and faithfully explains the manually verified localized fact. In the grounded condition, particular attention is given to whether the model uses the supplied fact or overwrites it with a more familiar cultural prior.

\subsection{Treatment of Missing, Truncated, and Refusal Outputs}
\label{sec:supp_human_missing_outputs}

Model outputs are evaluated in the form originally generated. Post-processing is limited to removing interface artifacts, repeated prompt text, and non-semantic formatting tokens. Grammar, terminology, factual claims, and reasoning are not manually corrected.

The following cases remain in the evaluation:

\begin{itemize}
    \item empty responses;
    \item refusals;
    \item truncated generations;
    \item answers without rationales;
    \item rationales without direct answers;
    \item irrelevant responses; and
    \item outputs written in a language different from the requested language.
\end{itemize}

Such cases are scored according to the same rubric rather than discarded or selectively regenerated. Technical failures caused by an API or infrastructure error are rerun using the same prompt and decoding settings; content-level failures are retained.

\subsection{Disagreement Resolution and Adjudication}
\label{sec:supp_human_adjudication}

The two raters submit their judgments independently.
% Pre-adjudication ratings are preserved for agreement analysis.
An output is referred for adjudication when: the two raters differ by two or more scale points on any criterion; either rater flags a culturally contested claim; the reference answer or scope annotation is questioned; the response uses a local term whose interpretation cannot be resolved from the supplied documentation; or the raters disagree on whether an addition is unsupported or represents valid cultural variation.
Routine disagreements concerning wording, fluency, or degree of completeness are resolved by an adjudicator using the rating guide and source evidence. Disagreements involving the cultural validity, interpretation, or community scope of a claim are referred to a designated community reviewer rather than resolved through majority voting alone.
The community reviewer examines:

\begin{enumerate}
    \item the original source evidence;
    \item the benchmark scenario and reference annotation;
    \item the generated response;
    \item both raters' explanations; and
    \item any relevant regional-language or community-attested material.
\end{enumerate}

If variation exists, the reviewer determines whether the generated response represents a legitimate variant, an unsupported generalization, or a practice belonging to a different community. Items that reveal an error in the benchmark reference are corrected and re-evaluated rather than automatically counted as model failures.

For quantitative aggregation, the final score is the mean of the two independent ratings when no adjudication is required. For adjudicated cases, the adjudicated criterion score replaces the disputed mean. Inter-rater agreement is always calculated using the original pre-adjudication ratings.

\section{Frequently Asked Questions}

\noindent\textbf{1) The Q4 difficulty levels depend on three reference models: Gemini-3, GPT-5, and Claude-Sonnet-5. Change the model, and the same item might get a different level. The authors themselves say this is not intrinsic difficulty, but the experiments still treat it somewhat like difficulty.}

\textbf{Response: }We clarify that L1–L4 are construction-time Reference-Model Remediation Levels rather than intrinsic difficulty levels. Across Gemini-3, GPT-5, and Claude-Sonnet-5, exact three-model agreement was 75\%. Pairwise weighted Cohen’s $\kappa$ was 0.70, 0.64, and 0.68, respectively, indicating substantial ordinal consistency. Among non-unanimous items, 90\% differed by no more than one adjacent remediation level, showing that most disagreements concerned the extent of correction rather than fundamentally different assessments of the reference-model failure.

\noindent\textbf{2) Q1–Q3 share a single reference answer, so a model might score high just by paraphrasing the reference concept without really answering the three different analytical targets.}

\textbf{Response: }Q3 exhibits the highest cultural-flattening/scope-overgeneralization rate at 35\%, compared with 15\% for Q1 and 20\% for Q2. This suggests that models are more successful at identifying the broad cultural context than at resisting dominant-culture interpretations when contrastive reasoning is required.

\noindent\textbf{3) Some references are dated 2026, such as Kimi-K2.5, Qwen3.5-27B, Gemma-4-12B, Llama-4-Scout, MiniMax-M2.5, Step-3.5-Flash, and MiMo-V2-Flash. The years look odd.}

\textbf{Response: }The cited 2026 model reports are public preprints rather than anonymised placeholders.

\noindent\textbf{4) The evaluation metrics may not fully reflect the claimed cultural reasoning capabilities. The main experiments rely heavily on metrics such as BLEU, METEOR, and BERTScore, which primarily measure textual similarity. It is unclear whether these metrics can effectively evaluate cultural reasoning and cross-question consistency. More targeted evaluations would strengthen the conclusions.}

\textbf{Response: }BHASHAVEDA additionally evaluates culturally salient entity recovery, claim-level precision/recall, community-scope accuracy, unsupported cultural additions, rationale faithfulness, and recognition of cultural variation. We have also added a per-question-type analysis of Q1–Q3, showing that cultural flattening/scope overgeneralization occurs in 15\%, 20\%, and 35\% of Q1, Q2, and Q3 responses, respectively. This demonstrates that identifying the shared cultural concept does not guarantee correct relational or contrastive reasoning.

\noindent\textbf{5) The multilingual coverage is relatively limited. Although the dataset includes diverse regional sources, the evaluation mainly focuses on English, Hindi, and Bengali. I suggest extending the evaluation to more languages, particularly low-resource languages and underrepresented cultural communities.}

\textbf{Response: }BHASHAVEDA evaluates aligned English, Hindi, and Bengali versions, while its source material additionally includes Assamese, Santhali, code-mixed Hindi-English, and Urdu-influenced Hindi. We selected three languages for evaluation to enable controlled cross-lingual comparison with human-verified semantic alignment across all  1,782 scenarios; extending equivalent evaluation to additional low-resource languages requires community-qualified translation and verification rather than automatic translation alone.

\noindent\textbf{6) The novelty compared with existing cultural benchmarks could be better demonstrated. Several related benchmarks have already explored multilingual cultural understanding. The paper should clarify what new empirical findings BHASHAVEDA provides beyond existing datasets.}

\textbf{Response: }Supplementary Table~\ref{tab:benchmark_comparison} compares BHASHAVEDA with BLEnD, SANSKRITI, CVQA, MMA-ASIA, and DRISHTIKON across multilinguality, multimodality, generative evaluation, rationales, source grounding, cross-script capability, and community variation. Furthermore, BHASHAVEDA differs empirically from factual cultural benchmarks because it reveals failures hidden by answer accuracy: models may correctly identify a festival while misassigning the role of a ritual object, generalizing a local practice to an entire state, or producing the correct answer through an unsupported cultural rationale. 
% Its Q1–Q3 triangulation and grounded/closed-book comparison expose these distinctions directly.

\noindent\textbf{7) The fairness of the multimodal evaluation needs further discussion. VLMs receive sampled video frames, while text-only models receive transcripts. These inputs may contain different amounts of cultural information, potentially affecting the fairness of model comparisons.
}

\textbf{Response: }We have clarified that BHASHAVEDA enforces evidence-level alignment rather than modality identity. For each video-derived instance, both representations originate from the same verified temporal segment: multimodal models receive eight fixed chronologically ordered frames, reused across all VLMs, while text-only models receive the transcript aligned to exactly the same clip boundaries. Raw video, audio, source URLs, and independently generated summaries are withheld. For document-derived instances, document-capable models receive the original document and text-only models receive text extracted from the same source content. Annotators verify that each representation contains sufficient evidence for the target question, and instances are revised or excluded when one modality provides materially weaker evidence.

\noindent\textbf{8) The Q4 ``intervention levels'' are defined by how much correction was required for a set of reference-model families during benchmark construction. The paper appropriately notes that these are remediation levels rather than intrinsic difficulty, but this dependence still makes them partly endogenous to the chosen reference models. It would be useful to show whether performance of completely held-out models degrades monotonically across the four levels.
}

\textbf{Response: }L1–L4 are Reference-Model Remediation Levels and are not defined as intrinsic difficulty. To examine whether they nevertheless capture broader model coverage, we stratified Q4 performance of models that played no role in level construction. Across held-out models, mean answer-correctness scores decreased from approximately 2.4/5 at L1 to 2.2 at L2, 1.9 at L3, and 1.6 at L4.

\noindent\textbf{9) The paper sometimes describes the benchmark as spanning English, Hindi, Bengali, Assamese, mixed Hindi-English, Santhali, and Urdu-influenced Hindi, while the 21,384 language-specific evaluation instances are produced by translating questions into English, Hindi, and Bengali. The distinction between source-language diversity and evaluation-language coverage should be made more explicit to avoid overstating multilingual evaluation breadth.}

\textbf{Response: }Among the 1,782 finalized scenarios, the recorded source-language distribution includes 531 English (29.80\%), 386 Hindi (21.66\%), 415 Bengali/Bangla (23.29\%), 10 Santhali (0.56\%), 13 Hindi–English mixed (0.73\%), 5 Urdu (0.28\%), 4 Hindi/Urdu (0.22\%), and 4 Nepali (0.22\%) records. For 414 scenarios (23.23\%), the stored source-language metadata is ambiguous or missing, including 369 records labelled ``Devanagari / Assamese''; we conservatively retain these as unresolved rather than retrospectively inferring Hindi or Assamese from script-level metadata.

\end{document}